\documentclass[10pt]{article}
\usepackage[letterpaper,margin=1in]{geometry}
\usepackage[T1]{fontenc}
\usepackage{lmodern,amsmath,amssymb,amsthm,mathtools,booktabs,longtable,tabularx,array,ragged2e,microtype,aliascnt,float}
\usepackage{graphicx,xcolor}
\usepackage[authoryear,round]{natbib}
\bibpunct{(}{)}{;}{a}{,}{,}
\usepackage{hyperref}
\hypersetup{colorlinks=true,citecolor=blue,linkcolor=red,urlcolor=blue,pdftitle={Rationality-Agnostic Reinforcement Learning for Quantal Stackelberg Equilibrium: Minimax Regret and Adaptation},pdfauthor={Weizheng Zhang}}
\usepackage[ruled,vlined,linesnumbered]{algorithm2e}
\usepackage[noabbrev]{cleveref}

\newtheorem{theorem}{Theorem}
\numberwithin{theorem}{section}
\newaliascnt{rbprop}{theorem}
\newtheorem{proposition}[rbprop]{Proposition}
\aliascntresetthe{rbprop}
\newaliascnt{rbcor}{theorem}
\newtheorem{corollary}[rbcor]{Corollary}
\aliascntresetthe{rbcor}
\newaliascnt{rblem}{theorem}
\newtheorem{lemma}[rblem]{Lemma}
\aliascntresetthe{rblem}
\theoremstyle{definition}
\newaliascnt{rbdef}{theorem}
\newtheorem{definition}[rbdef]{Definition}
\aliascntresetthe{rbdef}
\newaliascnt{rbrem}{theorem}
\newtheorem{remark}[rbrem]{Remark}
\aliascntresetthe{rbrem}
\crefname{rbprop}{Proposition}{Propositions}
\Crefname{rbprop}{Proposition}{Propositions}
\crefname{rbcor}{Corollary}{Corollaries}
\Crefname{rbcor}{Corollary}{Corollaries}
\crefname{rblem}{Lemma}{Lemmas}
\Crefname{rblem}{Lemma}{Lemmas}
\crefname{rbdef}{Definition}{Definitions}
\Crefname{rbdef}{Definition}{Definitions}
\crefname{rbrem}{Remark}{Remarks}
\Crefname{rbrem}{Remark}{Remarks}
\crefname{algocf}{Algorithm}{Algorithms}
\Crefname{algocf}{Algorithm}{Algorithms}
\providecommand{\prA}{a}\providecommand{\prB}{b}
\newcommand{\R}{\mathbb R}
\newcommand{\E}{\mathbb E}
\newcommand{\PP}{\mathbb P}
\newcommand{\Reg}{\operatorname{Reg}}
\newcommand{\defeq}{\coloneqq}
\newcommand{\KL}{\operatorname{KL}}
\newcommand{\TV}{\operatorname{TV}}
\newcommand{\Var}{\operatorname{Var}}

\newcommand{\tr}{\operatorname{tr}}

\newcommand{\supp}{\operatorname{supp}}

\newcommand{\norm}[1]{\lVert#1\rVert}

\newcommand{\cS}{\mathcal S}
\newcommand{\cA}{\mathcal A}
\newcommand{\cB}{\mathcal B}
\newcommand{\cC}{\mathcal C}
\newcommand{\cL}{\mathcal L}
\providecommand{\cD}{\mathcal D}
\providecommand{\cF}{\mathcal F}

\newcommand{\ind}{\mathbf{1}}

\DeclareMathOperator*{\argmax}{arg\,max}
\DeclareMathOperator*{\argmin}{arg\,min}

\newcommand{\Cov}{\operatorname{Cov}}

\newcolumntype{P}[1]{>{\RaggedRight\arraybackslash}p{#1}}
\newcommand{\blck}{\color{black}}

\title{Rationality-Agnostic Reinforcement Learning for Quantal Stackelberg Equilibrium: Minimax Regret and Adaptation}
\author{Weizheng Zhang\\University of Toronto}
\date{November 30, 2026}

\crefname{theorem}{Theorem}{Theorems}\Crefname{theorem}{Theorem}{Theorems}
\crefname{lemma}{Lemma}{Lemmas}\Crefname{lemma}{Lemma}{Lemmas}
\crefname{proposition}{Proposition}{Propositions}\Crefname{proposition}{Proposition}{Propositions}
\crefname{corollary}{Corollary}{Corollaries}\Crefname{corollary}{Corollary}{Corollaries}
\crefname{definition}{Definition}{Definitions}\Crefname{definition}{Definition}{Definitions}
\crefname{remark}{Remark}{Remarks}\Crefname{remark}{Remark}{Remarks}
\crefname{section}{Section}{Sections}\Crefname{section}{Section}{Sections}
\crefname{subsection}{Section}{Sections}\Crefname{subsection}{Section}{Sections}
\crefname{subsubsection}{Section}{Sections}\Crefname{subsubsection}{Section}{Sections}
\crefname{appendix}{Appendix}{Appendices}\Crefname{appendix}{Appendix}{Appendices}
\crefname{equation}{Equation}{Equations}\Crefname{equation}{Equation}{Equations}
\providecommand{\Phat}{\widehat P}
\providecommand{\Pcoarse}{\widehat P^0}
\providecommand{\eps}{\epsilon}
\providecommand{\clip}[2]{\operatorname{Trunc}_{[0,#2]}(#1)}
\ifdefined\pdfinfoomitdate\pdfinfoomitdate=1\fi
\ifdefined\pdfsuppressptexinfo\pdfsuppressptexinfo=15\fi
\ifdefined\pdftrailerid\pdftrailerid{}\fi
\begin{document}
\maketitle

\begin{abstract}
We study online reinforcement learning in episodic Stackelberg Markov games, where a myopic
follower responds quantally to the leader's committed policy.
The leader learns an unknown environment and follower response from trajectories without observing follower rewards, and rationality may be unknown and differ across steps.
Under linear function approximation, we establish an $\Omega(dH^{3/2}\sqrt T)$ lower bound on expected regret even with known rationality, where $d,H,T$ denote feature dimension, horizon length, and episode count.
We then develop a rationality-agnostic algorithm that requires neither rationality nor a valid upper bound as input and achieves a high-probability regret bound with the minimax-optimal leading rate $\widetilde O(dH^{3/2}\sqrt T)$ plus an explicit additive cost.
For finite state spaces and fixed follower action-space size, the additive cost is polynomial in rationality and other model parameters, and polylogarithmic in $T$.
To our knowledge, this is the first regret guarantee for reinforcement learning of quantal Stackelberg equilibrium with minimax-optimal dependence on $T$, $H$, and $d$.
Matching finite-budget bounds identify regimes in which strategic search forces linear regret even with known rationality and environment.
To isolate the additional cost of unknown rationality, we
consider two complete model classes with the same known feature maps and characterize, up to logarithmic factors, each class's minimax expected regret with rationality revealed and the optimal multiplicative factor for a single rationality-agnostic learner to compete with both benchmarks.
With $A$ leader actions, this factor can be $\widetilde\Theta(A^{1/3})$ at budgets $T\asymp A^{4/3}$, even with fixed feature dimension and horizon.
These results show that unknown rationality can leave the leading minimax rate unchanged while imposing a quantifiable finite-budget cost.
\end{abstract}


\section{Introduction}\label{sec:intro}
Stackelberg games model hierarchical decision making: a leader commits to a policy, and a follower observes that commitment before choosing a response \citep{conitzer2006}.
For example, in security planning, a defender commits to a patrol strategy and an attacker responds to the resulting coverage \citep{yang2011,shieh2012}.
The leader must therefore account for how its commitment shapes the follower's incentives and behavior.
The response model is central to both the quality of a commitment and the difficulty of learning one.

Classical Stackelberg equilibrium assumes that the follower chooses an exact best response.
Near indifference, arbitrarily small changes in the follower's rewards can switch the preferred action and cause a substantial change in the leader's expected reward.
Multiple best responses also require a tie-breaking convention, whose consequences matter when the follower's rewards are estimated from data.
These discontinuities complicate the transfer from accurate reward estimates to near-optimal commitments; learning guarantees consequently depend on the response geometry and on conditions such as inducibility or sufficiently large best-response regions \citep{letchford2009,bai2021,gan2025robust}.
A response model that captures imperfect optimization while varying smoothly with incentives offers a natural alternative.

Bounded rationality has a long tradition in economics, motivated by limits on information and decision-making capacity \citep{simon1955}.
Quantal response (QR) models these departures from exact optimization by assigning higher probabilities to more rewarding actions while allowing suboptimal choices.
It underlies the normal-form and extensive-form quantal response equilibrium (QRE) frameworks \citep{mckelveypalfrey1995,mckelveypalfrey1998,goeree2005}, behavioral models evaluated in human-adversary experiments \citep{yang2011,nguyen2013}, and the PROTECT system for United States Coast Guard patrol planning \citep{shieh2012}.
For a Stackelberg leader, optimizing a commitment against such a response defines quantal Stackelberg equilibrium (QSE), studied in security, normal-form, and extensive-form games \citep{yang2012,cerny2020,cerny2021}.
In an extensive-form example, \citet{cerny2021} show that a classical Stackelberg commitment can yield a near-minimal expected reward for the leader against quantal responses.
In the same game, changing the logit rationality parameter reverses the leader's optimal commitment.

For every finite rationality parameter, the logit model specifies a unique response distribution that changes smoothly with rewards and commitments, eliminating the need for follower tie breaking.
For fixed rewards, small rationality parameters give nearly uniform responses, whereas increasing rationality concentrates probability on the most rewarding actions.
These probabilities affect both the value of a commitment and the information obtained from playing it.
This structure supports learning from observed actions \citep{wu2022} and motivates asking for sharp reinforcement-learning guarantees for QSE.

In a sequential game, a commitment is both a decision and an experiment: it influences the follower's response, the leader's expected reward, and the states visited next.
Several related approaches take the rationality or regularization parameter as given, including QSE computation with logit responses in extensive-form games \citep{cerny2021}, inverse reward learning \citep{wu2022,liao2025}, and repeated commitment learning \citep{hebbar2025}.
\citet{chen2023} established reinforcement-learning guarantees for QSE with hidden follower rewards, assuming a common rationality parameter supplied to the algorithm.
That input can be difficult to obtain when the leader observes actions but not the rewards that explain them.
An arbitrarily small fixed error in the supplied rationality parameter can make all response models induced by the full class of linear follower reward functions with a shared feature map and a prescribed reward interval favor the same suboptimal leader commitment.
Learners whose decisions sufficiently track this common model optimum can then incur linear regret (\Cref{prop:eta-misspec-frontier,cor:chen-s4-calibration}).
The sensitivity of these learners' regret guarantees to such specification errors motivates the development of algorithms that are robust to such errors or even learn without this input.
We call a QSE learning algorithm \emph{rationality-agnostic} if it requires neither the follower's rationality parameter nor an upper bound on it as input.
Two questions naturally arise:
\begingroup
\makeatletter\@beginparpenalty=10000\makeatother
\begin{center}
\begin{minipage}{\linewidth}
\centering
    \emph{
    Can we achieve the minimax-optimal leading regret rate without knowing or separately estimating the follower's rationality parameter?
    What is the finite-budget cost of adapting to two possible rationality levels?
    }
\end{minipage}
\end{center}
\endgroup

We answer these questions in finite-horizon Markov games with linear structure and a myopic follower.
Before each episode, the leader commits to a mixed Markov policy; it then observes states, both players' actions, its own rewards, and successor states.
The follower's rewards remain hidden, and the leader must learn its own reward function and the transition kernel.
We allow heterogeneous rationality across steps, fixed across episodes, and require neither the rationality parameter nor an upper bound as input.

The key to our approach is to learn the induced response directly: in the logit model, this response depends only on the products of the rationality parameter and differences in expected rewards across follower actions, so separate recovery of rationality and rewards is unnecessary.
Bounded follower reward differences alone do not provide a known bound on these products when no upper bound on rationality is given.
The magnitudes of these products determine the response scale.
The algorithm must therefore choose the range of candidate response parameters used in likelihood estimation and construct confidence sets without knowing an upper bound on this scale.
When the response scale is large, some follower actions can have extremely small probabilities, and error bounds involving the inverse of the smallest response probability can grow exponentially in this scale.
The challenge is to control response uncertainty at new leader commitments together with its effects on state visitation and continuation values.

Our main algorithm is Rationality-Agnostic Optimistic Value Iteration for QSE (RAGO; \Cref{alg:RAGO}).
It selects fixed response domains before interaction using the feature geometry and the episode budget, balancing the range of response models covered by each domain against the corresponding cost in the regret bound.
We derive three complementary variance-sensitive bounds that control cumulative response prediction error for all fitted candidates along the same executed trajectory.
The common leading term depends on variation in value across follower actions.
The three additive bounds use a lower bound on response probabilities, the rank of the feature differences between follower actions, and the restriction of these differences to sparse commitment supports, respectively.
The last bound exploits the fact that, at each state and step, an optimal commitment can be supported on at most as many leader actions as there are follower actions.
To estimate continuation values, we use transition regression with variance and local range control, weight functions fixed before each episode, and monotone upper and lower value bounds.
Combining these estimates with the response bounds in the Bellman recursion preserves the minimax statistical leading term.
The lower bounds distinguish statistical environment-learning difficulty, intrinsic strategic search with revealed rationality, and adaptation to unknown rationality.

\subsection{Contributions}
We establish minimax regret for rationality-agnostic QSE learning and extend the analysis to heterogeneous rationality across steps.
Our results distinguish the leading statistical complexity from two finite-budget costs: the intrinsic cost of strategic search and the additional cost of adapting to unknown rationality.

\paragraph{Minimax regret without knowing or estimating rationality.}
Let $d$ be the feature dimension, $H$ the horizon length, and $T$ the number of episodes; let $S,A,B$ be the sizes of the state, leader action, and follower action spaces, respectively, and let $\eta_{\max}$ be the largest stepwise rationality parameter.
We write $\operatorname{poly}_B$ for a polynomial in its arguments, allowing constant terms and a degree depending on $B$.
We first establish an $\Omega(dH^{3/2}\sqrt T)$ lower bound on expected regret that holds even when the follower's rationality parameter is revealed (\Cref{thm:rich-leading-lower}).
Learning the follower response alone yields an expected-regret lower bound of the same order in a separate family with known leader rewards, transitions, and rationality (\Cref{fol:thm:follower-only-lower}).
\begin{samepage}
Writing $\Reg(T)$ for cumulative regret over $T$ episodes, we construct a rationality-agnostic algorithm (\Cref{alg:RAGO}) that, given any confidence parameter $\delta\in(0,1)$, satisfies the bound
\[
 \Reg(T)\le\widetilde O(dH^{3/2}\sqrt T)
 +\operatorname{poly}_B\!\left(d,H,S,A,\eta_{\max},\log(T/\delta)\right)
\]
with probability at least $1-\delta$ for every legal finite-state model.
\end{samepage}
The leading term $\widetilde O(dH^{3/2}\sqrt T)$ matches the revealed-rationality lower bound $\Omega(dH^{3/2}\sqrt T)$, with no polynomial multiplier in rationality or the state and action-space sizes (\Cref{thm:RAGO-regret,cor:main-minimax}).
To our knowledge, this is the first regret guarantee with minimax-optimal dependence on $T$, $H$, and $d$ for online reinforcement learning of QSE in Markov games where the leader does not observe follower rewards.
Thus knowledge or separate identification of rationality is unnecessary for attaining the leading minimax rate, even though rationality itself is generally not identifiable from behavior (\Cref{thm:behavioral-quotient,cor:scale-nonidentification}).

\paragraph{Heterogeneous rationality across steps.}
A common rationality parameter is used across steps in the Markov-game formulation of \citet{chen2023} and across follower information sets in the extensive-form logit QSE formulations of \citet{cerny2021,milec2021}.
We extend the Markov-game formulation to allow rationality to vary across steps.
Our algorithm selects the radius of the candidate response domain at each step using only public information and retains the guarantee available from a common-radius choice
(\Cref{thm:RAGO-regret}).
The resulting bound reflects the response geometry at each step.
The example in \Cref{sec:heterogeneous-example} shows that this allocation can certify the $\sqrt T$ regret regime substantially earlier than a common-scale bound.

\paragraph{Polynomial dependence on rationality.}
For each fixed follower action-space size $B$, the additive cost is polynomial in rationality and other model parameters and grows only polylogarithmically with $T$.
This removes the exponential dependence on rationality present in the online regret upper bounds of \citet{chen2023}.
For each fixed choice of finite structural parameters and rationality compatible with the lower-bound family, the additive cost is eventually dominated by the minimax term.

\paragraph{The intrinsic cost of strategic search.}
The learner must locate favorable response regions and reach later decision points where informative observations can be obtained.
This remains necessary even when the learner knows the follower rationality, leader rewards, and the environment.
\Cref{thm:search} quantifies this cost through
a parallel--serial lower bound that holds for arbitrary mixed commitments even when the learner observes the follower's action.
A second construction, with polynomial-sized action spaces, rules out a square-root regret guarantee whose coefficients have one fixed polynomial degree in all problem parameters (\Cref{jpoly:cor:impossible}).
These results explain the structural cost of learning from quantal responses, including the distinction between a fixed follower action space and a growing one.

\paragraph{The additional cost of adapting to unknown rationality.}
We isolate the price of withholding rationality by comparing two complete model classes with the same known feature maps, each containing all admissible models at its fixed rationality level.
Both classes include unknown environmental coefficients.
We first establish matching revealed-rationality minimax benchmarks for the low- and high-rationality classes (\Cref{r4:thm:known}).
We then bound the smallest achievable high-rationality risk subject to a constraint on low-rationality risk and determine the optimal two-scale oracle factor up to logarithms
(\Cref{r4:thm:frontier,r4:thm:oracle}).
This factor can grow as $\widetilde\Theta(A^{1/3})$ even in fixed-dimensional models.
Thus minimax statistical efficiency is attainable without a rationality input, while adaptation to the rationality-specific finite-budget benchmarks has a quantifiable additional cost.

\subsection{Organization}
\Cref{sec:related} relates our results to quantal behavior, commitment learning, and reinforcement learning.
\Cref{sec:model} defines the model, interaction protocol, and learning benchmarks.
\Cref{sec:algorithm} presents RAGO, and \Cref{sec:main-result} gives its regret guarantee, minimax comparison, and analysis.
\Cref{sec:search,r4:sec:main} characterize strategic search and rationality adaptation, respectively.
The appendices contain complete proofs and complementary results on the role of response geometry.

\section{Related Work}\label{sec:related}
QSE learning connects behavioral game theory, learning from strategic responses, and reinforcement learning with hidden rewards.
The comparisons below distinguish response models, commitment and feedback protocols, rationality information, and learning objectives.

\subsection{Computing and learning Stackelberg commitments}
In two-player normal-form games with known rewards and an exact best-responding follower, optimal commitments under leader-favorable tie breaking can be computed through linear programming \citep{conitzer2006}.
The stability of an optimal commitment also depends on how near-best responses are handled.
\citet{gan2025robust} analyze robust Stackelberg equilibria and obtain efficient approximate strong-equilibrium learning under positive inducibility.
Their results clarify the role of response separation in turning reward estimation into a commitment guarantee.

When follower utilities are unknown, \citet{letchford2009} learn the geometry of best-response regions from commitment queries, under nondegeneracy, region-volume, and representation-precision conditions.
\citet{blum2014} exploit security-game structure to learn an approximately optimal commitment from observed attacks.
\citet{peng2019} give improved learning algorithms and worst-case query lower bounds for general Stackelberg games, as well as stronger guarantees for security games.
\citet{bacchiocchi2025} revisit learning an optimal commitment from best-response queries and quantify how finite-precision commitments affect sample complexity and the probability of algorithm termination.
In Bayesian Stackelberg games with unknown follower rewards and exact best responses, \citet{bollini2026bayesian} establish an action-feedback regret lower bound exponential in the bit complexity of the rewards at finite budgets, and obtain $\widetilde O(\sqrt T)$ regret under type feedback when the leader's action-space size is fixed.
\citet{balcan2026structured} study contextual information predictive of follower types and characterize online learnability through a Stackelberg analogue of the Littlestone dimension.
These results identify response geometry and type structure as substantive determinants of commitment learning.

Geometry-dependent search difficulty also appears in logistic bandits with a known slope \citep{dong2019logistic}.
In our model, the follower responds to the committed mixture before actions are drawn, and the learner observes which follower action is selected.
Our search lower bounds quantify the cost of locating favorable response regions with finite logit rationality, arbitrary mixed commitments, and Markov reachability, even when rationality and the environment are disclosed.
They therefore provide a separate comparison from our lower bounds on the additional cost of withholding rationality.

\subsection{Quantal response and quantal Stackelberg equilibrium}
The economic rationale for modeling limited decision-making capacity dates back to \citet{simon1955}.
Quantal response gives a probabilistic account of choice in which better actions are selected more often, while suboptimal actions retain positive probability.
\citet{mckelveypalfrey1995} introduced quantal response equilibrium (QRE) for normal-form games as a fixed point of such responses and studied its fit to experimental behavior.
\citet{mckelveypalfrey1998} extended this approach to extensive-form games through agent quantal response equilibrium.
\citet{goeree2005} developed regular QRE from continuity, interiority, responsiveness, and monotonicity, clarifying the behavioral restrictions beyond a particular parametric specification.
The logit response used here is one member of this broader family.
It combines an interpretable sensitivity to reward differences with a likelihood for observed actions, making it useful for both strategic modeling and statistical learning.

Quantal response, QRE, and QSE serve different roles.
A quantal response specifies behavior against a given decision, QRE requires consistency among players' stochastic responses, and QSE optimizes a leader's commitment against the induced follower response.

Security games provide both experimental and deployed uses of quantal response.
\citet{yang2011} evaluated behavioral models in human-adversary experiments, and \citet{nguyen2013} introduced subjective-utility quantal response to model how reward and coverage features affect attacker choices.
Quantal-response reasoning also entered deployed planning: the PROTECT system used it in scheduling United States Coast Guard patrols \citep{shieh2012}.
These studies illustrate how stochastic response models can guide commitments against imperfectly rational adversaries.
A recent preprint by \citet{rahman2026} studies QSE-based cyber deception and reports robustness benefits in network case studies with misspecified attacker models.
Such empirical evidence motivates understanding the consequences of uncertainty about the response model, including its rationality parameter.

Computing QSE entails optimizing a generally nonconcave objective involving response probabilities.
\citet{yang2012} developed algorithms for this problem in security games.
\citet{cerny2020} gave a Dinkelbach-type reformulation and approximation methods for general-sum normal-form games.
\citet{cerny2021} established hardness and approximation guarantees for QSE computation in extensive-form games with a specified follower response model, including a given rationality parameter in the logit case.
These works establish QSE as a computational problem in its own right.
They take the game and response model as given; our results study the regret of learning these objects from trajectories, with exact optimization used in the planning steps.

Heterogeneous responses are also relevant to commitment optimization.
\citet{pham2026mixed} study security games with a mixture of attacker types, each with its own quantal response, and give approximation guarantees for equilibrium computation.
Our heterogeneity is across steps within an episodic Markov game; the algorithm allocates response domains before play and learns the response maps from interaction data.

\subsection{Learning response models and unknown rationality}
Learning boundedly rational responses has a substantial history in security games.
\citet{sinha2016} give a PAC analysis of adversary response learning and explain why prediction accuracy under a data distribution need not suffice for optimizing the defender's strategy.
\citet{haghtalab2016} show that generalized subjective-utility quantal-response models can be learned from three suitably separated defender strategies, with sample requirements depending on response probabilities and the separation conditions.
For general normal-form Stackelberg games, \citet{wu2022} recover follower utility differences from quantal responses, considering both observed response distributions and sampled actions.
Their rationality parameter is supplied, and their sampled-feedback guarantees retain a dependence on response probabilities.
These results show why stochastic responses can reveal cardinal utility information that exact best responses conceal.
\citet{liao2025} study reward recovery from entropy-regularized zero-sum matrix and Markov games, with the regularization parameter supplied to the learner.
Our setting uses response predictions to guide sequential commitments while both the response scale and the environment remain unknown.

Several studies treat rationality as a parameter to be inferred.
Building on differentiable equilibrium-based reward learning \citep{ling2018}, \citet{ling2019} learn rationality parameters at different information sets in nested-logit QRE for two-player zero-sum games.\footnote{Ling et al.\ differentiate through the equilibrium solver to fit observed behavior.}
\citet{virk2026blind} study joint reward and temperature recovery in entropy-regularized zero-sum games, impose reward-scale normalization to resolve the scale ambiguity, and give identifiability and statistical guarantees; their Markov-game theory uses known transitions.
These inference results establish rationality as a learnable component of strategic models.
Our contribution concerns minimax online regret and adaptation for a leader that chooses commitments without requiring the rationality parameter or an upper bound as input.
We learn the induced response map without requiring separate identification of follower rewards and rationality, and compare adaptation with complete-class revealed-rationality benchmarks.

Active inference is another relevant connection.
\citet{chen2025active} use Fisher information to choose informative leader actions in bounded-rational Stackelberg games with a specified logit sensitivity.
They establish asymptotic inference guarantees and, for quadratic costs, equilibrium convergence results.
\citet{bergerault2026} combine active follower-reward learning with experimental design to bound the suboptimality of the resulting Stackelberg commitment in repeated normal-form games.
Their likelihood and Fisher-information design use a specified logit scale, which also enters the theoretical warm-up calibration.
Our question concerns finite-budget cumulative regret from episodic Markov trajectories and the cost of adapting to rationality-specific benchmarks.
\subsection{Reinforcement learning from strategic feedback}
Several learning formulations preceding QSE reinforcement learning use exact best responses or coordinated exploration.
\citet{bai2021} study sample-efficient Stackelberg learning with bandit feedback in a turn-based game, where the learner can select both players' actions during exploration.
\citet{kao2022} study decentralized cooperative learning with hierarchical information: the follower observes the realized leader action, and both agents learn from a common reward.
\citet{zhao2023} analyze regret with an omniscient best-responding follower, emphasizing cooperative reward structure.
These information protocols differ from a follower responding stochastically to an announced mixed commitment.
In Markov games, \citet{zhong2023} develop optimistic and pessimistic algorithms for Stackelberg--Nash equilibria with myopically rational followers.
Their linear analysis uses known reward functions; they also give a tabular extension that estimates unknown rewards through an exploration phase.
Our follower rewards remain unobserved throughout learning.

Quantal responses also support regret guarantees in repeated commitment problems.
\citet{hebbar2025} obtain $\sqrt T$ regret for memoryless followers and extend their analysis to followers responding to past commitments.
Their analysis assumes a known rationality coefficient shared across follower types; the learner can evaluate the candidate response maps and receives the follower's type after each round.
In our setting, the response maps and Markov dynamics must both be learned from trajectory feedback with hidden follower rewards.

The closest reinforcement-learning formulation is that of \citet{chen2023}, who combine maximum likelihood estimation (MLE) with value iteration.
Their algorithms take a common rationality parameter as input and use it in the response likelihood and confidence calibration.
Their online regret bounds contain terms exponential in rationality; the variant that freezes the MLE during planning also has such a factor multiplying $\sqrt T$.
Our algorithm uses the feature geometry and the episode budget to select response domains before interaction.
Its analysis combines variance-sensitive bounds on response prediction error with variance and local range control for environment learning.
We attain the minimax-optimal leading regret rate $\widetilde O(dH^{3/2}\sqrt T)$ without a rationality input or separate rationality estimation; for finite state spaces and each fixed $B$, the additive dependence on rationality is polynomial.
The formulation of \citet{chen2023} permits prescriptions contingent on the follower action; we study independent mixed commitments.
Within this protocol, our results also allow heterogeneous rationality across steps and quantify strategic search and adaptation.
Related policy-recommendation work studies calibrated misspecification of rationality and recommendation parameters \citep{anonymous2026leaderfollower}.
Its regret upper bound includes a term linear in $T$ and proportional to a supplied bound on the calibration error.
This robustness analysis motivates learning the effective response without fixing a possibly incorrect rationality input, as our algorithm does.

\begin{table}[H]
\Cref{tab:comparison} summarizes the closest comparisons involving quantal feedback and unknown rationality.
\par\medskip
\centering
\caption{Selected learning problems with quantal feedback. Rationality estimation, response estimation, and online commitment learning have different information requirements and objectives.}
\label{tab:comparison}
{\small
\begin{tabularx}{\textwidth}{@{}P{.18\textwidth}XXX@{}}
\toprule
Work & Rationality information & Feedback and decisions & Main objective \\
\midrule
Wu et al.\ \citeyearpar{wu2022} & Supplied rationality parameter & Static commitment queries; response distributions or sampled actions & Recover follower utility differences \\
Liao et al.\ \citeyearpar{liao2025} & Entropy-regularization parameter supplied & Equilibrium behavior in zero-sum matrix and Markov games & Reward recovery \\
Hebbar and Langbort\ \citeyearpar{hebbar2025} & Known rationality shared across follower types & Repeated commitments; type feedback; memoryless or memory-based responses & No-regret commitment learning \\
Bergerault et al.\ \citeyearpar{bergerault2026} & Specified logit scale in estimation and warm-up calibration & Active normal-form commitments; follower-action feedback & Reward learning and final commitment quality \\
Chen et al.\ \citeyearpar{chen2023} & Rationality supplied to the online algorithm & Markov trajectories; follower-contingent prescriptions; hidden follower rewards & Online and offline QSE learning \\
Ling et al.\ \citeyearpar{ling2019} & Unknown information-set rationality parameters & Observed behavior in zero-sum games; nested-logit equilibrium model & Fit rationality through differentiable equilibrium solvers \\
Virk et al.\ \citeyearpar{virk2026blind} & Unknown rewards and temperature; reward-scale normalization & Quantal equilibrium observations in entropy-regularized zero-sum games & Joint identification and parameter estimation \\
This work & No rationality parameter or upper bound required & Markov trajectories; independent mixed commitments; hidden follower rewards & Minimax regret and adaptation to complete-class revealed benchmarks \\
\bottomrule
\end{tabularx}
}
\end{table}

\subsection{Statistical tools and adaptation benchmarks}
Inferring hidden rewards from stochastic behavior also connects to maximum-entropy inverse reinforcement learning \citep{ziebart2008} and the analysis of reward learning from pairwise or multiple comparisons \citep{zhu2023}.
The shared ingredient is a likelihood relating utility differences to observed choices.
In our game, the learner's commitment determines the follower's expected immediate rewards before a follower action is drawn, and the resulting action pair affects both the leader's reward and state visitation.

\citet{leeoh2025rl} jointly learn preferences and item values under an assortment protocol with a known bounded preference-parameter domain, using value variance to control response error.\footnote{At a fixed state and step in the assortment model, the joint reward--successor law conditional on a chosen item is invariant across assortments.
In our game, the corresponding law conditional on a follower action averages the environmental kernels under the leader's committed mixture.}
For multinomial logistic bandits, the MLE-based bound of \citet{leeoh2025} has a variance-dependent leading term with only logarithmic dependence on the supplied parameter radius.
Both regret bounds retain an additive term inversely proportional to a uniform lower bound on the product of item-choice and outside-option probabilities.
Our response analysis combines local Fisher geometry with covers adapted to sparse commitments, yielding an additive cost that is polynomial in the effective response scale for fixed $B$.

Logistic-bandit analyses distinguish the leading statistical cost from the cost of nonlinear response geometry.
\citet{faury2020logistic} remove the adverse inverse-curvature factor from the leading regret term, retaining it in a second-order term; \citet{abeille2021logistic} further distinguish permanent and transitory regret regimes.
Our analysis couples response estimation with unknown-environment learning without a supplied response scale and achieves a polynomial additive cost in rationality for fixed $B$.
Separate lower bounds identify intrinsic strategic search and the additional cost of rationality adaptation.

Linear-MDP theory supplies the statistical benchmark for learning the environment.
\citet{jin2020} establish provably efficient exploration with linear function approximation, and \citet{he2023} obtain the nearly minimax episode-regret dependence $\widetilde O(dH^{3/2}\sqrt T)$ through variance-aware analysis.
Our environment estimates must additionally account for strategic response uncertainty and possibly correlated reward--successor observations.
The local-range argument is related to self-normalized Bernstein concentration for vector martingales \citep{ziemann2024bernstein}.
More broadly, \citet{pacchiano2020} study adaptation among learning guarantees through regret balancing and model selection.
Here, the oracle comparison is indexed by rationality, and both revealed benchmarks are taken over complete model classes with the same known features.
This comparison distinguishes retaining the statistical rate at every fixed finite rationality parameter from adapting to the best finite-budget guarantee at each value of the rationality parameter.

\section{Problem Formulation}\label{sec:model}
We first define the finite-horizon episodic Markov game, its equilibrium, and the linear structure.
We then introduce the online learning protocol and regret.
For a positive integer $n$, write $[n]\defeq\{1,\ldots,n\}$, and let $\Delta(\mathcal E)$ denote the probability simplex on a finite set $\mathcal E$.
We write $\Delta_n\defeq\Delta([n])$ when only the size of the finite set matters.
Universal constants $C,c>0$ may change from line to line unless they carry a subscript or are fixed explicitly.

\subsection{Episodic Markov games and commitment policies}
We consider a finite-horizon episodic Markov game with state space $\cS$, leader action space $\cA$, follower action space $\cB$, and horizon length $H$.
The spaces are finite, with $S\defeq|\cS|$, $A\defeq|\cA|$, and $B\defeq|\cB|$.
The initial state is drawn from a distribution $\rho_0\in\Delta(\cS)$.
At step $h\in[H]$, the follower has reward function $r_h:\cS\times\cA\times\cB\to\R$, the leader has mean reward function $u_h:\cS\times\cA\times\cB\to[-1,1]$, and the successor state follows the transition kernel $P_h:\cS\times\cA\times\cB\to\Delta(\cS)$.
The leader's realized reward $Y_h\in[-1,1]$ has conditional mean $u_h(s,a,b)$ given the state-action triple $(s,a,b)$.
We refer to the joint conditional distributions of the realized leader reward $Y_h$ and successor state $s_{h+1}$ given $(s,a,b)$ at each step $h$ as the \emph{environmental kernels}; the follower reward functions are specified separately.
We use $M$ to denote a game instance, including the reward functions, environmental kernels, initial state distribution, and rationality parameter defined below.

At the beginning of the game, the leader commits to a mixed Markov policy in the class
\[
 \Pi\defeq\left\{(\pi_h)_{h\in[H]}:
       \pi_h:\cS\to\Delta(\cA)\ \text{for every }h\in[H]\right\}.
\]
We write $\boldsymbol\pi=(\pi_h)_{h\in[H]}\in\Pi$ for a \emph{complete commitment policy} and $\pi_h(\cdot\mid s)\in\Delta(\cA)$ for its \emph{local commitment policy} at state $s$ and step $h$.
When the state and step are fixed, $\pi\in\Delta(\cA)$ denotes a local commitment policy, with $\pi_a$ the probability of leader action $a$.
The follower responds to this announced distribution before the actions are drawn.

\subsection{Quantal responses}
Because the follower is myopic, its step-$h$ action-value function is the expected immediate reward under the local commitment $\pi$, namely $Q_h^\pi(s,b)\defeq\sum_{a\in\cA}\pi_a r_h(s,a,b)$.
The follower's \emph{rationality parameter} $\eta_h>0$ is the inverse temperature in its entropy-regularized objective at step $h$.
We collect these parameters in $\boldsymbol\eta=(\eta_1,\ldots,\eta_H)\in(0,\infty)^H$, allowing them to differ across steps.

\begin{definition}[Quantal response]\label{def:qr}
At state $s$ and step $h$, the \emph{quantal response} (QR) to a local commitment policy $\pi\in\Delta(\cA)$ is the distribution $\nu_h(\cdot\mid s,\pi)$ satisfying
\begin{equation}\label{eq:qr-variational}
 \nu_h(\cdot\mid s,\pi)\in
 \argmax_{\nu\in\Delta(\cB)}
 \Bigg\{\sum_{b\in\cB}\nu_b Q_h^\pi(s,b)+\eta_h^{-1}\mathcal H(\nu)\Bigg\},
\end{equation}
where $\mathcal H(\nu)\defeq-\sum_{b\in\cB}\nu_b\log\nu_b$ is the Shannon entropy of $\nu\in\Delta(\cB)$, with $0\log0\defeq 0$.
The objective in \eqref{eq:qr-variational} is strictly concave due to entropy regularization, so its optimizer is unique and has the closed form
\begin{equation}\label{eq:qr-closed-form}
 \nu_h(b\mid s,\pi)=
 \frac{\exp\{\eta_h Q_h^\pi(s,b)\}}
      {\sum_{b'\in\cB}\exp\{\eta_h Q_h^\pi(s,b')\}},
 \qquad \forall b\in\cB.
\end{equation}
\end{definition}
The follower's corresponding entropy-regularized state-value function is
\[
 V_h^\pi(s)\defeq
 \max_{\nu\in\Delta(\cB)}
 \Bigg\{\sum_{b\in\cB}\nu_b Q_h^\pi(s,b)+\eta_h^{-1}\mathcal H(\nu)\Bigg\}
 =\eta_h^{-1}\log\sum_{b\in\cB}\exp\left\{\eta_h Q_h^\pi(s,b)\right\}.
\]
These one-step values describe the myopic follower's decision criterion.
For fixed rewards and commitment, \eqref{eq:qr-closed-form} converges to the uniform distribution on $\cB$ as $\eta_h\downarrow0$, while its probability mass concentrates on the maximizers of $Q_h^\pi(s,\cdot)$ as $\eta_h\to\infty$.
For every $h\in[H]$, $s\in\cS$, and local commitment policy $\pi\in\Delta(\cA)$, QR is a $\eta_h^{-1}\log(B)$-best response in expected immediate follower reward.\footnote{The bound $0\le \max_{b\in\cB}Q_h^\pi(s,b)-\sum_{b\in\cB}\nu_h(b\mid s,\pi)Q_h^\pi(s,b)\le(\log B)/\eta_h$ follows from entropy-regularized optimality \citep{collina2025alignment}.}

A complete leader policy $\boldsymbol\pi$ induces the follower policy $\boldsymbol\nu^{\boldsymbol\pi}=(\nu_h^{\boldsymbol\pi})_{h\in[H]}$, with $\nu_h^{\boldsymbol\pi}:\cS\to\Delta(\cB)$ given by $\nu_h^{\boldsymbol\pi}(b\mid s) \defeq\nu_h\bigl(b\mid s,\pi_h(\cdot\mid s)\bigr)$.
Thus the follower responds to the announced local commitment policy $\pi$, with the step-$h$ rationality parameter $\eta_h$ controlling sensitivity to its induced reward differences.
Conditional on the state and announced policy, the actions are independent draws from $\pi_h(\cdot\mid s)$ and $\nu_h^{\boldsymbol\pi}(\cdot\mid s)$.
The induced state transition kernel is
\[
 P_h^{\boldsymbol\pi}(s'\mid s)\defeq
 \sum_{a\in\cA}\sum_{b\in\cB}
 \pi_h(a\mid s)\nu_h^{\boldsymbol\pi}(b\mid s)P_h(s'\mid s,a,b).
\]

\subsection{Leader values and quantal Stackelberg equilibrium}
For a fixed model $M$ and complete policy $\boldsymbol\pi$, define the leader's state-value and action-value functions by
\[
 \begin{aligned}
 W_h^{\boldsymbol\pi}(s)
 \defeq\E_{M,\boldsymbol\pi}\!\left[\sum_{j=h}^H Y_j\,\middle|\,s_h=s\right],\quad
 U_h^{\boldsymbol\pi}(s,a,b)
 \defeq\E_{M,\boldsymbol\pi}\!\left[\sum_{j=h}^H Y_j\,\middle|\,s_h=s,\ a_h=a,\ b_h=b\right].
 \end{aligned}
\]
These expectations refer to the process initialized at the displayed state or state-action tuple, including tuples not reached from $\rho_0$ under $\boldsymbol\pi$.
For a bounded function $f:\cS\to\R$, write $(P_hf)(s,a,b)\defeq\sum_{s'\in\cS}P_h(s'\mid s,a,b)f(s')$.
With $W_{H+1}^{\boldsymbol\pi}\equiv0$, the Bellman equations are
\begin{equation*}
 \begin{aligned}
 U_h^{\boldsymbol\pi}(s,a,b)
 &=u_h(s,a,b)+(P_hW_{h+1}^{\boldsymbol\pi})(s,a,b),\\
 W_h^{\boldsymbol\pi}(s)
 &=\sum_{a\in\cA}\sum_{b\in\cB}
       \pi_h(a\mid s)\nu_h^{\boldsymbol\pi}(b\mid s)
       U_h^{\boldsymbol\pi}(s,a,b).
 \end{aligned}
\end{equation*}
The expected cumulative reward over the $H$ steps and its optimal value are
\[
 J_M(\boldsymbol\pi)\defeq\E_{M,\boldsymbol\pi}\!\left[\sum_{h=1}^H Y_h\right]
   =\sum_{s\in\cS}\rho_0(s)W_1^{\boldsymbol\pi}(s),
 \qquad J_M^*\defeq\max_{\boldsymbol\pi\in\Pi}J_M(\boldsymbol\pi).
\]

The leader aims to choose a commitment policy that maximizes its expected cumulative reward under the follower's induced quantal response.
\begin{definition}[Quantal Stackelberg equilibrium]\label{def:qse}
A \emph{quantal Stackelberg equilibrium} (QSE) is a leader--follower policy pair $(\boldsymbol\pi^*,\boldsymbol\nu^*)$ satisfying
\[
 \boldsymbol\pi^*\in\argmax_{\boldsymbol\pi\in\Pi}J_M(\boldsymbol\pi),
 \qquad
 \boldsymbol\nu^*=\boldsymbol\nu^{\boldsymbol\pi^*}.
\]
\end{definition}

The optimal state values $W_h^*(s)\defeq\max_{\boldsymbol\pi\in\Pi}W_h^{\boldsymbol\pi}(s)$ admit a backward characterization.
Set $W_{H+1}^*\equiv0$ and define the optimal action-value functions and Bellman recursion by
\begin{equation}\label{eq:optimal-bellman}
 \begin{aligned}
 U_h^*(s,a,b)&=u_h(s,a,b)+(P_hW_{h+1}^*)(s,a,b),\\
 W_h^*(s)&=\max_{\pi\in\Delta(\cA)}
       \sum_{a\in\cA}\sum_{b\in\cB}\pi_a\nu_h(b\mid s,\pi)U_h^*(s,a,b).
 \end{aligned}
\end{equation}
The local commitment $\pi$ is the control in this Bellman recursion.
The induced rewards and transition probabilities average the original quantities under $\pi\otimes\nu_h(\cdot\mid s,\pi)$ and can depend nonlinearly on $\pi$.
For finite rationality parameters, the QR is continuous in the local commitment policy, so every maximum in \eqref{eq:optimal-bellman} is attained on the compact simplex.
Choosing a maximizing local policy at every state and step yields a complete policy that is optimal from every state and induces a QSE, with $J_M^*=\sum_{s\in\cS}\rho_0(s)W_1^*(s)$.
The leader's value functions use its original rewards $Y_h$.

\subsection{Markov games with linear structure}
We now impose linear structure on this Markov game to share information across state-action triples.
Let $d$ denote the feature dimension.\footnote{Distinct feature maps for the follower and the environment can be concatenated into a shared map, in which case $d$ bounds their joint rank.}
At each step $h\in[H]$, the feature vectors indexed by $(s,a,b)$ span a space of dimension $d_h\le d$.
Choosing coordinates on this span and padding with zeros gives a feature map $\phi_h:\cS\times\cA\times\cB\to\R^d$.

\begin{definition}[Markov game with linear structure]\label{def:linear-markov-game}
A Markov game has linear structure with respect to the feature maps $(\phi_h)_{h\in[H]}$ if,
for every $h\in[H]$, there
exists a parameter vector $\theta_h\in\R^d$ such that, for every continuation function $W:\cS\to[-H,H]$, there exists a vector $w_h^W\in\R^d$ such that the leader's Bellman backup and the follower reward differences satisfy
\begin{gather*}
 u_h(s,a,b)+(P_hW)(s,a,b)=\langle\phi_h(s,a,b),w_h^W\rangle,\\
 r_h(s,a,b)-r_h(s,a,b')=\langle\phi_h(s,a,b)-\phi_h(s,a,b'),\theta_h\rangle\in[-2,2]
\end{gather*}
for all $(s,a,b,b')\in\cS\times\cA\times\cB^2$.
We denote the coefficients in the resulting linear representations of the leader's reward function $u_h$ and transition kernel $P_h$ by $\xi_h\in\R^d$ and $\mu_h:\cS\to\R^d$, respectively (see \Cref{rem:bellman-linear-representation}).
\end{definition}

\subsection{Behavioral parameters and sparse commitments}\label{sec:structure}

For each $h\in[H]$, define the \emph{effective response parameter} $\vartheta_h\defeq\eta_h\theta_h$, and the feature difference subspace
\begin{gather*}
    \cL_h\defeq\operatorname{span}\{\phi_h(s,a,b)-\phi_h(s,a,b'):s\in\cS,\ a\in\cA,\ b,b'\in\cB\},
\end{gather*}
whose dimension $k_h\defeq\dim\cL_h$ is the \emph{response rank} at step $h$.
The quantal response is translation invariant: adding any term independent of the follower action $b$ to the follower reward function leaves the response to every mixed commitment unchanged.
Fix a baseline follower action $b_0\in\cB$.
For every state $s$, local commitment $\pi$, and follower action $b$, the logit response satisfies
\[
 \log\frac{\nu_h(b\mid s,\pi)}{\nu_h(b_0\mid s,\pi)}
 =\sum_{a\in\cA}\pi_a\langle\phi_h(s,a,b)-\phi_h(s,a,b_0),\vartheta_h\rangle.
\]
Hence, only the projection of $\vartheta_h$ onto $\cL_h$ affects response log odds.

Two admissible reward--rationality pairs that preserve these projected effective parameters induce the same response map and, with the same complete joint leader-reward/next-state kernels and initial distribution,
the same distribution of the observable $H$-step trajectory under every complete policy.
Therefore, the projected effective parameter contains all follower-side information needed to evaluate commitments, and separate identification of rationality and follower rewards is unnecessary (\Cref{thm:behavioral-quotient,cor:scale-nonidentification}).\footnote{\Cref{thm:envelope-equivalence} also distinguishes minimax comparison over a known rationality box from adaptation across its fixed-parameter slices.}

Behavioral equivalence also explains why re-estimating follower rewards need not correct a misspecified rationality input.
The bounds on follower reward differences restrict the class of response models attainable with a fixed rationality input.
In the construction of \Cref{prop:eta-misspec-frontier}, where candidate follower rewards are linear in the features and lie in a prescribed interval, an arbitrarily small fixed underestimate excludes the true response map from the nominal candidate class.
All candidate models favor the same commitment, which is suboptimal in the true game; learners whose decisions sufficiently track this common model optimum therefore incur linear regret.

To describe the true response geometry, define the \emph{response scales}
\begin{equation}\label{eq:effective-scale}
 \varsigma_h\defeq\max\left\{1,\frac{\eta_h}{2}
\max_{(s,a,b,b')\in\cS\times\cA\times\cB^2}|r_h(s,a,b)-r_h(s,a,b')|\right\},\qquad
 \varsigma_*\defeq\max_{h\in[H]} \varsigma_h,
\end{equation}
where $\eta_{\max}:=\max_{h\in[H]}\eta_h$ and $\varsigma_*\le\max\{1,\eta_{\max}\}$.
For every mixed commitment at step $h$, the difference between the largest and smallest true logits is at most $2\varsigma_h$.
Consequently, $\min_{b\in\cB}\nu_h(b\mid s,\pi)\ge B^{-1}e^{-2\varsigma_*}$ for every $(h,s,\pi)\in[H]\times\cS\times\Delta(\cA)$.

The mixed comparator also admits a useful support reduction.
Write $\Pi_{\rm sp}=\{\pi\in\Delta(\cA):|\supp \pi|\le\min\{A,B\}\}$.
At every state and step, an optimal commitment can be chosen in $\Pi_{\rm sp}$, as proved in \Cref{thm:sparse-optimum}.
Fixing the $(B-1)$ response log odds of an optimal commitment keeps the response distribution unchanged, leaving a linear objective over the simplex intersected with at most $(B-1)$ additional affine equality constraints.
An optimal extreme point of this intersection has at most $B$ positive coordinates.
Restricting each local commitment to $\Pi_{\rm sp}$ therefore preserves the QSE value $J_M^*$.

\subsection{Online learning protocol and regret}\label{sec:online-protocol}

We consider online reinforcement learning over $T$ episodes of a fixed game.
The learner knows the feature maps but not the reward functions or transition kernels.
Before episode $t\in[T]$, the learner selects and announces a policy $\boldsymbol\pi^t\in\Pi$ based on the interaction history and keeps it fixed throughout the episode.
Let $\cF_{t,0}$ be the $\sigma$-field generated by the completed history, the learner's private randomization used so far, and this announced policy, before the initial state is drawn.
Conditional on $\cF_{t,0}$, the initial state is drawn from $\rho_0$, which need not be known to the learner.
At a visited state $s_h^t$, write $\pi_{t,h}\defeq\pi_h^t(\cdot\mid s_h^t)$ for the local commitment specified by the announced policy.
Conditional on the history through the current state and the announced policy, the action pair has joint law $(a_h^t,b_h^t)\sim\pi_{t,h}\otimes\nu_h(\cdot\mid s_h^t,\pi_{t,h})$.
Let $\mathcal F^a_{t,h}$ denote the $\sigma$-field generated by the history after both actions have been revealed and before the outcome is observed, including the learner's randomization used so far.
Conditional on $\mathcal F^a_{t,h}$, the leader reward and successor state have the environmental kernel at the realized state-action triple.
The learner observes $(s_h^t,a_h^t,b_h^t,Y_h^t,s_{h+1}^t)$, but not the follower's realized rewards.

We measure performance across the $T$ episodes by cumulative regret
\[
 \Reg(T)\defeq\sum_{t=1}^T\bigl[J_M^*-J_M(\boldsymbol\pi^t)\bigr] \in [0,2HT] .
\]
Each summand is the loss in expected episode return of the announced policy relative to the QSE value.
The benchmark optimizes over the full continuous mixed-policy class $\Pi$ in \Cref{def:qse}.
By the support reduction above, the learning algorithm can optimize over $\Pi_{\rm sp}$ at every state and step while retaining the original continuous mixed-policy benchmark.
When a learning algorithm $\mathsf A$ must be explicit, we write $\Reg_{\mathsf A}(T)$ for its cumulative regret.

\subsection{Minimax comparison classes}

For the online learning problem, let $\mathfrak A_{\mathrm{agn}}$ denote the class of possibly randomized learning rules that map public inputs and completed observable histories to policies in $\Pi$, without taking the rationality parameter or an upper bound on it as input.
In the main setting, the public inputs are the finite spaces, feature maps, episode count $T$, and any specified confidence parameter $\delta\in(0,1)$.
Let $\mathfrak A_{\mathrm{rev}}$ denote the corresponding class of rules that additionally receive $\boldsymbol\eta$ before interaction.
For a declared class $\mathfrak M_{\boldsymbol\eta}$ at a fixed rationality parameter, define the worst-case expected regret of a learner $\mathsf A$ and the \emph{revealed-rationality minimax risk}, respectively, by
\[
\begin{aligned}
 \mathcal U_T(\mathsf A,\boldsymbol\eta;\mathfrak M_{\boldsymbol\eta})
 \defeq\sup_{M\in\mathfrak M_{\boldsymbol\eta}}\E_M\!\left[\Reg_{\mathsf A}(T)\right],\qquad
 \mathcal R_T^{\rm rev}(\boldsymbol\eta;\mathfrak M_{\boldsymbol\eta})
 \defeq\inf_{\mathsf A\in\mathfrak A_{\mathrm{rev}}}
       \mathcal U_T(\mathsf A,\boldsymbol\eta;\mathfrak M_{\boldsymbol\eta}).
\end{aligned}
\]
The expectation includes the randomness of the learner and the observations.
We suppress the class argument when it is specified by the surrounding statement.
When the rationality parameter is the same at every step, $\eta$ abbreviates $\boldsymbol\eta=\eta\mathbf1_H$ in this notation.

For fixed $(d,H,S,A,B)$ and rationality parameter $\boldsymbol\eta$, let $\mathfrak M^{\rm lin}(d,H,S,A,B;\boldsymbol\eta)$ be
the class of Markov games satisfying \Cref{def:linear-markov-game}.
This class ranges over all feature maps with stepwise ranks at most $d$ and all compatible choices of follower reward functions, $(\theta_h,\xi_h,\mu_h)_{h\in[H]}$, environmental kernels, and initial distributions.
The revealed-rationality minimax risk over this class is
\begin{equation*}
 \mathfrak R_T^{\mathrm{rev,lin}}(\boldsymbol\eta)
 \defeq\inf_{\mathsf A\in\mathfrak A_{\mathrm{rev}}}
   \sup_{M\in\mathfrak M^{\rm lin}(d,H,S,A,B;\boldsymbol\eta)}
       \E_M\!\left[\Reg_{\mathsf A}(T)\right].
\end{equation*}
Our upper bound fixes one rule in $\mathfrak A_{\mathrm{agn}}$ and then applies to every finite rationality parameter.

\section{Rationality-Agnostic Optimistic Value Iteration}\label{sec:algorithm}

In this section, we present our main algorithm, RAGO (\Cref{alg:RAGO}), which does not take the rationality vector or an upper bound on the effective response scales as input.
The algorithm has three components: selection of the response domain, estimation of the response and environment, and optimistic planning with policy execution.
The domain is selected once before interaction; estimation, planning, and execution then repeat over episodes.
The algorithm uses exact optimization over finite-dimensional compact candidate and commitment sets.

\subsection{Selection of response domains}\label{sec:public-costs}

Before interaction, RAGO selects the stepwise response radii by comparing their learning costs with a public budget set by the statistical and environment-learning terms.
This comparison uses only the features, $T$, $\delta$, and allocation weights.
Whenever a common radius is feasible, each step with positive response rank retains the largest affordable common radius and can enlarge it using its budget share.

\paragraph{Response parameterization.}
The response map in \Cref{sec:structure} depends only on the projected effective parameters, whose scale is unknown.

Let $x_1,\ldots,x_m$ be feature rows expressed in orthonormal coordinates on their $q$-dimensional span, with $q>0$.
Define their determinant-based normalization by
\begin{equation}\label{eq:determinant-normalization}
 w \in \argmax_{u\in\Delta_m}
 \det\left(\sum_{i=1}^m u_i x_i x_i^\top\right),\qquad
 G = \sum_{i=1}^m w_i x_i x_i^\top,\qquad
 \widetilde x_j = \frac{G^{-1/2}x_j}{\sqrt q},\quad j\in[m].
\end{equation}
The matrix $G$ is positive definite, and $\widetilde x_j$ is the $j$-th normalized row with $\|\widetilde x_j\|_2\le1$.
A linear function $x_j^\top\gamma$ with $\gamma\in\R^q$ is then represented in the normalized coordinates by the coefficient $\sqrt q G^{1/2}\gamma$, whose norm is at most $\sqrt q K$ whenever $|x_j^\top\gamma|\le K$ for every $j$ (\Cref{d018:lem:normalization}).
For $k_h>0$, apply this normalization to the feature differences $\phi_h(s,a,b)-\phi_h(s,a,b_0)$ on their span $\cL_h$.
Write $\varphi_h(s,a,b)\in\R^{k_h}$ for the resulting rows, which satisfy $\|\varphi_h(s,a,b)\|_2\le1$ and $\varphi_h(s,a,b_0)=0$.
Let $\beta_h^\star\in\R^{k_h}$ denote the transformed coefficient of the projection of $\vartheta_h$ onto $\cL_h$.
The change of coordinates is invertible on the contrast span and preserves all response log odds.
For a local commitment policy $\pi\in\Delta(\cA)$ and a response parameter $\beta\in\R^{k_h}$, set
\[
    \nu_{h,\beta}(b\mid s,\pi)=\frac{\exp\{\varphi_h(s,\pi,b)^\top\beta\}}{\sum_{b'\in\cB}\exp\{\varphi_h(s,\pi,b')^\top\beta\}},\quad
    \text{where }~
    \varphi_h(s,\pi,b)=\sum_{a\in\cA}\pi_a \varphi_h(s,a,b).
\]
For a radius $\zeta\ge1$, define the response parameter set
\[
 \Theta_{h,\zeta}\defeq\{\beta\in\R^{k_h}:|\varphi_h(s,a,b)^\top\beta|\le2\zeta\ \text{for all }(s,a,b)\in\cS\times\cA\times\cB\}.
\]
If $\varsigma_h\le\zeta$, then $\beta_h^\star\in\Theta_{h,\zeta}$ at that step and $\|\beta_h^\star\|_2\le2\zeta\sqrt{k_h}$ by \Cref{d018:lem:normalization}.\footnote{For $\zeta\ge1$, the set $\Theta_{h,\zeta}$ is closed and every element has norm at most $2\zeta\sqrt{k_h}$. Hence, it is compact in $\R^{k_h}$.}
At a step with $k_h=0$, the response is known to be uniform; set $\beta_h^\star=0$ and $\Theta_{h,\zeta}=\{0\}\subset\mathbb R^0$.
The response confidence set $\cC_{t,h}$ for episode $t$, defined for positive rank in \Cref{sec:algorithm-confidence}, is also $\{0\}$, so likelihood fitting and its ridge calculation are omitted.
A radius vector $\mathbf z=(z_h)_{h\in[H]}\in[1,\infty)^H$ specifies the product $\prod_{h\in[H]}\Theta_{h,z_h}$ of the stepwise response parameter sets; we refer to this product as a \emph{response rectangle}.

For a sufficiently large numerical constant $c_0$, define the logarithmic factor
\begin{equation}\label{eq:main-log}
 L=1+\log\left(c_0(T+1)^{12}(H+1)^4(d+1)^4(S+1)^4(A+1)^4(B+1)^4 \delta^{-1}\right).
\end{equation}
We write $\widetilde O$ for bounds that suppress logarithms of these displayed parameters and, when explicitly present in a bound, of $1+\eta_{\max}$.

\paragraph{Response costs.}
Larger candidate radii allow a wider range of response models but can increase the cost of learning the response.
The direct, rank-based and support-projected costs below are alternative additive terms in a bound on cumulative response prediction error.
On the likelihood-fit event, if $\varsigma_h\le z_h\le H(T+1)$ at each step with $k_h>0$, all three apply to the same sequence of fitted models along the executed sparse commitments (\Cref{r5:lem:any-candidate}).
We first define the direct and rank-based costs and then the stepwise projected cost.

For distributions $p,\nu\in\Delta(\cB)$, write $h^2(p,\nu)=\tfrac12\sum_{b\in\cB}(\sqrt{p_b}-\sqrt{\nu_b})^2$ for their squared Hellinger distance.
For a sufficiently large numerical constant $c_{\rm fit}$, let $B_{0,h}=c_{\rm fit}(k_h+1)L$ be the step-$h$ allowance in \eqref{d018:eq:allfit} for the cumulative squared Hellinger error between the true response and a current candidate evaluated on past queries.
For a candidate radius $z\ge1$
and a step $h$ with $k_h>0$, define the direct and rank-based response costs by
\begin{align*}
 \mathsf C^{\rm exp}_{h,z}&=C\left[k_h(k_h+1)L^2+B^2e^{2z}k_h(k_h+1)L^3\right],\\
 \mathsf C^{\rm rank}_{h,z}&=C\left[k_h(k_h+1)L^2+B(B_{0,h}+1)(1+k_hL)N^{\rm rank}_{h,z}\right],
\end{align*}
where $N^{\rm rank}_{h,z}:=(1+Cz)^{k_h}$ bounds the number of cells in a cover of $\Theta_{h,z}$, with the log odds relative to $b_0$ varying by at most a numerical constant within each cell at every state and commitment.
This bound is nondecreasing in $z$.

For $h\in[H]$, $s\in\cS$, and a local action support $I\subseteq\cA$, define the dimension of the span of feature differences on that support by
\[
 \rho_{h,s,I}=\dim\operatorname{span}\{\phi_h(s,a,b)-\phi_h(s,a,b'):a\in I,\ b,b'\in\cB\}.
\]
For every $\beta\in\Theta_{h,z}$, the log probability ratios relative to the fixed reference follower action $b_0$ lie in $[-2z,2z]$ at every state and local commitment.
For each $(h,s,I)$ with $\rho_{h,s,I}>0$,
the $\rho_{h,s,I}$-dimensional projected parameter set governing the log odds at $s$ on support $I$ can be covered by at most $(1+Cz)^{\rho_{h,s,I}}$ cells.
Within each cell, these log probability ratios vary by at most a numerical constant for every commitment supported on $I$ (\Cref{d018:thm:projected-fit}).
Define an upper bound $\mathsf N_h(z)$ on the total number of cells in the projected covers and the associated response costs by
\begin{align}
 \mathsf N_h(z)&=1+\sum_{\substack{s\in\cS,\ I\subseteq\cA:\ 1\le |I|\le\min\{A,B\}\\\rho_{h,s,I}>0}}(1+Cz)^{\rho_{h,s,I}},\label{eq:local-fees}\\
 \overline{\mathsf C}_h^{\rm proj}(z)&=C\left[k_h(k_h+1)L^2+B(B_{0,h}+1)(1+k_hL)\mathsf N_h(z)\right],\nonumber\\
 \overline{\mathsf C}_h(z)&=\min\{\mathsf C^{\rm exp}_{h,z},\mathsf C^{\rm rank}_{h,z},\overline{\mathsf C}_h^{\rm proj}(z)\}.\nonumber
\end{align}
At $k_h=0$, set all response costs to zero, because the response is known.
Since $\rho_{h,s,I}\le\min\{k_h,|I|(B-1)\}$,
\begin{equation}\label{eq:P-fixed-B}
 \mathsf N_h(z)\le 1+S\sum_{j=1}^{\min\{A,B\}}\binom Aj(1+Cz)^{\min\{k_h,j(B-1)\}}.
\end{equation}
The support restriction bounds the covering exponent by $B(B-1)$, independently of $d$, so the projected cost is polynomial in the remaining parameters for each fixed $B$.
The direct and rank-based costs can be smaller in some parameter regimes.
The allocation below uses the stepwise costs $\overline{\mathsf C}_h$, evaluated from the displayed formulas, which use cell-count bounds without constructing the covers.
Fix a numerical constant $C$ large enough for all three response error bounds and use this same convention throughout the radius choice and the regret bounds.
Let $\mathcal J=\{h\in[H]:k_h>0\}$ be the set of positive-rank response steps (the active steps), and let $\ell_h=H-h+1$ denote the remaining horizon length.

\paragraph{Allocation across steps.}
The public cost budget for selecting response radii incorporates the environment-learning allowance
\begin{equation}\label{eq:environment-allowance}
 E_{\rm rb}=C_E(d+1)(d+S+2)(H+1)^3L^6.
\end{equation}
Set
\begin{equation}\label{eq:public-budget}
\begin{aligned}
 a_0&=C_a d\sqrt H\,L^6,\quad & e_{\mathrm{env}}&=E_{\rm rb}/(2H),\quad &w_T&=a_0\sqrt T+e_{\mathrm{env}},\\
 c_h(z)&= C_c\ell_h H^{-1} \overline{\mathsf C}_h(z),\quad &c_\Sigma(z)&=\sum_{h\in\mathcal J}c_h(z),\quad &Z_T&=H(T+1).
\end{aligned}
\end{equation}
Fix sufficiently large numerical constants $C_E$, $C_a$, and $C_c$.
The budget $w_T$ and the stepwise costs $c_h(z)$ are expressed in units of regret divided by $2H$.
The factor $\ell_h/H$ accounts for the range of the step-$h$ value test in these units.
The active costs are continuous and nondecreasing, with $c_h(z)\ge z/H$ for $z\ge1$.
For $\mathcal J\ne\varnothing$, choose any positive public allocation weights $\omega=(\omega_h)_{h\in\mathcal J}$ summing to one, for example, the uniform
weights $\omega_h=1/|\mathcal J|$.
If $c_\Sigma(1)\le w_T$, define the common radius $z_0$ and, for each $h\in\mathcal J$, the stepwise radius $z_h^\omega$ and the selected radius $\widehat z_h$ by
\begin{equation}\label{eq:allocation}
\begin{aligned}
 z_0&=\max\{z\in[1,Z_T]:c_\Sigma(z)\le w_T\},\\
 z_h^\omega&=\max\{z\in[1,Z_T]:c_h(z)\le\omega_hw_T\}, \qquad
 \widehat z_h=\max\{z_0,z_h^\omega\},
\end{aligned}
\end{equation}
with $z_h^\omega=1$ if its defining set is empty.
If $c_\Sigma(1)>w_T$, set every $\widehat z_h=1$.
If $\mathcal J$ is empty, use the known uniform response and omit this allocation.
Set $\widehat z_h=1$ at steps with $k_h=0$.
The learner uses the fixed radius vector $\widehat{\mathbf z}\defeq(\widehat z_h)_{h\in[H]}$ throughout learning.
Whenever $z_0$ is defined, every active step retains at least the common radius.
In that case, the total selected cost is at most $2w_T$ because the common radius costs at most $w_T$ and the steps with $z_h^\omega>z_0$ use at most their combined budget shares for the enlargement.

We call the implementation on a fixed response rectangle the \emph{base learner}.

\subsection{Response and environment estimation}\label{sec:algorithm-confidence}

The algorithm learns the follower response and the environment jointly from all completed episodes, then plans optimistically within their confidence sets.

\paragraph{Response confidence sets.}
In RAGO, the step-$h$ likelihood fit below uses $\zeta=\widehat z_h$.
For $k_h>0$, define the ridge parameter and negative log likelihood by
\begin{equation}\label{eq:response-likelihood}
 \lambda_h^F=[k_h(1+\zeta)^2]^{-1},\qquad
 \mathcal N^F_{t,h}(\beta)=-\sum_{i=1}^{t-1}\log \nu_{h,\beta}(b_h^i\mid s_h^i,\pi_{i,h}).
\end{equation}
The regularized objective, its minimizer, and the confidence set are
\begin{gather}
 L^F_{t,h}(\beta)=\mathcal N^F_{t,h}(\beta)+\lambda_h^F\|\beta\|_2^2/2,\qquad
 \gamma_{t,h}\in\argmin_{\beta\in\Theta_{h,\zeta}}L^F_{t,h}(\beta),\nonumber\\
 \cC_{t,h}=\{\beta\in\Theta_{h,\zeta}:L^F_{t,h}(\beta)-L^F_{t,h}(\gamma_{t,h})\le c_F(k_h+1)L\}.
 \label{d018:eq:confidence}
\end{gather}
Here, $c_F$ is a sufficiently large numerical constant.
The likelihood uses the observed follower actions and the corresponding local commitments at the states visited in earlier episodes.
The continuous objective attains its minimum on the compact set $\Theta_{h,\zeta}$, and its minimizer belongs to $\cC_{t,h}$ on every history.

\paragraph{Environment estimates.}
Because $P_h\mathbf{1}=1$, the constant function has a linear representation in the original features, so the known affine preprocessing of the observed leader reward $Y$ to $\bar Y=(Y+1)/2\in[0,1]$ preserves linear realizability.\footnote{Regret in the original reward units is twice the regret computed with $\bar Y$.}

The environment module uses unweighted reward regression and \emph{frozen-weight transition regression} on completed episodes.
Apply the normalization in \eqref{eq:determinant-normalization} separately at each step to the original feature vectors on their span,
and write $\psi_h(v)\in\R^{d_h}$ for the resulting feature row at $v=(s,a,b)$, with $\|\psi_h(v)\|_2\le1$.
In these coordinates, the shifted mean reward $\bar u_h=(u_h+1)/2$, $P_hf$, and $P_h(f^2)$ have coefficient norms at most $\sqrt d$, $H\sqrt d$, and $H^2\sqrt d$, respectively, for $f\in[0,H]^{\cS}$.
For a completed episode $i$, write $\psi_{i,h}=\psi_h(s_h^i,a_h^i,b_h^i)$ and $\bar Y_h^i=(Y_h^i+1)/2$.
Let $\sigma_{i,h}^2$ be the stored transition-weight parameter for that observation, constructed in \Cref{sec:optimistic-planning} and never changed retrospectively.
The corresponding regression weight is $1/\sigma_{i,h}^2$.
Before episode $t$, form the design matrices, reward estimate, and weighted transition regression
\begin{equation}\label{d019:eq:regressions}
\begin{aligned}
 \Lambda_{t,h}&=I+\sum_{i<t}\psi_{i,h}\psi_{i,h}^\top,
 &\Sigma_{t,h}&=H^{-2}I+\sum_{i<t}\frac{\psi_{i,h}\psi_{i,h}^\top}{\sigma_{i,h}^2},\\
 \widehat u_{t,h}(v)&=\psi_h(v)^\top\Lambda_{t,h}^{-1}\sum_{i<t}\psi_{i,h}\bar Y_h^i,
 &\Phat_{t,h}f(v)&=\psi_h(v)^\top\Sigma_{t,h}^{-1}
 \sum_{i<t}\frac{\psi_{i,h} f(s_{h+1}^i)}{\sigma_{i,h}^2},
\end{aligned}
\end{equation}
where $f:\cS\to\R$ is a successor-state function and the weighted regression estimates $(P_hf)(v)$.
For variance estimation, define the coarse, unweighted transition regression
\begin{equation}\label{d019:eq:coarse-reg}
 \Pcoarse_{t,h}f(v)=\psi_h(v)^\top\Lambda_{t,h}^{-1}
 \sum_{i<t}\psi_{i,h}f(s_{h+1}^i).
\end{equation}

For a positive definite matrix $M$, write $\|x\|_M=(x^\top Mx)^{1/2}$.
With $L$ from \eqref{eq:main-log}, define the radii, tuning parameters, and uncertainty norms by
\begin{align}
 \beta_R&=c_R\sqrt{d+1}\,L,
 &\beta_E&=c_E\sqrt{d+1}\,L,\nonumber
\\
 \mathsf a_E&=c_A\left(1+\frac{S+1}{d+1}\right),\quad \kappa_E=c_\kappa\sqrt{d+1}\,\mathsf a_E L,
 &D&=(d+S+1)L,\nonumber
\\
 \eps&=\{(T+1)^4(H+1)^4(\mathsf a_E+\kappa_E+1)^2\}^{-1},
 &u_{t,h}(v)&=\norm{\psi_h(v)}_{\Sigma_{t,h}^{-1}},\nonumber
\\
 v_{t,h}(v)&=\norm{\psi_h(v)}_{\Lambda_{t,h}^{-1}},
 &b_{t,h}(v)&=\beta_R v_{t,h}(v)+\beta_E u_{t,h}(v).
 \label{eq:environment-tuning}
\end{align}
All numerical constants in the environment estimates and weights are chosen to be sufficiently large and fixed before interaction.
The two summands in $b_{t,h}$ are the reward and transition bonuses, based on the unweighted norm $v_{t,h}$ and the weighted norm $u_{t,h}$, respectively.
The corresponding confidence bounds are proved in Appendix~\ref{app:control}.
The backward pass evaluates $\Phat_{t,h}$ at its current upper and lower continuation functions.

\subsection{Optimistic planning and execution}\label{sec:optimistic-planning}

RAGO combines likelihood-based estimation of the follower response with reward and transition regression, using optimistic backward induction to choose the leader's commitment policy.

\paragraph{Optimistic value iteration.}
We use bars for leader values in shifted-reward units: for $h\in[H+1]$,
\[
 \bar W_h^{\boldsymbol\pi}(s)=\tfrac12\bigl(W_h^{\boldsymbol\pi}(s)+H-h+1\bigr),
 \qquad \bar W_h^*(s)=\tfrac12\bigl(W_h^*(s)+H-h+1\bigr).
\]
The action values satisfy the same affine relation for $h\in[H]$, so the planner below uses $\bar U$ for action-value estimates and $\bar W$ for state-value bounds.

For real numbers $\ell\le u$, define the truncation operator of any $x\in\R$ by $\operatorname{Trunc}_{[\ell,u]}(x)\defeq\min\{\max\{x,\ell\},u\}$.
For functions, the operator acts pointwise.

Initialize $M_{0,h}^+(s)=H-h+1$ and $M_{0,h}^-(s)=0$.
Before episode $t$, set $\bar W_{t,H+1}^{\pm}=0$ and work backward through $h=H,\ldots,1$.
For $v=(s,a,b)$, compute the action-value arrays
\begin{equation}\label{eq:action-value-arrays}
 \bar U_{t,h}^{\pm}(v)=\operatorname{Trunc}_{[0,H-h+1]}
 \left(\widehat u_{t,h}(v)+(\widehat P_{t,h}\bar W_{t,h+1}^{\pm})(v)\pm b_{t,h}(v)\right).
\end{equation}
For each state $s$ and commitment $\pi\in\Pi_{\rm sp}$,
define upper and lower estimates of the leader's value of choosing that commitment and then continuing optimally by
\begin{align*}
 F_{t,h}^{+}(s,\pi)&=\max_{\beta\in\cC_{t,h}}\sum_{a\in\cA,\,b\in\cB}\pi_a\nu_{h,\beta}(b\mid s,\pi)\bar U_{t,h}^{+}(s,a,b),\\
 F_{t,h}^{-}(s,\pi)&=\min_{\beta\in\cC_{t,h}}\sum_{a\in\cA,\,b\in\cB}\pi_a\nu_{h,\beta}(b\mid s,\pi)\bar U_{t,h}^{-}(s,a,b),
\end{align*}
and set $M_{t,h}^{\pm}(s)=\max_{\pi\in\Pi_{\rm sp}}F_{t,h}^{\pm}(s,\pi)$.
At a given query, choose a response-parameter optimizer for each of $F_{t,h}^+$ and $F_{t,h}^-$ using fixed measurable tie-breaking.
These choices are the optimistic and pessimistic response candidates, respectively.
Choose $\pi_h^t(\cdot\mid s)\in\argmax_{\pi\in\Pi_{\rm sp}}F_{t,h}^{+}(s,\pi)$ for every state $s$.
To retain the strongest value bounds obtained so far, define the \emph{statewise envelopes}
\begin{equation}\label{eq:scalar-envelope-main}
 \bar W_{t,h}^{+}(s)=\min_{k\in\{0,\ldots,t\}}M_{k,h}^{+}(s),\qquad
 \bar W_{t,h}^{-}(s)=\max_{k\in\{0,\ldots,t\}}M_{k,h}^{-}(s).
\end{equation}
The state envelopes retain earlier value bounds while the executed commitment maximizes the current optimistic objective.

\paragraph{Transition weight formation.}
After the backward pass define the nonnegative truncated continuation gap
\begin{equation*}
 D_{t,h+1}(s)=\clip{\bar W_{t,h+1}^+(s)-\bar W_{t,h+1}^-(s)}H.
\end{equation*}
Set $f=\bar W_{t,h+1}^+$.
For every triple $v$, estimate the variance of $f$ and the expected continuation gap under $P_h(\cdot\mid v)$, then form the transition-weight parameter:
\begin{align}
 m_1(v)&=\clip{\Pcoarse_{t,h}f(v)}H, \qquad
 m_2(v)=\clip{\Pcoarse_{t,h}(f^2)(v)}{H^2},\nonumber\\
 \widehat v_{t,h}(v)&=\clip{m_2(v)-m_1(v)^2
   +c_vH^2\{\sqrt D\,v_{t,h}(v)+\eps\}}{H^2},\nonumber\\
 \widehat g_{t,h}(v)&=\clip{\Phat_{t,h}D_{t,h+1}(v)+2\beta_Eu_{t,h}(v)}H,\nonumber\\
 \sigma_{t,h}^2(v)&=
 \max\left\{
 1, 4\widehat v_{t,h}(v),
 4\mathsf a_E H\widehat g_{t,h}(v), 4\kappa_E H u_{t,h}(v) \right\}.
 \label{d019:eq:weights}
\end{align}
The four terms in the maximum provide a positive floor and control estimated variance, continuation uncertainty, and local range, respectively.
All these functions are computed from completed episodes and the current value bounds before episode $t$.

\paragraph{Policy execution and data collection.}
Before episode $t$, the learner announces the complete policy $\boldsymbol\pi^t$ and keeps it fixed throughout the episode.
At step $h$, it executes $\pi_h^t(\cdot\mid s_h^t)$ and observes $(a_h^t,b_h^t)$.
It then stores $\sigma_{t,h}^2=\sigma_{t,h}^2(s_h^t,a_h^t,b_h^t)$ before observing $(Y_h^t,s_{h+1}^t)$.
The observations and stored weights are appended to the history for the next episode.

\paragraph{Complete algorithm.}
We formalize our algorithm, \textbf{R}ationality-\textbf{AG}nostic \textbf{O}ptimistic Value Iteration for QSE (\textbf{RAGO}) in \Cref{alg:RAGO}.

\begin{algorithm}[H]
\caption{\textbf{RAGO} (Rationality-Agnostic Optimistic Value Iteration for QSE)}
\label{alg:RAGO}
\KwIn{Finite spaces, feature maps, $d,H,T,\delta$, and allocation weights $\omega$.}
\tcp{Response-domain selection (\Cref{sec:public-costs})}
For each step $h$, construct the environment features $\psi_h$ and, if $k_h>0$, the response features $\varphi_h$ by \eqref{eq:determinant-normalization}\;
Compute the stepwise response costs $c_h(\cdot)$ and public budget $w_T$ from \eqref{eq:public-budget} and select the response radii $\widehat{\mathbf z}$ by \eqref{eq:allocation} and its boundary conventions\;
\blck
Initialize $M_{0,h}^+(s)=H-h+1$, $M_{0,h}^-(s)=0$, and use $\Theta_{h,\widehat z_h}$ and ridge $[k_h(1+\widehat z_h)^2]^{-1}$ at each active step\;
\For{$t=1,\ldots,T$}{
\tcp{Response and environment estimation (\Cref{sec:algorithm-confidence})}
Using completed episodes, form the likelihood sets \eqref{d018:eq:confidence}, regressions \eqref{d019:eq:regressions}--\eqref{d019:eq:coarse-reg}, and bonuses \eqref{eq:environment-tuning}, keeping all stored transition weights fixed\;
\tcp{Optimistic planning and execution (\Cref{sec:optimistic-planning})}
Run the optimistic backward planner \eqref{eq:action-value-arrays}--\eqref{eq:scalar-envelope-main}\;
Form the transition-weight functions \eqref{d019:eq:weights}\;
Announce the complete policy $\boldsymbol\pi^t$ and keep it fixed throughout the episode\;
Observe the initial state $s_1^t$ drawn from $\rho_0$\;
\For{$h=1,\ldots,H$}{
Execute $\pi_h^t(\cdot\mid s_h^t)$ and observe $(a_h^t,b_h^t)$\;
Store $\sigma_{t,h}^2=\sigma_{t,h}^2(s_h^t,a_h^t,b_h^t)$ before observing $(Y_h^t,s_{h+1}^t)$; append the observations and frozen weight\;
}
}
\end{algorithm}

\section{Minimax Regret Guarantees and Analysis}\label{sec:main-result}

We first establish RAGO's regret guarantee and illustrate the benefit of stepwise radius allocation.
We then compare its leading statistical rate with the revealed-rationality benchmark and explain the analysis.

\subsection{The rationality-agnostic upper bound}\label{sec:regret-upper}
Our rationality-agnostic algorithm (\Cref{alg:RAGO}) satisfies
\[
 \Reg(T)\le\min\left\{
 \widetilde O(dH^{3/2}\sqrt T)
 +\operatorname{poly}_B\!\left(d,H,S,A,\eta_{\max},\log(T/\delta)\right),\,2HT\right\}
\]
with probability at least $1-\delta$ (\Cref{thm:RAGO-regret}).
For fixed $B$, the additive term is polynomial in the displayed arguments.
For fixed structural parameters, rationality, and $\delta$, it grows only polylogarithmically with $T$, so the statistical term eventually dominates.
For smaller $T$, the bound $2HT$ may be tighter.

The costs and allocation in \Cref{sec:public-costs} make this guarantee explicit.

For analysis only, use the effective step scales $\boldsymbol\varsigma=(\varsigma_h)$ in \eqref{eq:effective-scale} and $\varsigma_*=\max_{h\in[H]}\varsigma_h$.
Define the cost associated with these response scales by
\begin{equation}\label{eq:profile-cost}
 D_\omega(\boldsymbol\varsigma)=\min\left\{c_\Sigma(\varsigma_*),\
 \max\Big\{c_\Sigma(1),\max_{h\in\mathcal J} \omega_h^{-1} c_h(\varsigma_h) \Big\}\right\};
\end{equation}
set $D_\omega=0$ when $\mathcal J$ is empty.
The first term in the minimum defining $D_\omega(\boldsymbol\varsigma)$ is the cost of using the largest true response scale at every active step.
The second is the budget threshold for the stepwise cost comparison: each step's cost is divided by its budget share $\omega_h$, and the total budget must also cover $c_\Sigma(1)$.
In general, $D_\omega$ depends on the true response scales as well as on the features, the allocation weights, $T$, and $\delta$.
Write $x_+=\max\{x,0\}$ for the positive part of a real number $x$.

\begin{theorem}[Rationality-agnostic regret guarantee]\label{thm:RAGO-regret}
For any
Markov game in \Cref{sec:model} satisfying \Cref{def:linear-markov-game}
with rationality parameter $\boldsymbol\eta\in(0,\infty)^H$, any episode budget $T\ge1$, and any failure probability $\delta\in(0,1)$,
RAGO (\Cref{alg:RAGO}) satisfies, with probability at least $1-\delta$,
\begin{equation}\label{eq:RAGO-regret-bound}
 \Reg(T)\le 2H\min\left\{
 3w_T+ a_0^{-2} (D_\omega(\boldsymbol\varsigma)-e_{\mathrm{env}})_+^2,\ T\right\}.
\end{equation}
If
\begin{equation}\label{eq:stepwise-budget}
 \min\{c_\Sigma(\varsigma_h),\omega_h^{-1}c_h(\varsigma_h)\}
 \le w_T,\qquad \forall h\in\mathcal J,
\end{equation}
then on the same event,
\begin{equation}\label{eq:affordable}
 \Reg(T)\le\min\{6Hw_T,2HT\}
 \le 6C_a dH^{3/2}\sqrt T\,L^6+3E_{\rm rb}.
\end{equation}
\end{theorem}
For $m=|\mathcal J|\ge1$ and uniform allocation weights,
\begin{equation}\label{eq:cost-comparison}
 \sum_{h\in\mathcal J} c_h(\varsigma_h)\le D_\omega(\boldsymbol\varsigma)
 \le\min\Bigg\{c_\Sigma(\varsigma_*),\ m\sum_{h\in\mathcal J} c_h(\varsigma_h)\Bigg\}.
\end{equation}
Under \eqref{eq:stepwise-budget}, in particular when $D_\omega(\boldsymbol\varsigma)\le w_T$, the sharper bound \eqref{eq:affordable} recovers the minimax statistical term with the environment allowance $3E_{\rm rb}$.
This statistical term depends on $S,A,B$ only through $L$ and is independent of $\boldsymbol\eta$.
If $D_\omega(\boldsymbol\varsigma)>w_T$, then $D_\omega(\boldsymbol\varsigma)-e_{\mathrm{env}}>a_0\sqrt T$, so the minimum in \eqref{eq:RAGO-regret-bound} yields the deterministic cap $2HT$.
\Cref{app:RAGO-regret-proof} proves this guarantee by combining the valid-rectangle analysis with the deterministic regret cap.

\paragraph{Model extension.}
The guarantees of \Cref{thm:RAGO-regret} also hold under the following relaxation of the model in \Cref{sec:model}.
The joint law of the leader reward and successor may depend on the history, with the initial-state and conditional action laws as in \Cref{sec:online-protocol}.
For every announced policy, conditional on the full history through the current actions (including the learner's randomization up to that point), the realized leader reward lies in $[-1,1]$ with conditional mean $u_h(s,a,b)$ and the successor has conditional law $P_h(\cdot\mid s,a,b)$ at the realized triple $(s,a,b)$.
These conditions yield the same Bellman equations for every announced policy.

\subsection{An example with heterogeneous rationality}\label{sec:heterogeneous-example}

A small example shows how stepwise allocation can improve the regret bound.
Take $H=S=A=2$, $B=3$, and fix feature maps with ranks five and three and response ranks four and one at the two steps.\footnote{The explicit rows and calculations are given in \Cref{mat:heterogeneous-certificate}.}
Let $R\ge1$ and take $\boldsymbol\eta=(1,R)$, $T=\lceil R^3\rceil$, $\delta=(T+1)^{-3}$ and equal allocation weights.
We have $D_{(1/2,1/2)}(\boldsymbol\varsigma)\le CRL^2$ uniformly over all admissible models on these feature maps, whereas $c_\Sigma(R)\ge cR^4L^2$.
The high-rationality step has response rank one, so for large $R$, assigning radius $R$ to that step alone has much lower cost than assigning it to both steps.
For sufficiently large $R$, $D_{(1/2,1/2)}(\boldsymbol\varsigma)\le w_T$, so \eqref{eq:affordable} gives a regret bound of $C\sqrt T L^6+CL^6$.
Replacing $D_\omega(\boldsymbol\varsigma)$ with the common-radius cost $c_\Sigma(R)$ in \eqref{eq:RAGO-regret-bound} instead yields the deterministic cap $2HT$.
Thus stepwise allocation can certify the $\sqrt T$ statistical regime substantially earlier than the common-radius bound.

\subsection{Minimax optimality}\label{sec:statistical-comparison}\label{sec:revealed-benchmark}

Fix $d\ge3$, $H\ge2$, $S\ge2$, $A\ge2^{d-2}$, $B\ge2$,
and a finite rationality parameter $\boldsymbol\eta$.
For $T\ge C(d-2)^2H$, \Cref{thm:rich-leading-lower} gives
\[
 \mathfrak R_T^{\mathrm{rev,lin}}(\boldsymbol\eta)
 \ge c dH^{3/2}\sqrt T.
\]
The hard family has two states, $2^{d-2}$ leader actions, two follower actions, a deterministic initial state and common known feature maps of rank $d$.
It embeds in the displayed class by padding unused states and duplicating action rows as needed.
The follower rewards are zero, so the response is uniform at every rationality parameter.
The transition kernels encode hidden signs in the probability of entering a rewarding absorbing state.
For a fixed leader action at the active state, flipping one sign perturbs this order-$1/H$ probability by order $1/\sqrt{TH}$, keeping the two trajectory laws close over $T$ episodes.
Under the uniform prior over the signs, the joint probability of visiting the active state at an informative step and choosing a specified sign incorrectly is bounded below by a numerical constant in each episode.
Each such error contributes a value gap of order $H/\sqrt{TH}$ on that visit.
Summing over the $T$ episodes, order-$H$ informative steps, and $d-2$ sign coordinates gives the stated lower bound.
The lower bound remains valid when the initial distribution and leader rewards are also supplied.

Every rationality-agnostic algorithm can be used in the revealed-rationality setting by ignoring the extra input.
Its worst-case expected regret is therefore at least the revealed-rationality minimax risk on the same class.
To show that unknown rationality leaves the leading minimax rate unchanged, we compare this lower bound with the rationality-agnostic upper bound.

For the class comparison, define
\begin{equation*}
 \mathfrak B_{\rm RA}(M;T,\delta)
 =3E_{\rm rb}+2H a_0^{-2} (D_\omega(\boldsymbol\varsigma(M))-e_{\mathrm{env}})_+^2.
\end{equation*}
Replacing each $\varsigma_h$ by $\max\{1,\eta_h\}$ and using \eqref{eq:P-fixed-B} yields a finite uniform allowance over the full model class with fixed $(d,H,S,A,B)$ and $\boldsymbol\eta$.

The deterministic cap bounds the contribution of the failure event to expected regret by $2HT\delta$.
Combining the revealed-rationality lower bound above with a class-uniform version of this allowance gives the following minimax comparison.

\begin{corollary}[Minimax-optimal regret]\label{cor:main-minimax}
Fix a finite rationality vector $\boldsymbol\eta$ and
parameters $(d,H,S,A,B)$ with $d\ge3$, $H\ge2$, $S,B\ge2$, and $A\ge2^{d-2}$.
Let $\mathfrak M_{\boldsymbol\eta}\subseteq\mathfrak M^{\rm lin}(d,H,S,A,B;\boldsymbol\eta)$ be a class containing the compatible rich sign family described above (\Cref{thm:rich-leading-lower}).
Let $\delta=(T+1)^{-3}$ and $T\ge C(d-2)^2H$.
Suppose the additive remainder is uniformly bounded over the class as follows:
\begin{equation*}
 \sup_{M\in\mathfrak M_{\boldsymbol\eta}}\mathfrak B_{\rm RA}(M;T,\delta)
 \le CdH^{3/2}\sqrt T\,L^6.
\end{equation*}
Alternatively, it suffices that
every model satisfies \eqref{eq:stepwise-budget}
and $E_{\rm rb}\le CdH^{3/2}\sqrt T L^6$.
Then, RAGO (\Cref{alg:RAGO}) satisfies
\[
 cdH^{3/2}\sqrt T
 \le\mathcal R_T^{\rm rev}(\boldsymbol\eta;\mathfrak M_{\boldsymbol\eta})
 \le\sup_{M\in\mathfrak M_{\boldsymbol\eta}}\E_M \Reg_{\mathsf{RAGO}}(T)
 \le CdH^{3/2}\sqrt T\,L^6.
\]
\end{corollary}

Thus, RAGO
achieves minimax-optimal regret up to logarithmic factors, matching the benchmark available when rationality is revealed.
For each fixed finite choice of $(d,H,S,A,B)$ and rationality parameter, the projected allowance grows only polylogarithmically with $T$.
The minimax regime in \Cref{cor:main-minimax} therefore holds for all sufficiently large budgets whenever the lower-bound family is compatible.

A complementary construction in \Cref{fol:thm:follower-only-lower} makes the environment known and places the statistical uncertainty in follower behavior.
For an integer $r\ge1$, $d=r+3$, $H\ge3$, $S=B=2$, $A=2^r$, disclosed common rationality $\eta=2\log(H-1)$, and $T\ge Cr^2H$, it gives an expected-regret lower bound of order $rH^{3/2}\sqrt T$.
Thus follower learning itself can incur the same statistical scale.

\subsection{Three bounds on cumulative response error}\label{sec:response-interface}

A large candidate parameter set can induce response maps that fit the history but disagree substantially at new commitments.
The planner selects candidates using the same history, so the analysis controls their prediction error along the executed trajectory.
At each step, we use three bounds on this prediction error and take the smallest of their additive terms.

We first present the response analysis for confidence sets using a common candidate radius.
Fix $1\le\zeta\le2H(T+1)$ using public inputs before sampling, and suppose $\varsigma_*\le\zeta$.
At a fixed step $h$, index the response queries by $i$, with state $s_i$ and local commitment policy $\pi_i$.
Write $\nu_{\beta,i}\defeq\nu_{h,\beta}(\cdot\mid s_i,\pi_i)$ for the candidate response and $p_i\defeq\nu_h(\cdot\mid s_i,\pi_i)$ for its true counterpart.
By \Cref{d018:lem:likelihood}, with probability at least $1-\delta/8$, every response confidence set contains the true parameter at its step.
On this event the cumulative past error is bounded simultaneously for every current candidate and prefix.

Specifically, at step $h$,
\begin{equation}\label{d018:eq:allfit}
 \sum_{i<t}h^2(p_i,\nu_{\beta,i})\le B_{0,h}=c_{\rm fit}(k_h+1)L
 \quad(\beta\in\cC_{t,h}).
\end{equation}

At the common radius $\zeta$, we use the stepwise response costs $\overline{\mathsf C}_h(\zeta)$ from \Cref{sec:public-costs}.

The next theorem turns the bound on cumulative past Hellinger error in \eqref{d018:eq:allfit} into a variance-sensitive bound on prediction errors for bounded functions of the follower action.
For planning, the relevant tests are $b\mapsto H^{-1}\sum_{a\in\cA}(\pi_i)_a\bar U_{i,h}^{\pm}(s_i,a,b)$.

\begin{theorem}[Three response error bounds for the same candidate sequence]\label{thm:three-mode-response}
Fix a step $h$ and a common radius $1\le\zeta\le 2H(T+1)$ chosen from public inputs before sampling, and suppose $\varsigma_*\le\zeta$.
Let $(\beta_i)_{i\in[T]}$ be either the optimistic or the pessimistic response-candidate sequence, with $\beta_i\in\cC_{i,h}$ at the executed queries $(s_i,\pi_i)$ and $\pi_i\in\Pi_{\rm sp}$.
With probability at least $1-\delta/8$, for both candidate sequences and every predictable sequence of test functions $g_i:\cB\to[0,1]$,
\[
 \sum_{i\le n}\left|\E_{\nu_{\beta_i,i}}g_i-\E_{p_i}g_i\right|
 \le Ck_hL\sqrt{\sum_{i\le n}\Var_{p_i}(g_i)}+\overline{\mathsf C}_h(\zeta),
\]
simultaneously for every $n\in[T]$, where $p_i$ is the true response.
\end{theorem}

At each query, the proof considers all parameters in $\Theta_{h,\zeta}$ satisfying the bound on cumulative past Hellinger error in \eqref{d018:eq:allfit}.
It calls a label \emph{stable} if its largest probability over this set is at most twice its smallest probability, and handles the stable and remaining labels separately.
On the stable labels,
a probability-weighted Fisher matrix converts the bound on cumulative past Hellinger error into a prediction bound governed by $\Var_{p_i}(g_i)$.
For each remaining label, its contribution is bounded by the Hellinger errors of candidates attaining its largest and smallest probabilities.
The cumulative Hellinger errors of these witness sequences are controlled using a lower bound on the true response probabilities, a cover of the full response parameter set, or covers adapted to sparse commitment supports.
All three arguments share the leading coefficient $Ck_hL$, which is independent of the true rationality vector, and apply to the same executed queries and candidate path, so their additive costs can be minimized on one event.
The stepwise version evaluates the same costs at the respective radii $z_h$ (\Cref{r5:lem:any-candidate}).

\subsection{From response error to regret}\label{sec:proof-overview}
Response uncertainty also affects state visitation and continuation values.
The regret analysis combines variance-sensitive response control and environment learning with variance and local range control in a single Bellman-gap recursion.
The following three steps connect these components and public scale selection to the regret bound.

\paragraph{Control response errors for the candidates selected by planning.}
Planning selects optimistic and pessimistic response candidates from a likelihood confidence set.
On the likelihood-fit event for a rectangle containing the true response parameters, \Cref{r5:lem:any-candidate} controls the cumulative response error at each step along the executed trajectory for any predictable sequence of fitted candidates, with additive cost $\overline{\mathsf C}_h(z_h)$ at each step satisfying $\varsigma_h\le z_h$.
The action-value tests use the same upper and lower continuation functions as the environment regressions, allowing both errors to enter one Bellman-gap recursion.

\paragraph{Couple response error to variance-sensitive environment learning.}
The current continuation functions are selected using data that include the historical successor states on which they are evaluated.
The monotone value envelopes in \eqref{eq:scalar-envelope-main} help control this data dependence.
While the confidence bounds hold, every earlier observable value gap bounds both the upper and lower current continuation errors relative to the optimal value, pointwise as in \eqref{d019:eq:old-width}.

The weight functions are fixed before each episode, and the weight at the realized state-action triple is stored after observing the action pair and before observing the joint leader-reward and successor outcome; previous weights remain unchanged.
The proof separates the fixed optimal continuation value from the current estimation error.
It clips deterministic grid functions at the earlier value gaps plus a mesh allowance, producing predictable targets.
The gap-dependent variance control offsets the state-dependent grid budget.
With the local-range term in \eqref{d019:eq:weights}, it gives a self-normalized score bound of order $\sqrt{(d+1)L}$ uniformly over the grid.
A grid representative of either current continuation error lies below every earlier clipping threshold, so the score bound applies to that error up to the mesh approximation.
Combining it with the separate score bound for the fixed optimal value controls the full continuation target.

The joint variance bounds of \Cref{d019:lem:variances} use the reward--successor law, allowing dependence between the two observations.
The Bellman-gap recursion of \Cref{d019:lem:bridge} propagates the expected next-step gap with coefficient one.
Together, these bounds yield the $dH^{3/2}\sqrt T$ term, with the response cost entering the base learner's regret bound linearly.
With the constants fixed as in \Cref{sec:algorithm}, consider any response rectangle chosen from public inputs before sampling, with $1\le z_h\le Z_T$ and $\varsigma_h\le z_h$ at every active step.
Then, with probability at least $1-\delta$, the base learner satisfies, simultaneously for every prefix $n\in[T]$,
\[
 \frac{\Reg(n)}{2H}\le a_0\sqrt n+e_{\mathrm{env}}+\sum_{h\in\mathcal J}c_h(z_h).
\]
This is the normalized guarantee in \Cref{thm:valid-rectangle,lem:local-rectangle}.

\paragraph{Calibrate the response domain from the budget.}
When the common radius is feasible, the selection rule retains it and can enlarge it at steps whose budget shares permit.
If $w_T<T$ and \eqref{eq:stepwise-budget} holds,
the selected radii satisfy $\widehat z_h\ge\varsigma_h$ at every active step
and the total allocated response cost satisfies $\sum_{h\in\mathcal J}c_h(\widehat z_h)\le2w_T$.
This affordability comparison is used only in the proof; the algorithm computes the allocation from public inputs.
When $w_T\ge T$, the deterministic cap gives \eqref{eq:affordable}; when $D_\omega(\boldsymbol\varsigma)>w_T$, it gives \eqref{eq:RAGO-regret-bound}.
Together, these arguments yield one guarantee for every finite rationality parameter.

\section{Strategic Search with Known Rationality}\label{sec:search}

Strategic search contributes an intrinsic finite-budget cost beyond the statistical term.
Even with rationality and the environment disclosed, follower rewards remain hidden, so the leader must locate favorable response regions before useful later decisions become accessible.
We quantify this cost and show why a square-root regret guarantee cannot have one fixed polynomial degree in all problem parameters.

\subsection{Parallel and serial response search}\label{sec:search-envelope}

Choose integers $J,p\ge1$ with $J+1\le S$ and $1+J(p+2)\le d$.
Here, $J$ counts the nonabsorbing states, each with its own search problem, and $p$ is the dimension of the packing ball.
Let $L_J=2\log(2^{14}BJH^2A)$ and set
\begin{gather*}
 N_h=\max\left\{1,\min\left\{A,
 \left\lfloor\left(\frac{\eta_h}{128L_J}\right)^{p/2}\right\rfloor\right\}\right\},\qquad n_h=N_h-1,\\
 G_{J,p}(\boldsymbol\eta,T)=\sum_{j=1}^H
 \min\Bigg\{T,J\sum_{h=1}^j n_h\Bigg\}.
\end{gather*}
There are $N_h$ candidate locations for the favorable response region at each nonabsorbing state at step $h$.
In this construction, a step is active if $N_h\ge2$; the case $N_h=1$ requires no search at that step.
The quantity $G_{J,p}$ sums, over steps $j$, the cumulative search cost $J\sum_{h=1}^j n_h$ capped at $T$, accounting for the loss of continuation value.

\begin{theorem}[A lower bound for parallel--serial search]
\label{thm:search}
Assume $A,B\ge2$, $H\ge1$, $J+1\le S$, and $1+J(p+2)\le d$, where $J,p$ are positive integers.
For each fixed choice of $(d,H,S,A,B,J,p)$ and rationality vector $\boldsymbol\eta$, there is a finite legal family, independent of $T$, whose members share the same known feature maps.
For every $T\ge1$ and every learner, there is a member $M$ such that
\begin{equation*}
 \Pr_M\!\left\{\Reg(T)\ge2^{-18}G_{J,p}(\boldsymbol\eta,T)\right\}
 \ge2^{-10}.
\end{equation*}
In particular, $\mathfrak R_T^{\mathrm{rev,lin}}(\boldsymbol\eta)\ge cG_{J,p}(\boldsymbol\eta,T)$.
The learner may receive the environmental kernels, initial distribution and rationality parameter, and may use every mixed commitment and complete categorical observation allowed by the original protocol.
\end{theorem}

At each nonabsorbing state and step, a mixed commitment lies in at most one candidate region.
The proof uses independent uniform priors for the hidden indices across the $J$ nonabsorbing states and the active steps.
The states give parallel search problems.
Within a state, search is serial because a visit to that state at a later active step requires a successful follower response at every preceding active step.
Outside the hidden favorable region, the follower-label distribution is close to a common null distribution that does not depend on the hidden region index.
Coupling the trajectory feedback process to this null experiment bounds how quickly the learner can locate the hidden regions.
The proof, including the conversion to the constant-probability regret statement, is in \Cref{app:search}.

If $\sum_{h=1}^H(H-h+1)(N_h-1)\ge H^2A/8$, as when every $N_h=A$, \Cref{cor:search-saturation} gives
a $\Theta(HT)$ minimax window through $T\le JHA$.
More regions can also be encoded using mixed commitments.
For example, \Cref{thm:fixed-alphabet-tuple} gives a two-state family with fixed $B=3$ and $H=4$, dimension $O(\log^3(A+1))$,
and a window of linear expected regret reaching $T=\Theta(A^2)$.
For sufficiently large $A$, the example applies when $2\eta_h\ge3\log\lfloor A/2\rfloor+C$ at each step $h<4$, for a numerical constant $C$.

A complementary lower bound exhibits quadratic dependence on the feature dimension in the cost of strategic search.
For the word-search family of \Cref{word:thm:lower}, let $r=\lfloor H/2\rfloor$ be the number of active steps, with common rationality $\eta$ on these steps and arbitrary fixed positive rationality parameters thereafter.
For an integer word length $k\ge1$, set $m=\lceil128\eta\rceil$.
The construction uses $S\ge r+4$, $A\ge1+m^k$, and feature dimension $d=km+r+5$.
Under its parameter conditions,\footnote{Here $H,B\ge2$ and $\eta\ge\log(3(B-1))$.
Require $r\le km$, $t_*=\lfloor r(B-1)e^{2\eta}k^2/(2^{16}\eta^2)\rfloor\ge2$, and $k\ge\max\{128\eta,4\eta\log t_*\}$.} every learner has an instance with regret at least
\[
c\min\{HT,(B-1)e^{2\eta}d^2H^2/\eta^4\}
\]
with constant probability, even when the environment and rationality are revealed.
The construction and its information-theoretic proof are given in \Cref{word:sec:search}.
This intrinsic search cost complements the statistical lower bound.

\subsection{Why the polynomial degree depends on the follower action-space size}\label{sec:joint-obstruction}

A separate construction has $A=k$ and $B=2k+1$ at rank $d=k+2$.
Despite these polynomial-sized action spaces, it contains exponentially many distinguishable favorable regions.
The construction also satisfies the norm bounds
\begin{equation}\label{eq:local-envelopes}
 \|\phi_h(s,a,b)\|_2\le C_\phi,\quad
 \|\theta_h\|_2\le C_F,\quad
 \|\xi_h\|_2\le C_L,\quad
 \sum_{s'\in\cS}\|\mu_h(s')\|_2\le C_\mu,
\end{equation}
uniformly over all steps, states, and actions, with fixed numerical constants $(C_\phi,C_F,C_L,C_\mu)$.
\Cref{jpoly:thm:lower} turns this geometry into the following information-theoretic consequence.

\begin{corollary}[No jointly polynomial square-root guarantee]
\label{jpoly:cor:impossible}
On the subclass with homogeneous rationality $\eta_h=\eta$ for all $h\in[H]$ and norm bounds
$(C_\phi,C_F,C_L,C_\mu)=(1,3,2,2)$, or any class containing it, there do not exist fixed-degree polynomials $P,Q$ and an algorithm with the uniform expected-regret guarantee
\begin{equation}
 \E\Reg(T)\le
 P(d,H,S,A,B,\eta,\log(T+1))\sqrt T
 +Q(d,H,S,A,B,\eta,\log(T+1))
 \label{jpoly:eq:forbidden}
\end{equation}
for all parameter choices and all budgets.
In particular, the model with arbitrary step-dependent rationality cannot have such a bound with $\eta$ replaced by $\eta_{\max}$.
The same impossibility holds for a high-probability guarantee of this form at any fixed failure probability $\delta_0\in(0,1)$, and hence for a guarantee valid at every confidence level with polynomial dependence on $\log(1/\delta)$.
\end{corollary}

The upper and lower bounds reveal a dimension--scale tradeoff.
The rank-based and projected response costs yield polynomial dependence on rationality at fixed $d$ and fixed $B$, respectively.
Across growing dimensions and action spaces, the search lower bound rules out a square-root regret guarantee with fixed-degree polynomial dependence on all problem parameters.
This separation occurs at finite budgets, with each hard family specified independently of the budget.

For each fixed $B\ge2$, a uniform expected-regret bound of the form $\widetilde O(dH^{3/2}\sqrt T)+\allowbreak\operatorname{poly}_B(d,H,S,A,\eta_{\max},\allowbreak\log(A+1),\allowbreak\log(T+1))$ requires degree at least $B-1$ in the polynomial's $A$ argument (\Cref{app:fixed-alphabet-tuple-proof}).
The lower bound already grants rationality to the learner.
We next ask how closely one learner that does not know the follower's rationality can match the revealed-rationality benchmarks at two scales.

\section{Minimax Benchmarks and the Cost of Adaptation}
\label{r4:sec:main}
We now isolate the additional cost of unknown rationality.
On a budget-independent public feature family, we establish matching minimax benchmarks for two rationality levels and determine the optimal factor for adapting to both.
Each benchmark ranges over all admissible models at its rationality level, with the environmental kernels and initial distribution unknown to the learner.

Consider the construction below, with maximum feature rank five, $S=B=2$, and $A=N+1$ for $N\ge4$.
Write $R_{\rm rev}^-$ and $R_{\rm rev}^+$ for the two complete classes' minimax expected regrets when the respective rationality level is revealed.
The \emph{oracle adaptation factor} $\Gamma^*_{N,H,T}$ is the infimum, over rationality-agnostic rules, of the maximum of the two ratios of worst-case expected regret to the corresponding benchmarks.
For fixed $H\ge2$ and $T=\lceil N^{4/3}\rceil$, \Cref{r4:thm:known,r4:thm:oracle} give
\[
 R_{\rm rev}^-=\widetilde\Theta(HN^{2/3}),\qquad
 R_{\rm rev}^+=\widetilde\Theta(HN),\qquad
 \Gamma^*_{N,H,T}=\widetilde\Theta(N^{1/3}).
\]
Thus, up to logarithms, $N^{1/3}$ is both necessary and sufficient for one rationality-agnostic learner to match the two revealed-rationality benchmarks within a common factor.

\subsection{A budget-independent feature family and its complete classes}\label{sec:fixed-table-classes}
For a fixed collection of feature maps $\Phi=(\phi_h)_{h\in[H]}$, define
\[
 \mathfrak M_\Phi^=(\boldsymbol\eta)
 \defeq
 \left\{
 M\in\mathfrak M^{\rm lin}(d,H,S,A,B;\boldsymbol\eta):
 M\text{ has feature maps }\Phi
 \right\}.
\]
Its revealed-rationality minimax risk is
\begin{equation*}
 \mathcal R_{\Phi,T}^{\mathrm{rev}}(\boldsymbol\eta)
 \defeq\inf_{\mathsf A\in\mathfrak A_{\mathrm{rev}}}
       \sup_{M\in\mathfrak M_\Phi^=(\boldsymbol\eta)}\E_M\!\left[\Reg_{\mathsf A}(T)\right].
\end{equation*}

Fix $N\ge4$ and $H\ge2$, and take $\cA=\{0,\ldots,N\}$, $\cS=\{1,2\}$, and $\cB=\{0,1\}$.
Thus $A=N+1$ and $S=B=2$; the features use five coordinates.
Associate the nonzero actions $i\in[N]$ with equally spaced points $v_i=(v_{i1},v_{i2})=(\cos(2\pi i/N),\sin(2\pi i/N))$ on the unit circle, and set $v_0=(0,0)$.
To distinguish action zero from the other actions, set $p_0=0$ and $p_i=1$ for $i\in[N]$.
For $\sigma_b=2b-1$ the first-step rows, identical at both states, are
\begin{equation}\label{r4:eq:public-map}
 \phi_1(s,a,b)=(1,\sigma_b,\sigma_bp_a,\sigma_bp_av_{a1},\sigma_bp_av_{a2}).
\end{equation}
For every $h\ge2$ use the two-state one-hot rows $\phi_h(s,a,b)=e_s$, padded to five coordinates and independent of both actions.
Denote the resulting collection by $\Phi_N$.
Its maximum feature rank across steps is five, and its first-step response rank is four.
The first-step transition probabilities are unknown and may depend on the actions.
All transition probabilities and mean leader rewards $u_h$ after the first step remain unknown and may depend on the state and step, but not on the actions.
The follower rewards $r_h$ after the first step remain unknown and may depend on the state, step, and leader action, but not on the follower action.

Write $\mathcal M_N(\eta)=\mathfrak M_{\Phi_N}^{=}((\eta,1,\ldots,1))$ under the complete model of \Cref{sec:model}.
This is the \emph{complete} class of all follower reward functions, coefficients, joint conditional distributions, and fixed initial distributions satisfying the main pointwise model, with no raw norm constraints.
Here, $\eta$ denotes the step-$1$ rationality parameter; the parameters at later steps cannot affect responses on the action-independent rows.
For any step-$1$ rationality parameter $\eta$, the complete-class risk is
\[
 \mathcal R_{\Phi_N,T}(\mathsf A;(\eta,1,\ldots,1))
 =\sup_{M\in\mathcal M_N(\eta)}\E_M\Reg_{\mathsf A}(T),
\]
and its revealed counterpart takes an infimum over learners receiving $\eta$ before interaction.
Define the low- and high-rationality levels $\eta_-$ and $\eta_+$ and the associated auxiliary quantities by
\begin{align}
 \alpha_N&=\tfrac12(1+\cos(\pi/N)),& g_N&=1-\alpha_N,
 &\lambda_N&=16\log(8(N+1)),\nonumber\\
 \eta_-&=\lambda_N/2,& \eta_+&=2\lambda_N/g_N,
 &\epsilon_N&=e^{-\lambda_N/2}=[8(N+1)]^{-8}.\label{r4:eq:scales}
\end{align}
Since $g_N=(1-\cos(\pi/N))/2=\Theta(N^{-2})$, the two rationality levels satisfy $\eta_-=\Theta(\log N)$ and $\eta_+=\Theta(N^2\log N)$.
In the lower-bound construction, $\epsilon_N$ bounds the total variation distance between the null and alternative first-step response laws outside the alternative's favorable region.
These choices and $\Phi_N$ are independent of the learning budget.
Write $\boldsymbol\eta_\pm=(\eta_\pm,1,\ldots,1)$.
We abbreviate the complete-class risks by $R_{\mathsf A}^\pm=\mathcal R_{\Phi_N,T}(\mathsf A;\boldsymbol\eta_\pm)$ and $R_{\rm rev}^\pm=\mathcal R_{\Phi_N,T}^{\rm rev}(\boldsymbol\eta_\pm)$.
Replacing the suffix of ones in either fixed rationality vector by any fixed positive suffix leaves the corresponding behavioral class unchanged, and hence the risk comparisons and guarantees below remain valid.

\subsection{Revealed-rationality benchmarks}

We first determine the minimax regret on each class when its rationality parameter is revealed.
The comparison distinguishes the statistical cost shared by both classes from the additional search cost at the higher rationality level.
For the bounds below, write
\[
 \Lambda=1+\log\{2^{40}(N+1)(H+1)(T+1)\},\qquad
 f_N(T)=\min\{T,N+\sqrt T\}.
\]
The function $f_N$ combines the search cost of order $N$ and the statistical cost of order $\sqrt T$, truncated at the episode count.

Both upper bounds use a one-step reduction.
After the first step, the leader's mean rewards and transition probabilities are independent of both actions, and a common first-step commitment attains the optimum at both initial states.
When the same first-step commitment is used at both states, each episode supplies its first-step action pair and the normalized return $(H+\sum_{h=1}^H Y_h)/(2H)\in[0,1]$, whose conditional mean given that pair is linear in the first-step feature row.
Regret in the original units is $2H$ times the one-step regret (\Cref{r4:app:family}).
The low-rationality bound is obtained by applying \Cref{alg:RAGO} to this one-step problem.
The rank-based response cost suffices because the response rank is four and $\eta_-$ grows only logarithmically with $N$.

For the high-rationality bound, represent a first-step commitment $\pi$ by the point $(\sum_{i=1}^N\pi_i,\sum_{i=1}^N\pi_iv_i)$ in the three-dimensional pyramid $\operatorname{conv}\{0,(1,v_i):i\in[N]\}$.
Both the binary logit and the conditional return means given each follower action are affine in these coordinates.
On the slice with the same logit as a globally optimal point, the follower's response probabilities are fixed, so the expected return is affine and has a maximizing vertex.
Since the slice imposes at most one affine constraint, such a vertex lies at a vertex or on an edge of the pyramid.
Thus the full mixed-policy optimum can be attained on its $2N$ edges for every legal coefficient choice.
We call the algorithm that searches these edges the \emph{edge learner}.
At each precision phase, it samples endpoints and subdivides the retained portions of the segments until each label's response probability is certified to be small or to vary within a constant factor.
It then uses two experimental designs shared across the retained edges to estimate conditional returns and the nonnegligible response probabilities, and eliminates commitments with low estimated return (\Cref{r4:lem:lines}).
This keeps the statistical cost tied to the common parameter dimensions; apart from logarithmic factors, the edge count enters only the cost of certifying response ranges.
Both learners are defined for every finite step-$1$ rationality parameter.

\begin{theorem}[Matched revealed risks over complete model classes]
\label{r4:thm:known}
There are numerical constants $c,C>0$, independent of $N,H,T$, such that for all $N\ge4$, $H\ge2$, and $T\ge1$,
\begin{align}
 cH\sqrt T\ \le\ R_{\rm rev}^-\ &\le\ G_-:=\min\{CH\sqrt T\Lambda^6,2HT\},\label{r4:eq:known-low}\\
 cH f_N(T)\ \le\ R_{\rm rev}^+\ &\le\ U_+:=\min\{CH(N\Lambda^4+\sqrt{T\Lambda}+1),2HT\}.
 \label{r4:eq:known-high}
\end{align}
The rationality-agnostic one-step learner has low-scale risk at most $G_-$, and the rationality-agnostic edge learner has high-scale risk at most $U_+$.
Both upper bounds use the original full mixed-policy comparator.
\end{theorem}

\subsection{The constrained adaptation region}

The two revealed benchmarks can be matched up to logarithmic factors by different rationality-agnostic learners.
How closely can a single rationality-agnostic learner match both?
For a prescribed bound $r$ on its low-rationality risk, define the \emph{constrained high-rationality risk} by
\[
 \Psi_{\Phi_N,T}(r;\boldsymbol\eta_-,\boldsymbol\eta_+)
 =\inf_{\mathsf A\in\mathfrak A_{\mathrm{agn}},R_{\mathsf A}^-\le r}R_{\mathsf A}^+,
 \qquad \inf\varnothing=+\infty.
\]

In the lower-bound construction, queries that enter a favorable high-scale region incur a gap of at least $cH$ on a common low-scale model.
A small expected regret on that model limits the expected number of regions tested.
Coupling the nearly indistinguishable trajectories before a region is queried transfers this constraint to a high-scale alternative, yielding the tradeoff below.

\begin{theorem}[A nonempty constrained adaptation region]
\label{r4:thm:frontier}
For every rationality-agnostic learner $\mathsf A$, there exists a model $M_+\in\mathcal M_N(\eta_+)$ such that
\begin{equation}\label{r4:eq:tradeoff}
 \PP_{M_+}\{\Reg(T)\ge HT/3\}
 \ge1-\frac{16R_{\mathsf A}^-}{HN}-T\epsilon_N.
\end{equation}
For $r\ge G_-$, the one-step learner in \Cref{r4:thm:known} is feasible.
If also $16r/(HN)+T\epsilon_N\le1/2$, the constrained complete-class risk satisfies
\begin{equation*}
 HT/6\le\Psi_{\Phi_N,T}(r;\boldsymbol\eta_-,\boldsymbol\eta_+)\le2HT.
\end{equation*}
For fixed $H$ and $T=\lceil N^{4/3}\rceil$, the range of $r$ satisfying the two conditions above is nonempty for all sufficiently large $N$.
The edge learner has low-scale risk at most $V_-=\min\{CH(N\Lambda^4+\sqrt{T\Lambda}+1),2HT\}$.
For $r\ge V_-$, it gives the upper bound in
\[
 cHf_N(T)\le\Psi_{\Phi_N,T}(r;\boldsymbol\eta_-,\boldsymbol\eta_+)\le U_+.
\]
\end{theorem}

\subsection{The sharp two-scale oracle factor}

To express the adaptation cost relative to the difficulty of each class, we compare a single learner's risk with the corresponding revealed-rationality benchmark.
Both benchmarks are positive by \Cref{r4:thm:known}.
Define the optimal oracle adaptation factor $\Gamma^*_{N,H,T}$ and the comparison function $\Gamma_N(T)$ by
\begin{equation*}
\begin{aligned}
 \Gamma^*_{N,H,T}=\inf_{\mathsf A\in\mathfrak A_{\mathrm{agn}}}
       \max\left\{\frac{R_{\mathsf A}^-}{R_{\rm rev}^-},\frac{R_{\mathsf A}^+}{R_{\rm rev}^+}\right\},\qquad
 \Gamma_N(T)=\max\left\{1,\min\left\{\frac N{\sqrt T},\frac T{N+\sqrt T}\right\}\right\}.
\end{aligned}
\end{equation*}

\begin{theorem}[Matched two-scale oracle adaptation]
\label{r4:thm:oracle}
For all $N\ge4$, $H\ge2$, and $T\ge1$,
\begin{equation}\label{r4:eq:oracle-rate}
 c\Gamma_N(T)\Lambda^{-6}
 \le\Gamma^*_{N,H,T}
 \le C\Gamma_N(T)\Lambda^6.
\end{equation}
The lower bound remains valid when the learner knows the two possible scales but not which one is realized.
The upper bound holds for a deterministic selector that chooses its learning rule before interaction using only $N$ and $T$.
At $T=\lceil N^{4/3}\rceil$, $\Gamma_N(T)$ is of order $N^{1/3}$.
In particular, no rationality-agnostic learner can attain the complete-class revealed risk up to a uniform polylogarithmic factor at every scale and for every choice of feature maps in the main model class, even with $d=5$, $S=B=2$, and $H=2$.
\end{theorem}
The selector uses the rationality-agnostic learner for the one-step problem when $T/(N+\sqrt T)\le N/\sqrt T$, and otherwise uses the edge learner.
Both branches have regret guarantees for every finite step-$1$ rationality parameter.

For $N<T<N^2$, the one-step learner's high-scale risk ratio is bounded by $\widetilde O(T/N)$, while the edge learner's low-scale ratio is bounded by $\widetilde O(N/\sqrt T)$.
Balancing $T/N$ and $N/\sqrt T$ explains why $\Gamma_N(T)$ peaks at a budget of order $N^{4/3}$ with height of order $N^{1/3}$.

\begin{figure}[H]
\centering
\includegraphics[width=0.8\linewidth]{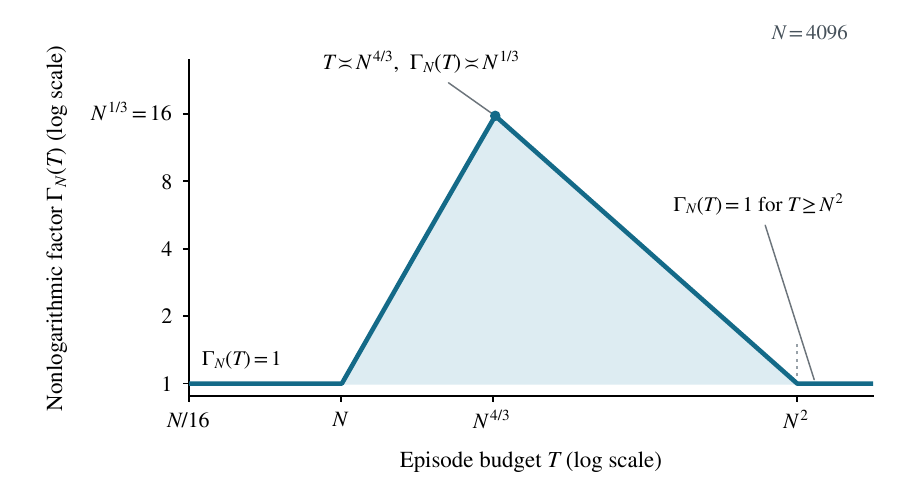}
\caption{Budget dependence of the nonlogarithmic oracle factor $\Gamma_N(T)$.
The curve evaluates the defining formula at $N=4096$ on logarithmic axes.
The peak occurs at a budget of order $N^{4/3}$ and has height of order $N^{1/3}$; $\Gamma_N(T)=1$ for $T\ge N^2$.
By \Cref{r4:thm:oracle}, the optimal two-scale oracle factor $\Gamma^*_{N,H,T}$ is characterized by $\Gamma_N(T)$ up to logarithmic factors.}
\label{fig:oracle-budget}
\end{figure}

\Cref{fig:oracle-budget} connects the finite-budget separation to the eventual minimax statistical regime.
For fixed $N$, $\Gamma_N(T)=1$ for $T\ge N^2$, so the selector in \Cref{r4:thm:oracle} attains both revealed benchmarks up to logarithmic factors.

The separation uses different attainable logit ranges: rescaling the high-scale construction to $\eta_-$ would violate the bound on follower reward differences at some state and leader action.
This bound therefore distinguishes the two classes even when all compatible coefficient representations are included.

\section{Conclusion}\label{sec:conclusion}
We establish minimax-optimal regret for reinforcement learning of quantal Stackelberg equilibrium without knowing or separately estimating rationality.
RAGO (\Cref{alg:RAGO}) requires neither the rationality parameter nor a valid upper bound as input and achieves a high-probability regret bound with the minimax-optimal leading term $\widetilde O(dH^{3/2}\sqrt T)$ plus an explicit additive cost.
For finite state spaces and each fixed follower action-space size, the additive dependence on rationality is polynomial.
Variance-sensitive response estimation and environment learning with variance and local range control preserve this rate, while stepwise radius allocation accommodates heterogeneous rationality across steps.

Our lower bounds identify two distinct finite-budget costs.
Strategic search remains necessary when rationality and the environment are known, and precludes a uniform regret bound in which both the coefficient of $\sqrt T$ and the additive term are fixed-degree polynomials in $d,H,S,A,B,\eta_{\max}$ and $\log(T+1)$.
Withholding rationality creates an additional adaptation cost: on a fixed feature family, we determine the optimal two-scale oracle factor relative to matching complete-class minimax benchmarks.
These results show how minimax statistical efficiency and finite-budget adaptation coexist in learning from strategic behavior.

The complementary results in the appendices further connect learning cost to response geometry.
For one fixed choice of features and every fixed budget, the revealed-rationality minimax risk approaches the cap $2HT$ as the common rationality parameter tends to infinity (\Cref{prop:fixed-signature-boundary}).
Extending the oracle adaptation characterization to more than two scales and to other feature geometries is a natural next direction.

\bibliographystyle{plainnat}
\bibliography{reference}

\appendix
\crefalias{section}{appendix}
\crefalias{subsection}{appendix}
\crefalias{subsubsection}{appendix}

\section*{Overview of the appendices}

The appendices provide complete proofs and complementary theoretical results.
The upper bound in \Cref{thm:RAGO-regret} combines the structural reductions in \Cref{app:structure}, the response estimates in \Cref{app:response}, and the control and allocation arguments in \Cref{app:control}.
\Cref{app:lower,app:search} establish the statistical and strategic-search lower bounds, respectively.
\Cref{app:chen-misspec} studies rationality misspecification and its consequences for candidate-model planning.
\Cref{app:adaptation} combines complete-class revealed-rationality benchmarks with a coupling argument to obtain the adaptation factor.

\section{Behavioral structure and sparse control}\label{app:structure}

The results in this appendix identify the observable response object, justify the comparison classes, and preserve the unrestricted mixed comparator under sparse optimization.
All norm envelopes mentioned below are the local conditions in \eqref{eq:local-envelopes}.

\subsection{Behavioral equivalence and rationality identification}

\begin{theorem}[Behavioral quotient and control invariance]\label{thm:behavioral-quotient}
Two effective parameters $\vartheta_h,\vartheta_h'$ induce the same follower response at every state and commitment if and only if $\vartheta_h-\vartheta_h'\in\cL_h^\perp$.
If this equivalence holds at every step while the initial distribution and the complete joint leader-reward/next-state kernels are fixed, then every adaptive learner given the same inputs has the same complete history law in the two models.
Consequently, all leader policy values, optimal-policy sets, and regret losses
depend on the effective parameters only through their equivalence class in $\prod_h(\R^d/\cL_h^\perp)$.
\end{theorem}

\begin{proof}[Proof of \Cref{thm:behavioral-quotient}]\label{proof:P01}
For a fixed step and a reference label $b_0$, write $\nu_h^{\vartheta}$ for the softmax law generated by an effective parameter $\vartheta$; positivity gives
\[
 \log\frac{\nu_h^{\vartheta_h}(b\mid s,\pi)}{\nu_h^{\vartheta_h}(b_0\mid s,\pi)}
 =\sum_{a\in\cA} \pi_a\langle\phi_h(s,a,b)-\phi_h(s,a,b_0),\vartheta_h\rangle.
\]
Equality of all response vectors implies equality of these log ratios, in particular at every pure commitment $\pi=e_a$.
Consequently $\vartheta_h-\vartheta'_h$ is orthogonal to every spanning contrast defining $\cL_h$.
Conversely that orthogonality makes all displayed log ratios equal, and normalization makes the probability vectors equal.
For the history assertion, fix the same initial distribution and the full conditional joint law of $(Y_h,s_{h+1})$ given $(s_h,a_h,b_h)$, not merely the reward mean and transition kernel.
With the same realization of the learner's private randomness, identical inputs and observed histories give identical announced policy arrays.
The initial distributions agree, and the leader action law, follower response law, and joint outcome kernel are identical at each step.
Induction over steps and episodes proves equality of the complete history laws, including the learner's private randomness.
For any fixed announced policy the expected return is identical; taking the maximum over the same policy set preserves both the optimal value and the set of maximizers.
The policy gaps and their dependence on the quotient follow.
\end{proof}

\begin{corollary}[Rationality need not be identifiable]\label{cor:scale-nonidentification}
Suppose $(\boldsymbol\eta,\theta)$ and $(\boldsymbol\eta',\theta')$ are admissible with the same initial distribution and complete environmental kernels,
where $\eta_h\theta_h-\eta'_h\theta'_h\in\cL_h^\perp$ at each step.
Fix any adaptive learner given the same inputs in both models.
For every estimator $\widehat{\boldsymbol\eta}$ based on its history and every $h$,
\[
 \max\left\{\E_{\boldsymbol\eta,\theta}|\widehat\eta_h-\eta_h|,
 \E_{\boldsymbol\eta',\theta'}|\widehat\eta_h-\eta'_h|\right\}
 \ge\frac12|\eta'_h-\eta_h|.
\]
\end{corollary}

\begin{proof}[Proof of \Cref{cor:scale-nonidentification}]\label{proof:P12}
The two parameterizations have identical projected effective parameters at every step; in particular, this holds for $\eta'_h=c_h\eta_h$ and $\theta'_h=\theta_h/c_h$ with $c_h>0$ whenever both parameterizations are admissible.
By \Cref{thm:behavioral-quotient} their observed histories, including the learner's randomness, have the same distribution.
For every real $z$ and each $h$, $|z-\eta_h|+|z-\eta_h'|\ge|\eta_h'-\eta_h|$.
Apply this pointwise inequality to $\widehat\eta_h$ and take expectation under the common history law.
At least one of the two risks is at least $|\eta_h'-\eta_h|/2$.
\end{proof}

\paragraph{Stepwise behavior.}
Taking $r'_h=(\eta_h/\eta_{\max})r_h$ and $\theta'_h=(\eta_h/\eta_{\max})\theta_h$ gives the same responses at the common rationality parameter $\eta_{\max}$ while preserving the bound on follower reward differences.
The initial distribution and complete environmental kernels are unchanged, so \Cref{thm:behavioral-quotient} preserves every leader policy value and, for any learner given the same inputs, the joint law of its history and cumulative regret.
Thus, the behavioral model used for learning does not require rationality to be homogeneous across steps.

\subsection{The information in a rationality box}

\begin{theorem}[Exact rationality-box side-information equivalence]\label{thm:envelope-equivalence}
Let $\bar{\boldsymbol\eta}\in(0,\infty)^H$ be known.
Assume that for every admissible model with $0<\eta_h\le\bar\eta_h$ at all steps,
there exists an admissible model at $\bar{\boldsymbol\eta}$ with follower coefficients $(\eta_h/\bar\eta_h)\theta_h$ at every step and
the same initial distribution, complete environmental kernels, and non-rationality public inputs.
For every finite budget, the following three expected minimax risks coincide: unknown $0<\eta_h\le\bar\eta_h$ for all $h$ with only the box known; the same box with the realized rationality parameter revealed; and the fixed known upper-corner parameter $\boldsymbol\eta=\bar{\boldsymbol\eta}$.
The environmental information is the same in the three problems.
\end{theorem}
The equality of the three expected minimax risks concerns worst-case risk over the box, not simultaneous optimality on every fixed-parameter slice.

\begin{proof}[Proof of \Cref{thm:envelope-equivalence}]
For any admissible box model, put $\widetilde\theta_h=(\eta_h/\bar\eta_h)\theta_h$ separately at each step.
By hypothesis, an admissible model at $\bar{\boldsymbol\eta}$ has these coefficients, with $\bar\eta_h\widetilde\theta_h=\eta_h\theta_h$.
For the main model, take $\widetilde r_h=(\eta_h/\bar\eta_h)r_h$.
This rescaling condition also holds for independent star-shaped coefficient sets whenever the rescaled coefficients admit compatible follower reward functions and the allowable initial distributions, complete environmental kernels, and non-rationality public inputs are preserved.
Thus \Cref{thm:behavioral-quotient} gives identical response laws and policy losses at the box point and at the upper corner.
Run any upper-corner learner with the known input $\bar{\boldsymbol\eta}$ throughout the box; its history law is then the same in the two models, and its worst risk cannot exceed its upper-corner worst risk.
Taking infima shows that the minimax risk when only the box is disclosed is at most the upper-corner minimax risk.
Conversely, the upper-corner problem is a subproblem of the box even when its realized rationality parameter is revealed, and a revealed learner can ignore that parameter and run a rule that knows only the box.
Hence the upper-corner risk is at most the revealed box risk, which is at most the minimax risk when only the box is disclosed.
All three are equal.
\end{proof}
The same argument applies whenever every box model has an admissible upper-corner representative with identical response laws, initial distribution, complete environmental kernels, and non-rationality public inputs.

\subsection{Coordinates and coefficient bounds}

\begin{remark}[Linear reward and transition representations]\label{rem:bellman-linear-representation}
Taking $W=W_{h+1}^*$ in the Bellman condition of \Cref{def:linear-markov-game} shows that the optimal action-value function $U_h^*$ defined in \eqref{eq:optimal-bellman} is linear in $\phi_h$.
The backup at $W\equiv0$ gives $u_h$, and subtracting it from the backup at $W=\ind_{\{s'\}}$ gives $P_h(s'\mid\cdot)$ for each $s'\in\cS$.
Thus,
\[
 u_h(s,a,b)=\langle\phi_h(s,a,b),\xi_h\rangle,\qquad
 P_h(s'\mid s,a,b)=\langle\phi_h(s,a,b),\mu_h(s')\rangle,
\]
where one may take $\xi_h=w_h^0\in\R^d$ and define $\mu_h:\cS\to\R^d$ by $\mu_h(s')=w_h^{\ind_{\{s'\}}}-w_h^0$.
Conversely, summing over the finite state space gives the Bellman condition with the choice $w_h^W=\xi_h+\sum_{s'\in\cS}\mu_h(s')W(s')$.
\end{remark}

\begin{lemma}[Coordinate invariance and nonconstant legal transitions]
\label{r2:lem:coordinate-invariance}
For the norm-free complete classes in \Cref{sec:model,sec:fixed-table-classes}, an invertible public coordinate change $\phi'_h=L_h\phi_h$ leaves all fixed-parameter minimax risks and all simultaneously imposed risk constraints across fixed scale classes unchanged.
Furthermore, suppose $S\ge2$ and the feature map at a step has actual rank at least two and admits a legal linear probability kernel.
Its complete legal transition class then contains a kernel depending nontrivially on the feature row.
\end{lemma}

\begin{proof}[Proof of \Cref{r2:lem:coordinate-invariance}]
Transform every coefficient by $L_h^{-\top}$ and leave the follower reward functions, environmental kernels, and initial distribution unchanged.
This is a bijection between the complete classes: all reward functions and transition probabilities are unchanged, and their pointwise legality is preserved.
Each learner can simulate the other representation through the known invertible transformation.
Induction on the observed history proves equality of its trajectory law, values, and risk, including every constraint imposed simultaneously on several scale classes.

For the second assertion, let $F$ be the finite feature matrix.
Probability normalization supplies a vector $m$ with $Fm=\mathbf1$.
Since $F$ has rank at least two, its column space contains a nonconstant vector $g=Fu$, which can be rescaled so that $\|g\|_\infty\le1$.
For two distinct next states and any $0<\gamma<1/2$, take
\[
 \mu(y_1)=m/2+\gamma u,\qquad
 \mu(y_2)=m/2-\gamma u,
 \qquad\mu(y)=0\ (y\notin\{y_1,y_2\}).
\]
The resulting probabilities are $1/2\pm\gamma g$, sum to one, and vary with the row.
Conversely, a rank-one column space containing the constant vector represents only constant row functions.
Thus, except for a singleton next-state space, the complete norm-free class is forced to be row-independent only in this constant-row case.
\end{proof}

\begin{lemma}[Public determinant coordinates]\label{d018:lem:normalization}
For a finite spanning row family $\mathcal V\subset\mathbb R^q$ with $q\ge1$, a probability design maximizing $\log\det M$, $M=\sum_{v\in\mathcal V} w_vvv^\top$, gives rows $\psi=M^{-1/2}v/\sqrt q$ with $\|\psi\|\le1$ and design second moment $I/q$.
A represented function $f_v=v^\top\theta$ with $|f_v|\le K$ has transformed coefficient $\widetilde\theta=\sqrt q M^{1/2}\theta$ satisfying
\[
 f_v=\psi_v^\top\widetilde\theta,\qquad
 \|\widetilde\theta\|_2^2=q\sum_{v\in\mathcal V} w_v f_v^2\le qK^2.
\]
Here $w_v$ are design weights; no bound on the original rows or coefficients is required.
\end{lemma}

\begin{proof}[Proof of \Cref{d018:lem:normalization}]
The directional derivative toward a point mass at any row is $v^\top M^{-1}v-q$ and cannot be positive at a maximizing design.
This proves the row norm bound; existence follows by compactness and a strictly positive determinant design on the spanning rows.
The second moment identity follows by direct conjugation.
The transformed coefficient is $\sqrt q M^{1/2}\theta$ and its squared norm is $q\sum_{v\in\mathcal V} w_v(v^\top\theta)^2\le qK^2$.
Delete the null directions before this construction.
\end{proof}

The same construction on each local span supplies its projected coordinates.

\subsection{Optimal commitments on sparse supports}
We now show that an optimal leader commitment can be chosen with at most $\min\{A,B\}$ actions in its support.
This permits optimization over $\Pi_{\rm sp}$ defined below without changing the optimal value over the full mixed-policy class.

\begin{theorem}[Optimal commitments with sparse support]\label{thm:sparse-optimum}
Let $\Pi_{\rm sp}=\{\pi\in\Delta(\cA):|\supp \pi|\le\min\{A,B\}\}$.
Fix a state $s$, step $h$, follower reward matrix $r(a,b)=r_h(s,a,b)$, finite rationality $\eta_h$, and bounded real array $U(a,b)$.
Write $\nu(b\mid\pi)=\nu_h(b\mid s,\pi)$ for the local response. Then
\[
 \max_{\pi\in\Delta(\cA)}\sum_{a\in\cA,\,b\in\cB}\pi_a\nu(b\mid \pi)U(a,b)
 =\max_{\pi\in\Pi_{\rm sp}}\sum_{a\in\cA,\,b\in\cB}\pi_a\nu(b\mid \pi)U(a,b).
\]
The original Markov QSE therefore has an optimal policy whose state--step commitments lie in $\Pi_{\rm sp}$.
For the same fixed reward matrix and continuation array, write $\eta=\eta_h$ locally, fix $b_0\in\cB$, and put
\[
 \ell_a=(\eta(r(a,b)-r(a,b_0)))_{b\ne b_0},\qquad
 v_a=(U(a,b))_{b\in\cB},\qquad
 \mathcal P=\operatorname{conv}\{(\ell_a,v_a):a\in\cA\}.
\]
An optimal commitment can be chosen using vertices of one face of $\mathcal P$ of dimension at most $B-1$.
The number of such faces is at most $C_B A^{B-1}$, where $C_B$ depends only on $B$.
The support bound is sharp: for each $A=B\ge2$ there is a one-state, one-step example with feature dimension two, response rank one, and norm bounds $(1,1,1,3)$ in which the uniform commitment is the unique optimum for every finite $\eta>0$.
\end{theorem}

\begin{proof}[Proof of \Cref{thm:sparse-optimum}]\label{proof:P02}
Fix a state, step $h$ and continuation array, and abbreviate $\eta_h$ by $\eta$ within this proof.
Continuity on the compact simplex ensures existence of an optimizer $\pi^*$.
Define the $B-1$ dimensional contrast vector
$\ell_a=(\eta(r(a,b)-r(a,b_0)))_{b\ne b_0}$ and $y^*=\sum_{a\in\cA} \pi_a^*\ell_a$.
On the nonempty compact fiber
\[
 \mathcal F(y^*)=\{\pi\ge0:\boldsymbol1^\top \pi=1,\ \sum_{a\in\cA} \pi_a\ell_a=y^*\},
\]
all response probabilities equal $\nu(\cdot\mid \pi^*)$.
The objective on this fiber is the linear functional
$\sum_{a\in\cA} \pi_a\sum_{b\in\cB} \nu(b\mid \pi^*)U(a,b)$.
Choose an extreme point maximizing it.
The equality constraint matrix has rank at most $B$, so an extreme point has at most $B$ positive coordinates: otherwise the active columns have a nonzero linear dependence and admit a small feasible perturbation of both signs.
Its value is at least the original global optimum and hence equal to it.
The support is also at most $A$.
Apply this argument backward from step $H$, using
$U_h^*(s,a,b)=u_h(s,a,b)+(P_hW_{h+1}^*)(s,a,b)$ at each state, as in \eqref{eq:optimal-bellman}.
The myopic response depends only on the current commitment, so these statewise choices form one episode-ahead Markov array and attain the original optimal value.

For the face assertion, let $y^*=\sum_{a\in\cA} \pi_a^*\ell_a$ and consider the nonempty polytope
\[
 \mathcal P_{y^*}=\mathcal P\cap\{(y,v):y=y^*\}.
\]
The response is fixed on this slice, so maximizing its scalar product with $v$ is a linear program.
Choose an extreme maximizer $z^*$ of this slice and let $F$ be the minimal face of $\mathcal P$ containing $z^*$.
The point $z^*$ lies in the relative interior of $F$.
If $\dim F\ge B$, the projection of the direction space of $F$ onto its $B-1$ contrast coordinates has a nonzero kernel vector $w$.
For sufficiently small $t>0$, both $z^*+tw$ and $z^*-tw$ then belong to $F\cap\mathcal P_{y^*}$, contradicting extremality in the slice.
Thus $\dim F\le B-1$.
Every vertex of $F$ is one of the displayed action atoms.
An affine-dependence elimination of any convex representation of $z^*$ within $F$ gives a representation with at most $\dim F+1\le B$ vertices, whose induced response and objective are unchanged.

For completeness, let $D$ be the affine dimension of $\mathcal P$ and $n$ its number of vertices.
We have $D\le2B-1$ and $n\le A$.
For $D\ge2$, the upper-bound theorem for polytopes bounds each proper-face count by that of the $D$-dimensional cyclic polytope on $n$ vertices \citep{mcmullen1970}.
The cyclic-polytope face formulas, equivalently its neighborliness together with the Dehn--Sommerville relations, give $O_D(n^{\lfloor D/2\rfloor})$ faces in total.
Since $\lfloor D/2\rfloor\le B-1$, the asserted bound follows, including the possible face $\mathcal P$ itself when $D\le B-1$.
For $D=0$ or $D=1$ there are at most three nonempty faces, which also satisfies the assertion, including $B=1$.

To prove sharpness within the stated norm bounds, take $H=S=1$, $A=B\ge2$, and
\[
 \phi(a,b)=\frac{(1,\ind\{a=b\})}{\sqrt2},\qquad
 \theta=(0,1),\qquad
 \xi=\frac{(1,-1)}{\sqrt2},\qquad
 \mu(s)= (\sqrt2,0).
\]
These rows define a legal self-loop, all feature and reward-coefficient norms are at most one, and $\|\mu(s)\|_2=\sqrt2<3$.
Use deterministic observed leader reward $u(a,b)=(1-\ind\{a=b\})/2$ and follower reward $r(a,b)=\ind\{a=b\}/\sqrt2$.
The feature span has dimension two and the reward-contrast span has dimension one.
Writing $\lambda=\eta/\sqrt2>0$, the leader value is
\[
 J(\pi)=\frac12-\frac12\,
       \frac{\sum_{a=1}^B \pi_a e^{\lambda \pi_a}}
            {\sum_{a=1}^B e^{\lambda \pi_a}}.
\]
Because $\sum_{a=1}^B \pi_a=1$,
\[
 B\sum_{a=1}^B \pi_a e^{\lambda \pi_a}-\sum_{a=1}^B e^{\lambda \pi_a}
 =\sum_{1\le a<a'\le B}(\pi_a-\pi_{a'})(e^{\lambda \pi_a}-e^{\lambda \pi_{a'}})\ge0.
\]
Every summand is nonnegative and the exponential is strictly increasing, so equality holds exactly when all coordinates of $\pi$ equal $1/B$.
The unique optimum therefore has support $B$.
This normalization keeps the rationality parameter $\eta$ fixed; the strict inequality argument applies at every positive $\lambda$.
\end{proof}

\section{Response confidence and candidate paths}\label{app:response}

\label{dep:three-mode-response}

The response proof uses only the commitment queries generated by the base learner.
The argument has three parts.
First, the likelihood event converts completed follower labels into an all-prefix Hellinger fit budget inside the current response parameter set.
Second, stable-label errors are controlled through the true categorical variance, while unstable-label errors are bounded in three alternative ways on the same candidate path.
Third, the three bounds are intersected on one event, and only their additive costs are minimized.

\subsection{Likelihood coverage for the complete response parameter set}

Use the ridge and likelihood set in \eqref{eq:response-likelihood}--\eqref{d018:eq:confidence} at a scale $1\le\zeta\le2H(T+1)$ fixed before sampling.
The uniform bound on cumulative past Hellinger error is \eqref{d018:eq:allfit}; the stepwise response costs are defined in \Cref{sec:public-costs}.

\begin{lemma}[One event for the full candidate parameter set]
\label{d018:lem:likelihood}
If $\beta_h^\star\in\Theta_{h,\zeta}$ at every step, with probability at least $1-\delta/8$, all steps and all prefixes satisfy
$\beta_h^\star\in\cC_{t,h}$, and every $\beta\in\cC_{t,h}$ satisfies \eqref{d018:eq:allfit} with
\begin{equation}
 B_{0,h}=c_{\rm fit}(k_h+1)L.
 \label{d018:eq:fitbudget}
\end{equation}
Here $c_{\rm fit}$ is a numerical constant.
\end{lemma}

\begin{proof}[Proof of \Cref{d018:lem:likelihood}]
At a zero-rank step, the singleton confidence set and zero Hellinger error give the conclusion directly.
At a positive-rank step $h$, use $p_i$ and $\nu_{\beta,i}$ as in \Cref{sec:response-interface}, and write $b_i=b_h^i$ for the follower action at query $i$.
For a fixed parameter $\beta$ and a predictable query, the conditional expectation of
$\sqrt{\nu_{\beta,i}(\prB_i)/p_i(\prB_i)}$ equals $1-h^2(p_i,\nu_{\beta,i})$.
Consequently
\begin{equation}
 \prod_{i<t}\sqrt{\frac{\nu_{\beta,i}(\prB_i)}{p_i(\prB_i)}}
 \exp\left\{\sum_{i<t}h^2(p_i,\nu_{\beta,i})\right\}
 \label{d018:eq:hell-mart}
\end{equation}
is a nonnegative supermartingale.
A deterministic Euclidean net of mesh $(T+1)^{-2}$ in $\Theta_{h,\zeta}$ has log cardinality at most $C k_h\log\{C(H+1)(T+1)^3(d+1)\}$ because $\zeta\le2H(T+1)$.
The categorical log likelihood is $2$-Lipschitz per query in the normalized coordinates.
The Hellinger affinity changes by at most $C\norm{\beta-\gamma}$ between two nearby parameters, because the corresponding log-density ratios differ by at most $2\norm{\beta-\gamma}$.
Thus approximation changes the cumulative inequality by only a numerical constant.
Applying Ville's inequality to \eqref{d018:eq:hell-mart}, unioning over this fixed net and the $H$ steps, gives, for every candidate and prefix,
\begin{equation}
 \sum_{i<t}h^2(p_i,\nu_{\beta,i})
 \le\frac12\{\mathcal{N}^F_{t,h}(\beta)-\mathcal{N}^F_{t,h}(\beta_h^\star)\}
       +C(k_h+1)L,
 \label{d018:eq:likelihood-ineq}
\end{equation}
where $\mathcal{N}^F$ is the unpenalized negative log likelihood.
In particular, its right side is nonnegative, giving a uniform bound on the likelihood improvement over truth.
Since $\beta_h^\star\in\Theta_{h,\zeta}$, \Cref{d018:lem:normalization} gives $\|\beta_h^\star\|_2^2\le4\zeta^2k_h$.
With $\lambda_h^F$ from \eqref{eq:response-likelihood}, its ridge penalty $\lambda_h^F\|\beta_h^\star\|_2^2/2$ is at most two, and all candidate penalties are nonnegative.
For sufficiently large $c_F$, the confidence set in \eqref{d018:eq:confidence} therefore contains $\beta_h^\star$.
For a member of that confidence set, penalized optimality of $\gamma_{t,h}$ bounds its unpenalized excess above truth by $C(k_h+1)L$.
Substitution in \eqref{d018:eq:likelihood-ineq} gives \eqref{d018:eq:allfit} with the budget in \eqref{d018:eq:fitbudget}.
The event is valid for the adaptive history generated by the planner because every likelihood ratio uses the query fixed before that label is observed.
\end{proof}

\subsection{Local geometry and projected accumulation}

\begin{lemma}[Local categorical Hellinger--Fisher equivalence]
\label{d018:lem:local-hf}
Fix a group $g=(h,s,I)$ of projected rank $\rho_g=\rho_{h,s,I}>0$.
For a commitment $\pi$ supported on $I$, let $\widetilde\varphi_b(\pi)$ be the $\pi$-weighted average of the determinant-normalized projected rows for follower action $b$ in this group.
Let $\gamma,\gamma'$ and a center $c$ lie in a common cell on which each follower-action logit differs from its value at $c$ by at most $1/8$ at every pure leader commitment supported on $I$.
For any commitment on that support, set $G_\pi(c)=\Cov_{\nu_c(\cdot\mid \pi)}(\widetilde \varphi_\prB(\pi))$.
There are numerical $0<c_1<C_1<\infty$ such that
\begin{equation}
 c_1(\gamma-\gamma')^\top G_\pi(c)(\gamma-\gamma')
 \le h^2(\nu_\gamma(\cdot\mid \pi),\nu_{\gamma'}(\cdot\mid \pi))
 \le C_1(\gamma-\gamma')^\top G_\pi(c)(\gamma-\gamma').
 \label{d018:eq:local-hf}
\end{equation}
Also $\tr G_\pi(c)\le1$ and $\|\gamma-\gamma'\|_2^2\le C\rho_g$.
These conclusions require neither a lower probability bound nor a nonsingular Fisher matrix.
\end{lemma}
\begin{proof}[Proof of \Cref{d018:lem:local-hf}]
Apply \cref{d018:lem:normalization} to the finite group rows before taking mixed commitments.
Their norms are at most one and their determinant-design second moment is $I/\rho_g$.
A uniform bound of $1/4$ on these logit differences over pure leader commitments supported on $I$ therefore bounds the squared parameter difference by $\rho_g/16$.
All mixed logit differences obey the same uniform bound by convexity.
For every point on the segment between the two candidates, its categorical density relative to $\nu_c$ lies between two numerical constants.
The identity $\Var_\nu(v)=\inf_{z\in\R}\E_\nu(v-z)^2$ then compares every directional covariance to that under $\nu_c$, including singular directions.

At the fixed commitment $\pi$, define the log-partition function $\ell_\pi(\gamma)=\log\sum\limits_{b\in\cB}\exp(\widetilde\varphi_b(\pi)^\top\gamma)$.
The affinity has the exact expression
\begin{equation*}
 1-h^2(\nu_\gamma,\nu_{\gamma'})
 =\exp\left\{\ell_\pi((\gamma+\gamma')/2)-\tfrac12 \ell_\pi(\gamma)-\tfrac12 \ell_\pi(\gamma')\right\}.
\end{equation*}
The nonnegative Jensen gap given by the negative of the exponent is between numerical multiples of $(\gamma-\gamma')^\top G_\pi(c)(\gamma-\gamma')$, by the segment Hessian comparison.
It is bounded by a numerical constant on the cell.
The inequalities $1-e^{-u}\asymp u$ for such $u\ge0$ prove \eqref{d018:eq:local-hf}.
Finally $\tr\Cov_\nu(\widetilde \varphi_\prB)\le\E_\nu\|\widetilde \varphi_\prB\|_2^2\le1$.
\end{proof}

\begin{lemma}[Pathwise variable-witness determinant bound]
\label{d018:lem:variable-det}
Let $G_1,\ldots,G_m$ be arbitrary positive semidefinite $\rho\times\rho$
matrices, and put $V_k=V_1+\sum_{i<k}G_i$ for a positive definite $V_1$.
For arbitrary vectors $v_k$, suppose $v_k^\top V_kv_k\le B_{\rm det}$ for all $k$.
Then
\begin{equation*}
 \sum_{k\le m}\min\{1,v_k^\top G_kv_k\}
 \le C\max\{1,B_{\rm det}\}\log\frac{\det V_{m+1}}{\det V_1}.
\end{equation*}
For $V_1=I$ and $G_i\preceq I$, the logarithm is at most $\rho\log(1+m)$.
No vector or matrix in this assertion is required to be predictable.
\end{lemma}
\begin{proof}[Proof of \Cref{d018:lem:variable-det}]
The pointwise bound $v_k^\top G_kv_k\le B_{\rm det}\tr(V_k^{-1}G_k)$ follows by conjugating with $V_k^{1/2}$ and bounding the largest eigenvalue by the trace.
For $A_k=V_k^{-1/2}G_kV_k^{-1/2}$, we have $\det V_{k+1}/\det V_k=\det(I+A_k)\ge1+\tr A_k$.
Since $\log(1+x)\ge(\log2)\min\{1,x\}$ for $x\ge0$, summing the log determinant increments proves the bound.
When $V_1=I$ and $G_i\preceq I$, we have $V_{m+1}\preceq(1+m)I$.
Everything is deterministic matrix algebra on the realized path; a witness using a later candidate is allowed.
\end{proof}

\begin{theorem}[Cumulative Hellinger error under projected covers]
\label{d018:thm:projected-fit}
At one step, suppose $\pi_i\in\Pi_{\rm sp}$, $\beta_i\in\Theta_{h,\zeta}$, and every selected parameter has cumulative past Hellinger error at most $B_0\ge0$.
Then, for every prefix $n\le T$,
\begin{equation}
 \sum_{i\le n}h^2(p_i,\nu_{\beta_i,i})
 \le C(B_0+1)\mathsf N_h(\zeta)(1+k_h L).
 \label{d018:eq:projected-fit}
\end{equation}
The conclusion is pathwise and permits candidates chosen from the analytical fitting sets; the actual MLE sublevel sets need not be nested.
\end{theorem}
\begin{proof}[Proof of \Cref{d018:thm:projected-fit}]
Group the queries by $g=(h,s_i,\supp \pi_i)$, using the query notation of \Cref{sec:response-interface}.
For $\rho_g=0$ every candidate induces the same uniform response on the group, giving no discrepancy.
Otherwise project the parameter set onto the group's contrast span.
By determinant normalization its image belongs to $2\zeta K_g$, where $K_g$ is the unit ball of the norm given by the largest absolute logit over pure leader commitments and follower actions in that group.
A maximal $1/8$-separated set covers this image by $1/8$ balls and has at most $(1+C\zeta)^{\rho_g}$ points, by the elementary volume-packing argument in this norm.
For each fixed radius, use fixed centers and tie-broken cells.
Color each selected candidate by its group and cell.

Take one color appearing at times $t_1<\cdots<t_m\le n$ and let $\beta_\circ=\beta_{t_m}$.
For each $k\le m$, both $\beta_{t_k}$ and $\beta_\circ$ have cumulative Hellinger error relative to the true response at most $B_0$ on all queries before $t_k$.
For the latter this follows from nonnegativity of the losses and its fit at $t_m$, equivalently from the nested analytical sets
\begin{equation*}
 \cD_t=\left\{\beta\in\Theta_{h,\zeta}:\sum_{i<t}h^2(p_i,\nu_{\beta,i})\le B_0\right\}.
\end{equation*}
Let $v_k$ be their difference in the group's normalized coordinates and let $G_k$ be the categorical covariance at the fixed cell center for query $t_k$.
The triangle inequality for Hellinger distance, together with $(x+y)^2\le2(x^2+y^2)$ and \cref{d018:lem:local-hf}, gives
\begin{equation*}
 \sum_{j<k}v_k^\top G_jv_k\le CB_0,
 \qquad \|v_k\|_2^2\le C\rho_g.
\end{equation*}
Set $V_1=I/\rho_g$ and $V_k=V_1+\sum_{j<k}G_j$.
The preceding inequalities give $v_k^\top V_kv_k\le C(B_0+1)$.
Since $\tr V_{m+1}\le1+m$, the arithmetic--geometric mean inequality gives $\det V_{m+1}/\det V_1\le(1+m)^{\rho_g}$.
By \cref{d018:lem:local-hf,d018:lem:variable-det} and $h^2\le1$, the sum of current within-cell discrepancies is at most $C(B_0+1)\rho_g\log(1+m)$.
The sum of truth discrepancies for $\beta_\circ$ over $t_1,\ldots,t_{m-1}$ is at most $B_0$, while its last discrepancy is at most one.
Since $\rho_g\le k_h$, another Hellinger triangle inequality bounds the entire color's truth discrepancy by $C(B_0+1)(1+k_hL)$.
Summing over at most $\mathsf N_h(\zeta)$ colors proves \eqref{d018:eq:projected-fit}.
\end{proof}

\subsection{Stable labels and the global response parameter set}

\paragraph{Stable-label variance localization}
The next argument controls stable labels on the same all-prefix likelihood event used by the executable base.
Fix a step $h$ with $k_h>0$ and write $B_0=B_{0,h}$ for the budget in \eqref{d018:eq:fitbudget}.
Write $\beta^*=\beta_h^\star$ and $\varphi_{i,b}=\varphi_h(s_i,\pi_i,b)$, using the queries of \Cref{sec:response-interface}.
Define the nested analytical sets
\begin{equation}
 \cD_i=\left\{\beta\in\Theta_{h,\zeta}:
      \sum_{j<i}h^2(p_j,\nu_{\beta,j})\le B_0\right\}.
 \label{d018:eq:analytic-set}
\end{equation}
For a label $\prB$, let $u_i(\prB)=\max_{\beta\in\cD_i}\nu_{\beta,i}(\prB)$ and
$l_i(\prB)=\min_{\beta\in\cD_i}\nu_{\beta,i}(\prB)$.
Call it stable when $u_i(\prB)\le2l_i(\prB)$, and let $\mathcal S_i^{\rm st}$ and $\mathcal U_i^{\rm st}$ be the stable and unstable labels.
When the stable set has positive mass, put
\begin{equation*}
 \bar \varphi_i=\E_{p_i(\cdot\mid\mathcal S_i^{\rm st})}\varphi_{i,\prB},\qquad
 G_i=\sum_{\prB\in\mathcal S_i^{\rm st}}p_i(\prB)(\varphi_{i,\prB}-\bar \varphi_i)(\varphi_{i,\prB}-\bar \varphi_i)^\top,
 \quad V_i^F=\lambda_h^F I+\sum_{j<i}G_j.
\end{equation*}
For an empty stable set, set $G_i=0$; the definition $V_i^F=\lambda_h^F I+\sum_{j<i}G_j$ applies in all cases.

\begin{lemma}[Stable radius and test-function alignment]
\label{d018:lem:stable}
For every $\beta_t\in\cD_t$ and $\Delta_t=\beta_t-\beta^*$,
\begin{equation}
 \norm{\Delta_t}_{V_t^F}^2\le16+CB_0.
 \label{d018:eq:stable-radius}
\end{equation}
For any $\beta_i\in\cD_i$ and test function $g_i:\cB\to[0,1]$, let $c_i$ be its conditional $p_i$-mean on the stable set, or any midrange value when that set is empty.
Then
\begin{equation}
 |\E_{\nu_{\beta_i,i}}g_i-\E_{p_i}g_i|
 \le C\sqrt{\Var_{p_i}(g_i)\,\Delta_i^\top G_i\Delta_i}
       +\sum_{\prB\in\mathcal U_i^{\rm st}}(p_i(\prB)+\nu_{\beta_i,i}(\prB))|g_i(\prB)-c_i|.
 \label{eq:response-test-error}
\end{equation}
\end{lemma}
\begin{proof}[Proof of \Cref{d018:lem:stable}]
Nestedness implies $\beta_t,\beta^*\in\cD_i$ for all $i<t$.
On an old stable label, $\nu_{\beta_t,i}(\prB)/p_i(\prB)\in[1/2,2]$.
Writing $\rho_\prB=\log(\nu_{\beta_t,i}(\prB)/p_i(\prB))=\varphi_{i,\prB}^\top\Delta_t-c$, the least-squares characterization of a weighted mean gives
\begin{equation*}
 \Delta_t^\top G_i\Delta_t
 \le\sum_{\prB\in\mathcal S_i^{\rm st}}p_i(\prB)\rho_\prB^2
 \le C h^2(p_i,\nu_{\beta_t,i}).
\end{equation*}
Here the last inequality follows from $|\rho_\prB|\le\log2$ and
$\rho_\prB^2\le C(e^{\rho_\prB/2}-1)^2$ on that interval.
Summation uses the bound on cumulative past Hellinger error; the ridge contribution is at most sixteen since
$\norm{\Delta_t}\le4\zeta\sqrt{k_h}$.

For \eqref{eq:response-test-error}, subtract $c_i$ and charge unstable labels directly.
Write $\nu=\nu_{\beta_i,i}$ and $p=p_i$; on the stable set, their conditional density ratios lie in $[1/4,4]$.
Their exponential interpolation has density ratio in $[1/16,16]$ relative to conditional $p$.
The derivative of the interpolated expectation of the test function is the covariance of $g_i$ and $\varphi_{i,\prB}^\top\Delta_i$.
Cauchy--Schwarz, integration, and the bounded density ratios control it by the square root of the two conditional $p$ variances.
Multiplying by $\nu(\mathcal S_i^{\rm st})\le2p(\mathcal S_i^{\rm st})$ gives the first term in \eqref{eq:response-test-error}; the stable conditional mean of $g_i-c_i$ under $p$ is zero.
This also proves the assertion when there are no stable labels, since only the directly charged term remains.
\end{proof}

\begin{lemma}[Cumulative Hellinger error over the full response domain]
\label{d018:lem:global-fit}
Fix one step with $k_h>0$.
Let $\pi_i$ be arbitrary actual commitments, let $p_i=\nu_{\beta^*,i}$, and let $\beta_i\in\Theta_{h,\zeta}$ satisfy
\begin{equation*}
 \sum_{j<i}h^2(p_j,\nu_{\beta_i,j})\le B_{0,h}
 \qquad\text{for every }i.
\end{equation*}
Then every prefix obeys
\begin{equation}
 \sum_{i\le n}h^2(p_i,\nu_{\beta_i,i})
 \le C(B_{0,h}+1)N_{h,\zeta}^{\rm rank}(1+k_hL).
 \label{d018:eq:global-fit}
\end{equation}
The statement is pathwise and does not require the sequence $\beta_i$ to be predictable.
\end{lemma}
\begin{proof}[Proof of \Cref{d018:lem:global-fit}]
Define the norm
\[
 \|\beta\|_{K_h}\defeq\max_{s,a,b}|\varphi_h(s,a,b)^\top\beta|
\]
on the normalized contrast coordinates. Its unit ball $K_h$ satisfies $\Theta_{h,\zeta}=2\zeta K_h$.
A maximal $1/16$-separated set in this norm gives a deterministic cover by $1/16$-balls with cardinality at most $(1+C\zeta)^{k_h}$.
Indeed, disjoint $1/32$-balls around the packing centers are contained in $(2\zeta+1/32)K_h$, and the ratio of the corresponding $k_h$-dimensional volumes gives the stated bound.
Assign each parameter to a nearest center using deterministic tie breaking.
For two parameters in one cell, the logit difference at every pure leader commitment is at most $1/8$, and therefore the logit difference at every mixed commitment is at most $1/8$ as well.

Take one nonempty cell appearing at times $t_1<\cdots<t_m$ and put $\beta_\circ=\beta_{t_m}$.
Let $c$ be the fixed center of that cell and, for query $t_k$, define
\begin{equation*}
  G_k(c)=\operatorname{Cov}_{\nu_{h,c}(\cdot\mid s_{t_k},\pi_{t_k})}
 \bigl(\varphi_h(s_{t_k},\pi_{t_k},\prB)\bigr).
\end{equation*}
The local categorical Hellinger--Fisher comparison of \Cref{d018:lem:local-hf} applies on the global contrast span: the numerical cell diameter gives constant density-ratio comparison along the segment between two parameters, and hence
\begin{equation}
 h^2(\nu_\beta,\nu_{\gamma})\asymp
 (\beta-\gamma)^\top G_k(c)(\beta-\gamma)
 \label{d018:eq:global-local-hf}
\end{equation}
for every two parameters in the cell at the current query.
Moreover $\operatorname{tr}G_k(c)\le1$.
The determinant normalization of the primitive contrast rows has second moment $I/k_h$, so the $K_h$-diameter of the cell also gives
\begin{equation}
 \|\beta-\gamma\|_2^2\le C k_h
 \label{d018:eq:global-euclid-cell}
\end{equation}
inside a cell.

For $v_k=\beta_{t_k}-\beta_\circ$, the last-selected parameter belongs to every earlier nested analytical set defined by the bound on past Hellinger error, because the sum at $t_m$ includes all earlier nonnegative Hellinger losses.
Thus the Hellinger triangle inequality and \eqref{d018:eq:global-local-hf} imply
\begin{equation*}
 \sum_{j<k}v_k^\top G_j(c)v_k\le C B_{0,h}.
\end{equation*}
Define
\[
 V_k=k_h^{-1}I+\sum_{j<k}G_j(c),\qquad
 A_k=V_k^{-1/2}G_k(c)V_k^{-1/2}.
\]
Combining the preceding fit bound with \eqref{d018:eq:global-euclid-cell} gives $v_k^\top V_kv_k\le C(B_{0,h}+1)$.
Consequently, $v_k^\top G_k(c)v_k\le C(B_{0,h}+1)\operatorname{tr}A_k$.
For every positive semidefinite $A$, we have $\det(I+A)\ge1+\operatorname{tr}A$ and $\log(1+x)\ge(\log2)\min\{1,x\}$ for $x\ge0$.
Thus \eqref{d018:eq:global-local-hf} and $h^2\le1$ give
\[
 h^2(\nu_{\beta_{t_k},t_k},\nu_{\beta_\circ,t_k})
 \le C(B_{0,h}+1)\min\{1,\operatorname{tr}A_k\}
 \le C(B_{0,h}+1)\log\det(I+A_k).
\]
The recursion $V_{k+1}=V_k+G_k(c)$ and the bound $\operatorname{tr}V_{m+1}\le1+m$, together with the arithmetic--geometric mean inequality, yield
\[
 \sum_{k=1}^m\log\det(I+A_k)
 =\log\frac{\det V_{m+1}}{\det(k_h^{-1}I)}
 \le k_h\log(1+m).
\]
Consequently,
\begin{equation*}
 \sum_{k\le m}h^2(\nu_{\beta_{t_k},t_k},\nu_{\beta_\circ,t_k})
 \le C(B_{0,h}+1)k_h\log(1+T).
\end{equation*}
The truth discrepancy of $\beta_\circ$ over $t_1,\ldots,t_{m-1}$ is at most $B_{0,h}$ by the bound on its cumulative past Hellinger error, and its last discrepancy is at most one.
A final application of the Hellinger triangle inequality and $(x+y)^2\le2(x^2+y^2)$ bounds the cumulative squared Hellinger error at the queries assigned to this cell by
\begin{equation*}
 C(B_{0,h}+1)(1+k_hL).
\end{equation*}
Summing over the deterministic global cells proves \eqref{d018:eq:global-fit}.
All uses of $\beta_\circ$ after the likelihood event are deterministic pathwise comparisons.
\end{proof}

\subsection{The direct response error bound and the three-mode inequality}\label{dep:response-energy}

\paragraph{A clipped linear-fit calculation.}
Let $v_i\in\mathbb R^r$, $\|v_i\|\le1$, and let $w_t$ satisfy $\|w_t\|\le R$ and
$\sum_{i<t}\min\{1,(v_i^\top w_t)^2\}\le b$.
Then
\begin{equation}\label{eq:dep-clipped-fit}
 \sum_{t\le T}\min\{1,(v_t^\top w_t)^2\}
 \le1+Cr\log(e+T^2R^2/r)\{b\log(eT)+1\}.
\end{equation}
To prove it, fix $0<\alpha<1$ and process only rows with $|v_t^\top w_t|>\alpha$.
A row is independent of an existing group when some vector of Euclidean norm at most $R$ has sum of squared predictions on the group at most $\alpha^2$ but has current squared prediction greater than $\alpha^2$.
Append it to such a group whenever possible; otherwise start a new group.
Dependence on a group forces its actual witness to spend more than $\alpha^2$ of clipped fit there: when clipped fit is at most $\alpha^2<1$, none of its individual raw squared predictions can have been clipped.
There are therefore at most $1+\lfloor b/\alpha^2\rfloor$ groups.
In an independent group with prior row indices $J$, the design $\alpha^2R^{-2}I+\sum_{i\in J}v_iv_i^\top$ gives each independence witness squared norm at most $2\alpha^2$.
Every appended row has leverage greater than $1/2$ and increases the determinant by a factor greater than $3/2$.
The trace bound on that determinant limits the group length to
$Cr\log(1+TR^2/(r\alpha^2))$.
Integrate this counting bound with $\alpha=\sqrt x$ over $x\in[1/T,1]$; the interval below $1/T$ contributes at most one.
This gives \eqref{eq:dep-clipped-fit}.
No predictability assumption is needed for this deterministic calculation.

\paragraph{Direct bound on cumulative Hellinger error.}
Normalize the feature differences across follower actions by a determinant design on their rank-$r$ span, so $\|\varphi(s,a,b)\|\le1$, $\varphi(s,a,b_0)=0$ and
\[
 \mathcal K_Z=\{\beta:|\varphi(s,a,b)^\top\beta|\le2Z\ \text{for all }s,a,b\}
 \subseteq B_2^r(2Z\sqrt r).
\]
Suppose the true stepwise response parameter belongs to $\mathcal K_Z$.
For $Z$ fixed before sampling, apply the square-root
likelihood process \eqref{d018:eq:hell-mart} to each point of a preassigned proper finite cover.
Ville's inequality, a union bound over this cover, and the logit-metric extension described below give simultaneous bounds for all candidates and prefixes.
Intersecting the prefix constraints gives nested sets containing truth and satisfying
\begin{equation}\label{eq:dep-response-fit}
 \sum_{i<t}h^2(p_i,\nu_{\beta,i})\le B_{0,Z}=C(r+1)L_Z
 \quad\text{for every current candidate},
\end{equation}
where $L_Z=C[1+\log((r+1)(H+1)(T+1)(Z+1)/\delta)]$.
The cover uses the maximum logit metric over pure leader commitments, in which log probabilities are 2-Lipschitz; no union over individual labels is required for this fit event.
For $\nu_b=p_be^{f_b}/\sum_{b'\in\cB}p_{b'}e^{f_{b'}}$ with $f_{b_0}=0$ and $p_{\min}=\min_{b\in\cB} p_b$,
\begin{equation}\label{eq:dep-categorical-inverse}
 \frac{p_{\min}}{256}\min\{1,\max_{b\in\cB}|f_b|^2\}
 \le h^2(p,\nu)\le\min\{\max_{b\in\cB}|f_b|^2,1\}.
\end{equation}
Indeed the range of $\log(\nu_b/p_b)$ is the range of $f$, so some absolute log ratio is at least $\max_{b\in\cB}|f_b|/2$.
Use $(e^{x/2}-1)^2\ge\min\{1,x^2\}/32$ for the lower bound.
For the upper bound the square-root probability path along $p_s\propto pe^{sf}$ has speed $\sqrt{\Var_{p_s}f}/2\le\operatorname{span}(f)/4$.
The pairwise logit span in \eqref{eq:effective-scale} gives $p_{\min}\ge e^{-2\varsigma_*}/B$ for every step and mixed commitment.
At each query, choose a follower label maximizing the absolute anchored logit difference $|f_b|$ for the current candidate relative to the true parameter.
Every later witness still fits the resulting earlier chosen rows by \eqref{eq:dep-categorical-inverse} and \eqref{eq:dep-response-fit}.
Apply \eqref{eq:dep-clipped-fit} with radius $4Z\sqrt r$ to get
\begin{equation}\label{eq:dep-allfit-direct}
 \sum_{i=1}^T h^2(p_i,\nu_{\beta_i,i})
 \le CBe^{2\varsigma_*}r(r+1)L_Z^3.
\end{equation}
This holds for every analytical candidate sequence on the simultaneous fit event.
More generally, the same calculation replaces $Be^{2\varsigma_*}$ by $q^{-1}$ whenever $p_{\min}\ge q>0$ at every query.

\begin{proof}[Proof of \Cref{thm:three-mode-response}]\label{proof:P23}
Work on the simultaneous likelihood event of \Cref{d018:lem:likelihood}.
The response is known when $k_h=0$, so the error is identically zero in that case.
For a positive-rank step $h$, fix either candidate sequence, a predictable test sequence as in the theorem, and a prefix $n\in[T]$.
In the following sums, $i\le n$.
Use the stable Fisher construction of \Cref{d018:lem:stable}.
For each query use the analytical set $\cD_i$ in \eqref{d018:eq:analytic-set} and the stable labels defined immediately afterward.
For every unstable label select its maximizing and minimizing witnesses in that set.
If their probabilities are $u>2l$, then
\[
 p_i(b)+\nu_{\beta_i,i}(b)\le2u
 \le C h^2(\nu_{\max,i},\nu_{\min,i})
 \le C[h^2(p_i,\nu_{\max,i})+h^2(p_i,\nu_{\min,i})].
\]
At all other queries, complete each witness sequence with the true response parameter.
The bound on cumulative Hellinger error under projected covers in \Cref{d018:thm:projected-fit} pays
$CB(B_{0,h}+1)\mathsf N_h(\zeta)(1+k_hL)$ over these witnesses.
The global bound \Cref{d018:lem:global-fit} pays the same expression with
$\mathsf N_h(\zeta)$
replaced by $N^{\rm rank}_{h,\zeta}$.
The direct bound on cumulative Hellinger error in \Cref{dep:response-energy}, specifically \eqref{eq:dep-allfit-direct}, contributes
$CB^2e^{2\varsigma_*}k_h(k_h+1)L^3\le CB^2e^{2\zeta}k_h(k_h+1)L^3$.
The logarithm $L_Z$ in that calculation is bounded by $CL$ because the present scale is at most $2H(T+1)$.

For the stable error let $w_i=\tr[(V_i^F)^{-1}G_i]$.
The radius \eqref{d018:eq:stable-radius} gives
$\Delta_i^\top G_i\Delta_i\le C(B_{0,h}+1)w_i$.
The matrix determinant identity, $\tr G_i\le1$, and the ridge choice in \eqref{eq:response-likelihood} give
\[
 \sum_{i=1}^n\min\{1,w_i\}\le Ck_h\log(1+Tk_h(1+\zeta)^2)\le Ck_h L.
\]
When $w_i\le1$, Cauchy--Schwarz in \eqref{eq:response-test-error} gives $Ck_hL\sqrt{\sum_{i=1}^n\Var_{p_i}g_i}$.
For the remaining indices use the bounded test-function prediction error and the clipped potential; the cost is at most $Ck_h(k_h+1)L^2$.
The three bounds share the same true probability-weighted covariance and hence the same variance-sensitive leading term; only the pathwise charge for unstable labels changes.
Taking the minimum of the three additive costs on this candidate and test-function path gives the bound.
The argument is deterministic on the simultaneous likelihood event, so it holds there for both candidate sequences, all the specified tests, and all prefixes.
\end{proof}

\subsection{Candidates with bounded cumulative past Hellinger error}

The following extension isolates the condition on cumulative past Hellinger error used in the preceding response analysis.
\begin{lemma}[Response sequences with bounded cumulative past Hellinger error]\label{r5:lem:any-candidate}
Fix a query path and component radii in $[1,H(T+1)]$ such that each response parameter set contains the corresponding true parameter.
Suppose the queries use sparse commitments and, at each boundary, the candidate $\beta_{t,h}\in\Theta_{h,z_h}$ has cumulative squared Hellinger error at most $C_0(k_h+1)L$ on the preceding queries, where $C_0$ is a fixed numerical constant.
If $p_{t,h}(b)\ge B^{-1}e^{-2z_h}$ for every query $t$ and label $b$ at step $h$, then every $g_{t,h}\in[0,1]^B$ satisfies
\[
 \sum_{t\le n}|\E_{\nu_{\beta_{t,h},t}}g_{t,h}-\E_{p_{t,h}}g_{t,h}|
 \le C k_hL\sqrt{\sum_{t\le n}\Var_{p_{t,h}}(g_{t,h})}
       +\max\{1,C_0/c_{\rm fit}\}\,\overline{\mathsf C}_h(z_h)
 \qquad(n\le T).
\]
Without the preceding probability condition, the same bound holds with $\mathsf C^{\rm exp}_{h,\varsigma_h}$ as the direct entry in the minimum defining $\overline{\mathsf C}_h(z_h)$.
For general commitments, the same bounds hold with the projected cost omitted.
For a rectangle fixed before sampling and containing the true parameters, and for predictable queries, with probability at least $1-\delta/8$ every set $\cC_{t,h}$ formed using $\zeta=z_h$ in \eqref{d018:eq:confidence} contains $\beta_h^\star$ and all its members satisfy the fit condition with $C_0=c_{\rm fit}$.
The conclusion also applies to a represented confidence set whose members obey the same bound on cumulative past Hellinger error.
Constants may depend on $C_0$, but not on model parameters.
No per-query maximizing property of $\beta_{t,h}$ is required.
\end{lemma}
\begin{proof}[Proof of \Cref{r5:lem:any-candidate}]
At each step with $k_h>0$, the assumed fit bound places every current candidate in $\mathcal D_t$ of \eqref{d018:eq:analytic-set} with $\zeta=z_h$ and $B_0=C_0(k_h+1)L$.
For such a rectangle and predictable queries, apply the likelihood argument in the proof of \Cref{d018:lem:likelihood} with $\zeta=z_h$ at each step and a total failure probability of $\delta/8$.
Membership in $\Theta_{h,z_h}$ bounds the ridge penalty of the true parameter by two at each positive-rank step, giving the stated simultaneous event.
The argument is conditional on the actual query and therefore remains valid for the present planner.
For each old query, define stable labels using the maximum and minimum probabilities over $\mathcal D_i$, as defined immediately after \eqref{d018:eq:analytic-set}.
The proof of \Cref{d018:lem:stable} uses only membership $\beta_t,\beta^*\in\mathcal D_i$ to obtain
\[
 \|\beta_t-\beta^*\|_{V_t^F}^2\le16+CB_0.
\]
Its test-function comparison holds for an arbitrary bounded test
and an arbitrary such candidate.
The clipped determinant potential and Cauchy--Schwarz bound the stable contributions by the displayed variance term plus $Ck_h(k_h+1)L^2$.
For each unstable label choose parameters in $\mathcal D_i$ attaining its maximum and minimum probabilities and complete the witness sequences with the true parameter at other queries.
With $B_0$ in place of $B_{0,h}$, apply the proof of
\Cref{d018:lem:global-fit} and, for sparse commitments, \Cref{d018:thm:projected-fit}. Both arguments are pathwise and do not require the witnesses to be optimistic or predictable.
The global cover gives the rank cost. For sparse commitments the stepwise projected cover gives the cost based on $\mathsf N_h(z_h)$.
In both cover bounds, $B_0+1\le\max\{1,C_0/c_{\rm fit}\}(B_{0,h}+1)$.
At a positive-rank step $h$, \eqref{eq:effective-scale} gives $p_{t,h}(b)\ge B^{-1}e^{-2\varsigma_h}$ for every query.
In the stepwise calculation of \eqref{eq:dep-allfit-direct}, membership in $\Theta_{h,z_h}$ bounds the norm of each witness difference by $4z_h\sqrt{k_h}$, and $z_h\le H(T+1)$ gives $L_{z_h}\le CL$.
For a label probability floor $q>0$, \eqref{eq:dep-categorical-inverse} gives the clipped-fit allowance $b=256B_0/q$ in \eqref{eq:dep-clipped-fit}. Its right-hand side is affine in $b$, so the same factor multiplies the direct cost $\mathsf C^{\rm exp}_{h,\varsigma_h}$, or $\mathsf C^{\rm exp}_{h,z_h}$ under the probability condition in the statement.
Taking the minimum of the applicable costs on the same candidate and test path gives the claims.
At a zero-rank step the prediction error vanishes.
Every use of a candidate in this derivation relies on its cumulative past Hellinger error bound, not on the optimization that selected it.
\end{proof}

\section{Environment learning and the rationality-agnostic guarantee}\label{app:control}

The control proof keeps the response and environment charges separate until the final scalar fixed point.
Unweighted reward regression and variance-weighted transition regression yield confidence intervals at every state-action triple.
The optimistic planner turns these intervals into monotone upper and lower state-value bounds.
The regret bound obtained from the Bellman-gap recursion couples their observable widths to regret.
The valid-scale regret bound includes the additive response costs linearly, with each step's cost weighted by its remaining horizon.
The rectangular allocation removes the need to know a valid component scale; its proof is given separately in \Cref{app:RAGO-regret-proof}.

\subsection{Predictable conversions and trajectory variation}\label{d019:sec:control}

The factorization $\pi\otimes \nu_h(\cdot\mid s,\pi)$ permits the proof to reveal the follower label before the leader action, conditionally on the state and already announced commitment.
This analytical order has the same joint law as the sampling order in the model and does not permit a new commitment within the episode.
We separate within-episode conditional expectations from pre-episode conditional pseudo-regret throughout.
Write $S_{t,h}=s_h^t$, $a_{t,h}=a_h^t$, $b_{t,h}=b_h^t$, and $Y_{t,h}=Y_h^t$ for the trajectory variables in these proofs.
In the learning experiment, $\cF_{t,0}$ denotes the history including the private randomization used so far and the announced policy for episode $t$, before its initial state is drawn.
All processes in this section can be stopped before the first invalid pre-episode confidence construction with the predictable stopping construction in the proof of \Cref{thm:valid-rectangle}.
They agree with the actual processes on the simultaneous confidence event.

\begin{lemma}[Nonnegative predictable--realized conversion]
\label{d019:lem:conversion}
Let $(X_i)_{i\ge1}$ be adapted to a filtration $(\cF_i)_{i\ge0}$, with $0\le X_i\le R$ almost surely for a deterministic constant $R\ge0$.
For $\delta'\in(0,1)$, set $\mu_i=\E[X_i\mid\cF_{i-1}]$.
Then, with probability at least $1-\delta'$, simultaneously for every integer $n\ge1$,
\begin{equation}
 \sum_{i=1}^n\mu_i\le2\sum_{i=1}^nX_i+2R\log(2/\delta'),
 \qquad
 \sum_{i=1}^nX_i\le2\sum_{i=1}^n\mu_i+R\log(2/\delta').
 \label{d019:eq:conversion}
\end{equation}
\end{lemma}
\begin{proof}[Proof of \Cref{d019:lem:conversion}]
The case $R=0$ is immediate, so assume $R>0$.
For $0\le x\le1$, convexity gives
$e^{-x}\le1-(1-e^{-1})x$ and $e^x\le1+(e-1)x$.
These inequalities construct exponential supermartingales for
$(1-e^{-1})\sum_{i=1}^n\mu_i/R-\sum_{i=1}^n X_i/R$ and
$\sum_{i=1}^n X_i/R-(e-1)\sum_{i=1}^n\mu_i/R$.
Ville's inequality, $(1-e^{-1})^{-1}<2$, and $e-1<2$ prove \eqref{d019:eq:conversion}.
\end{proof}
The same statement applies to the within-episode or the episode-boundary filtration when $X_i$ and $R$ are chosen for that filtration.

\begin{lemma}[Episodewise quadratic-variation bound]
\label{d019:lem:qv}
For a bounded supermartingale $Z\in[0,1]$ within each episode, including finitely many intermediate information nodes, let $Q_t$ be the sum of its one-step conditional variances during episode $t$.
For every $\delta'\in(0,1)$, with probability at least $1-\delta'$, simultaneously in the number of episodes $n$,
\begin{equation}
 \sum_{t\le n}Q_t\le14n+35\log(1/\delta').
 \label{d019:eq:qv}
\end{equation}
Write $\cF_{t,0}$ for the history before the initial draw in episode $t$.
The initial law of $Z$ may depend on this history.
\end{lemma}
\begin{proof}[Proof of \Cref{d019:lem:qv}]
For $f(z)=2z-z^2$ and $m_j=\E[Z_{j+1}\mid\cF_j]$, direct expansion gives
\begin{equation*}
 f(Z_j)-\E[f(Z_{j+1})\mid\cF_j]
 =\Var(Z_{j+1}\mid\cF_j)+(Z_j-m_j)(2-Z_j-m_j)
 \ge\Var(Z_{j+1}\mid\cF_j).
\end{equation*}
Therefore, at any within-episode stopping time, the expected remaining quadratic variation is at most one.
Each one-step variance is at most $1/4$.
Let $\upsilon_k$ be the first time the accumulated variation reaches $6k$.
After $\upsilon_{k-1}$ the overshoot is at most $1/4$, so reaching $\upsilon_k$ requires at least $23/4$ additional variation.
Conditional Markov inequality bounds that probability by $4/23<1/2$; the first block has probability at most $1/6$.
Thus $\PP(Q_t\ge6k\mid\cF_{t,0})\le2^{-k}$.
For $\lambda_0=\log2/24$, integration of this tail gives
\begin{equation*}
 \E[e^{\lambda_0Q_t}\mid\cF_{t,0}]
 \le1+\frac{2^{1/4}-1}{1-2^{-3/4}}=:c_*<1.47.
\end{equation*}
The episode-boundary exponential supermartingale and Ville's inequality imply
$\sum_{t\le n}Q_t\le n\log(c_*)/\lambda_0+\log(1/\delta')/\lambda_0$.
The inequalities $\log(c_*)/\lambda_0<14$ and $1/\lambda_0<35$ yield \eqref{d019:eq:qv}.
\end{proof}

\subsection{A self-normalized score with a local range condition}\label{r9:app:environment}

\begin{lemma}[Self-normalized concentration with variance and local range control]
\label{r9:lem:score}
Let $p,N$ be positive integers, $\lambda>0$, and $X\ge0$.
Fix a filtration $(\cF_i)_{i\ge0}$ and write $\mathbb E_{i-1}[\,\cdot\,]=\E[\,\cdot\mid\cF_{i-1}]$.
Let $x_i\in\mathbb R^p$ and $R_i\ge0$ be predictable with respect to this filtration, with $\|x_i\|_2\le X$.
Let $\epsilon_i$ be $\cF_i$-measurable and satisfy $\mathbb E_{i-1}\epsilon_i=0$, $|\epsilon_i|\le R_i$, and $\mathbb E_{i-1}\epsilon_i^2\le v$ for a fixed $v>0$.
Set $V_n=\lambda I+\sum_{i\le n}x_ix_i^\top$, $S_n=\sum_{i\le n}x_i\epsilon_i$, and fix a maximum sample count $N$.
For $\alpha\in(0,1)$ put
\[
 K=p+\frac p2\log\!\left(1+\frac{NX^2}{p\lambda}\right)+\log(1/\alpha).
\]
Suppose, on every path on which the process has not been predictably stopped, that
\begin{equation}\label{r9:eq:local-range}
 R_i\|x_i\|_{V_{i-1}^{-1}}\le\frac{\sqrt v}{2\sqrt K}.
\end{equation}
Then, with probability at least $1-\alpha$, simultaneously for $n\le N$,
\begin{equation}\label{r9:eq:score}
 \|S_n\|_{V_n^{-1}}\le8\sqrt{vK}.
\end{equation}
A fixed finite family of $m$ adapted noise processes satisfying these assumptions can be treated simultaneously by replacing $\alpha$ with $\alpha/m$ in $K$ and in the local-range condition.
The processes may use the same data and need not be independent.
Predictable stopping means that both $x_i$ and $\epsilon_i$ are set to zero from the stopping point onward.
\end{lemma}

\begin{proof}[Proof of \Cref{r9:lem:score}]
For each fixed $\theta\in\mathbb R^p$, define the predictable survival indicator
\[
 A_n(\theta)=\prod_{i\le n}\mathbf1\{|\theta^\top x_i|R_i\le1\}.
\]
The inequality $e^z\le1+z+z^2$ for $|z|\le1$ implies
$\mathbb E_{i-1}e^{\theta^\top x_i\epsilon_i}\le
 \exp\{v(\theta^\top x_i)^2\}$ whenever the corresponding survival condition holds.
Consequently
\[
 M_n(\theta)=A_n(\theta)
 \exp\{\theta^\top S_n-v\theta^\top(V_n-\lambda I)\theta\}
\]
is a nonnegative supermartingale starting at one.
Killing it before an increment cannot increase its conditional expectation.
Integrate against the fixed probability law
$P_0=\mathcal N(0,(v\lambda)^{-1}I)$.
Tonelli's theorem gives a nonnegative supermartingale
$Z_n=\int M_n(\theta)\,P_0(d\theta)$, so
\[
 \Pr\{\sup_{n\le N}Z_n\ge1/\alpha\}\le\alpha.
\]

We establish a deterministic lower bound on $Z_n$ at any realized $n$ with $S_n\ne0$.
Let $q=\|S_n\|_{V_n^{-1}}$, $a=\sqrt{K/v}$, $r=\sqrt{p/v}$, and
$\theta_0=aV_n^{-1}S_n/q$.
Use as a comparison distribution $Q_n$ the uniform law on
$\theta_0+V_n^{-1/2}\mathbb B_2^p(r)$.
Every point of its support has $V_n$-norm at most $a+r\le2\sqrt{K/v}$.
Because $V_n\succeq V_{i-1}$, \eqref{r9:eq:local-range} gives, for all $i\le n$,
\[
 |\theta^\top x_i|R_i
 \le\|\theta\|_{V_{i-1}}R_i\|x_i\|_{V_{i-1}^{-1}}
 \le1.
\]
Thus the entire support of $Q_n$ survives.
The comparison of integrals, or Jensen's inequality applied after changing density to $Q_n$, yields
\begin{equation}\label{r9:eq:mixture-lower}
 \log Z_n\ge
 \mathbb E_{Q_n}\{\theta^\top S_n-v\theta^\top(V_n-\lambda I)\theta\}
 -\operatorname{KL}(Q_n\|P_0).
\end{equation}
This is a pointwise variational inequality, even though $Q_n$ was selected from the realized data.

Write $\gamma_n=\tfrac12\log\det(\lambda^{-1}V_n)$.
The cube of side $2/\sqrt p$ is contained in the unit Euclidean ball, and hence
$\operatorname{vol}(\mathbb B_2^p(1))\ge(2/\sqrt p)^p$.
A direct density computation gives
\[
 \operatorname{KL}(Q_n\|P_0)
 \le\gamma_n+\frac p2\log(\pi/2)
       +\frac v2\mathbb E_{Q_n}\|\theta\|_{V_n}^2
 \le\gamma_n+p+\frac{K+p}{2}.
\]
We used $\lambda I\preceq V_n$, symmetry about $\theta_0$, and
$\mathbb E_{Q_n}\|\theta\|_{V_n}^2\le a^2+r^2=(K+p)/v$.
The first term on the right side of \eqref{r9:eq:mixture-lower} is at least $aq-K-p$.
It follows that
\[
 \log Z_n\ge aq-\frac32K-\frac52p-\gamma_n\ge aq-5K.
\]
The last inequality follows from $p\le K$ and
$\gamma_n\le\tfrac p2\log(1+NX^2/(p\lambda))\le K$, by the trace--determinant inequality.
If $q>8\sqrt{vK}$, then $\log Z_n>3K>\log(1/\alpha)$.
The preceding maximal inequality therefore proves \eqref{r9:eq:score}, including all sample prefixes.
The case $S_n=0$ is automatic.
The finite-family statement follows by a union bound over the predetermined indices, using the same maximal argument for each index.
\end{proof}

\subsection{Regressions, frozen weights and uniform confidence}\label{dep:three-mode-control}

We recall the regressions, value bounds, and observation weights from \Cref{sec:algorithm-confidence,sec:optimistic-planning}, then establish uniform confidence for the unweighted regressions.

\providecommand{\Phat}{\widehat P}
\providecommand{\Pcoarse}{\widehat P^0}
\providecommand{\eps}{\epsilon}
\providecommand{\clip}[2]{\operatorname{Trunc}_{[0,#2]}(#1)}
For this module shift only the observed leader reward to $\bar Y=(Y+1)/2\in[0,1]$, and denote its conditional mean by $\bar u_h(v)$.
The follower reward, its actual response and its rationality are not rescaled.
Use \Cref{d018:lem:normalization} on the span of the features, yielding rows $\psi_h$ of norm at most one.
The constant function has a linear representation in the original features because $P_h\mathbf1=1$.
For every $f\in[0,H]^S$, probability-kernel validity gives $P_h\mathbf1=1$, $0\le P_hf\le H$, and $0\le P_h(f^2)\le H^2$.
Consequently the shifted mean reward, $P_hf$, and $P_h(f^2)$ have coefficient norms at most $\sqrt d$, $H\sqrt d$, and $H^2\sqrt d$, respectively, in these coordinates.
These are simultaneous deterministic consequences for all bounded targets, including targets selected later from the data.
As in the main algorithm, $\bar W_h$ denotes a shifted-reward state value in $[0,H-h+1]$ and $\bar U$ denotes a shifted action value; original regret is twice shifted-reward regret, or $2H$ times the normalized regret.
At each step with $k_h>0$, use the observed state, announced commitment, and follower action from each completed episode in \eqref{eq:response-likelihood}--\eqref{d018:eq:confidence} to form the response confidence set.
Recall $\Pi_{\rm sp}=\{\pi\in\Delta(\cA):|\supp \pi|\le\min\{A,B\}\}$ from \Cref{thm:sparse-optimum}.
All joint optimizers and pre-episode policy arrays use fixed measurable tie-breaking.
The initial upper value is $H-h+1$ and the initial lower value is zero in these shifted units.
In this module $\mathsf a_E$ is a variance multiplier, not the action count $A$, and $D$ is the grid budget.

\subsubsection{Regressions and value bounds}
Let $\psi_{i,h}=\psi_h(S_{i,h},\prA_{i,h},\prB_{i,h})$.
Use the matrices and regression operators in \eqref{d019:eq:regressions}--\eqref{d019:eq:coarse-reg}, with all stored weights unchanged, and the parameters, uncertainty norms, and bonus in \eqref{eq:environment-tuning}.
All regressions use the actual selected target function, not its proof-only grid representative.
The multiplier $\mathsf a_E$ controls the contribution of value uncertainty to the observation weights.
Set $\bar W_{t,H+1}^{\pm}=0$ and compute the arrays in \eqref{eq:action-value-arrays} backward, using these regressions and bonuses and the already computed current continuations $\bar W_{t,h+1}^{\pm}$.

For the current response confidence set $\cC_{t,h}$, current optimistic and pessimistic action-value arrays $\bar U_{t,h}^{\pm}$, and fixed $(s,\pi)$, define
\begin{align*}
 F_{t,h}^+(s,\pi)&=\max_{\beta\in\cC_{t,h}}\sum_{\prA\in\cA,\,\prB\in\cB}\pi_{\prA}\nu_{h,\beta}(\prB\mid s,\pi)\bar U_{t,h}^+(s,\prA,\prB),\\
 F_{t,h}^-(s,\pi)&=\min_{\beta\in\cC_{t,h}}\sum_{\prA\in\cA,\,\prB\in\cB}\pi_{\prA}\nu_{h,\beta}(\prB\mid s,\pi)\bar U_{t,h}^-(s,\prA,\prB).
\end{align*}
Let
\begin{equation}
 M_{t,h}^{\pm}(s)=\max_{\pi\in\Pi_{\rm sp}}F_{t,h}^{\pm}(s,\pi).
 \label{d019:eq:Mpm}
\end{equation}
The executed commitment is a current optimistic maximizer,
\begin{equation*}
 \pi_h^t(\cdot\mid s)\in\argmax_{\pi\in\Pi_{\rm sp}}F_{t,h}^{+}(s,\pi).
\end{equation*}
To retain the strongest bounds obtained so far, define the monotone upper and lower value bounds by
\begin{equation}
 \bar W_{t,h}^{+}(s)=\min_{k\in\{0,\ldots,t\}}M_{k,h}^{+}(s),
 \qquad
 \bar W_{t,h}^{-}(s)=\max_{k\in\{0,\ldots,t\}}M_{k,h}^{-}(s).
 \label{d019:eq:scalar-envelope}
\end{equation}
The initial upper value bound is the remaining horizon length and the initial lower value bound is zero.

\subsubsection{Weight formation and observation order}
Use the continuation gap $D_{t,h+1}$ defined in \Cref{sec:optimistic-planning} and the weight functions in \eqref{d019:eq:weights}.
The functions in \eqref{d019:eq:weights} can all be formed before the episode.
At a visited row, the learner evaluates and stores $\sigma_{t,h}^2(S_{t,h},\prA_{t,h},\prB_{t,h})$ after the actions are known but before observing the leader reward or next state.
Only the weight at the visited row is stored, together with the state, both actions, the local commitment, and the observed reward and successor state.

\subsubsection{Uniform confidence for unweighted regressions}
\label{d019:sec:environment}
The continuation values used by the planner depend on past observations.
Uniform bounds over $[0,H]^{\cS}$ allow us to evaluate the regressions at these data-dependent values without a separate cover of response-model paths.
The resulting dependence on the state-space size is absorbed into the weight budget $\mathsf a_E$ and contributes only to the additive regret term.
The optimal-value decomposition and gap-sensitive future-variance principle are related to the weighted gap-confidence analysis of \citet{he2023}; here they are combined with the response confidence sets and current commitment planner.

The proof of \Cref{thm:valid-rectangle} handles the weighted transition regression using \Cref{r9:lem:score}.
The following lemma controls the reward and unweighted transition regressions and verifies the variance bound required by the weight construction.
\begin{lemma}[Unweighted finite-state uniform event]
\label{d019:lem:coarse}
With probability at least $1-\delta/4$, all steps, prefixes, and state and action triples satisfy
\begin{align}
 |\widehat u_{t,h}(v)-\bar u_h(v)|&\le\beta_Rv_{t,h}(v),\nonumber
\\
 |\Pcoarse_{t,h}f(v)-P_hf(v)|&\le c_cH\{\sqrt D\,v_{t,h}(v)+\eps\},\nonumber
\\
 |\Pcoarse_{t,h}(f^2)(v)-P_h(f^2)(v)|&\le c_cH^2\{\sqrt D\,v_{t,h}(v)+\eps\}
 \label{d019:eq:coarse-event}
\end{align}
for every $f\in[0,H]^{\cS}$.
For a sufficiently large $c_v$ in \eqref{d019:eq:weights}, this implies
\begin{equation}
 \Var_{P_h}(\bar W_{t,h+1}^+)(v)\le\widehat v_{t,h}(v)
 \le\Var_{P_h}(\bar W_{t,h+1}^+)(v)
     +C H^2\{\sqrt D\,v_{t,h}(v)+\eps\}.
 \label{d019:eq:variance-upper}
\end{equation}
\end{lemma}
\begin{proof}[Proof of \Cref{d019:lem:coarse}]
Fix a step $h$ and write $\psi_i=\psi_{i,h}$ and $\Lambda_t=\Lambda_{t,h}$.
For a fixed bounded target, its centered next-state noise is a bounded martingale difference conditional on the pre-outcome history $\mathcal F^a_{i,h}$.
The usual Gaussian-mixture argument is included to fix the uniformity being used.
If $\mathbb E[\varepsilon_i\mid\mathcal F^a_{i,h}]=0$ and $|\varepsilon_i|\le1$,
then for fixed $w$ the process
$\exp\{w^\top\sum_{i<t}\psi_i\varepsilon_i-\frac12\sum_{i<t}(w^\top\psi_i)^2\}$
is a nonnegative supermartingale by Hoeffding's lemma.
For any $\delta'\in(0,1)$, integrating over $w\sim N(0,I)$ and applying Ville's inequality yields
\begin{equation*}
 \norm{\sum_{i<t}\psi_i\varepsilon_i}_{\Lambda_t^{-1}}^2
 \le \log\det\Lambda_t+2\log(1/\delta')
\end{equation*}
simultaneously in $t$, on an event of probability at least $1-\delta'$.
The ridge biases are bounded by $\sqrt d$, $H\sqrt d$, and $H^2\sqrt d$ for the reward, target, and squared-target means, using \Cref{d018:lem:normalization}.

Before observing data, choose a coordinate grid of mesh $H\eps$ in the full box $[0,H]^{\cS}$, including both endpoints.
Its log cardinality is at most $S\log(2+\eps^{-1})\le C(S+1)L$ by \eqref{eq:main-log} and \eqref{eq:environment-tuning}.
Apply the preceding score inequality to each grid target and its square, with noise bounds $H$ and $H^2$, and union over the grid, steps, and the two target types.
For a target within $H\eps$ of a grid point, the difference of centered score vectors has self-normalized norm at most $2H\eps\sqrt T$; for squares the bound is at most $4H^2\eps\sqrt T$.
These terms and the ridge biases are absorbed by the radii in \eqref{d019:eq:coarse-event}.
The reward event is obtained separately without a state-box union, retaining no polynomial cardinality factor in $\beta_R$.
For the variance, truncation does not increase the first- or second-moment estimation error, and $|x^2-y^2|\le2H|x-y|$ for $x,y\in[0,H]$.
Adding a sufficient numerical multiple of the common coarse error and truncating to $[0,H^2]$ proves \eqref{d019:eq:variance-upper}.
\end{proof}

\subsection{The current planner and its historical value bounds}
For a local commitment policy $\pi$ and a function $f:\cS\to\R$, define the induced transition operator and shifted-reward Bellman operator by
\[
 \begin{aligned}
 (P_{h,\pi}f)(s)
 &\defeq\sum_{a\in\cA}\sum_{b\in\cB}\pi_a\nu_h(b\mid s,\pi)(P_hf)(s,a,b),\\
 (\mathcal T_{h,\pi}f)(s)
 &\defeq\sum_{a\in\cA}\sum_{b\in\cB}\pi_a\nu_h(b\mid s,\pi)
        \bigl[\bar u_h(s,a,b)+(P_hf)(s,a,b)\bigr].
 \end{aligned}
\]
These operators use the true response and environment; they enter the analysis of the confidence-based planner.

\begin{lemma}[Optimistic planning with monotone value bounds]
\label{d019:lem:planner}
On the simultaneous environment and response confidence event constructed in this appendix, the planner in \eqref{d019:eq:Mpm}--\eqref{d019:eq:scalar-envelope} satisfies all of the following properties.
The statewise upper values are nonincreasing in $t$, the lower values are nondecreasing in $t$, and
\begin{equation*}
 \bar W_{t,h}^{-}(s)\le \bar W_h^*(s)\le \bar W_{t,h}^{+}(s).
\end{equation*}
The upper envelope is a Bellman supersolution,
\begin{equation}
 \bar W_{t,h}^{+}(s)\ge \max_{\pi\in\Delta(\cA)}\mathcal T_{h,\pi}\bar W_{t,h+1}^{+}(s).
 \label{d019:eq:supersolution}
\end{equation}
For the commitment selected by the planner at state $s$,
\begin{equation}
 \bar W_{t,h}^{+}(s)\le F_{t,h}^{+}(s,\pi_h^t(\cdot\mid s)),
 \qquad
 \bar W_{t,h}^{-}(s)\ge F_{t,h}^{-}(s,\pi_h^t(\cdot\mid s)).
 \label{eq:selected-commitment-bounds}
\end{equation}
For every old episode $i<t$, the current continuation error is bounded by the old observable width,
\begin{equation}
 0\le \bar W_{t,h+1}^{+}-\bar W_{h+1}^{*}\le \bar W_{i,h+1}^{+}-\bar W_{i,h+1}^{-},
 \qquad
 0\le \bar W_{h+1}^{*}-\bar W_{t,h+1}^{-}\le \bar W_{i,h+1}^{+}-\bar W_{i,h+1}^{-}.
 \label{d019:eq:old-width}
\end{equation}
\end{lemma}

\begin{proof}[Proof of \Cref{d019:lem:planner}]
Monotonicity follows immediately from taking the pointwise minimum and maximum over past value bounds.
Assume by backward induction that the state sandwich holds at step $h+1$.
Truth inclusion and the environment confidence inequalities give, for $1\le k\le t$ and every $\pi\in\Pi_{\rm sp}$,
\begin{equation*}
 F_{k,h}^{+}(s,\pi)\ge\mathcal T_{h,\pi}\bar W_{k,h+1}^{+}(s),
 \qquad
 F_{k,h}^{-}(s,\pi)\le\mathcal T_{h,\pi}\bar W_{k,h+1}^{-}(s).
\end{equation*}
For these $k$, upper monotonicity gives $\bar W_{k,h+1}^{+}\ge \bar W_{t,h+1}^{+}$.
Applying \Cref{thm:sparse-optimum} to the true-response Bellman objective therefore yields
\begin{equation*}
 M_{k,h}^{+}(s)\ge\max_{\pi\in\Delta(\cA)}\mathcal T_{h,\pi}\bar W_{t,h+1}^{+}(s)\ge \bar W_h^*(s).
\end{equation*}
For $k=0$, the first inequality follows from $M_{0,h}^{+}=H-h+1$, $\bar u_h\le1$, and $\bar W_{t,h+1}^{+}\le H-h$.
Taking the historical minimum proves the upper sandwich and \eqref{d019:eq:supersolution}.
For $1\le k\le t$, $M_{k,h}^{-}\le \bar W_h^*$ by the lower induction hypothesis and Bellman optimality.
For $k=0$, $M_{0,h}^{-}=0\le\bar W_h^*$.
Taking the historical maximum proves the lower sandwich.
The first inequality in \eqref{eq:selected-commitment-bounds} follows because the executed commitment attains $M_{t,h}^{+}$ and the historical upper envelope is at most this current maximum.
For the second inequality, $M_{t,h}^{-}$ maximizes over $\Pi_{\rm sp}$, which contains the executed commitment, and the historical lower envelope is at least $M_{t,h}^{-}$.
Temporal monotonicity and the sandwich give \eqref{d019:eq:old-width}.
All arrays and the complete policy are functions of completed earlier episodes and are fixed before the episode starts.
\end{proof}
The stopped-grid confidence argument for data-dependent targets uses \eqref{d019:eq:old-width}, the quadratic-variation bound uses \eqref{d019:eq:supersolution}, and the Bellman-gap recursion uses \eqref{eq:selected-commitment-bounds}.
The stepwise response errors are controlled by \Cref{r5:lem:any-candidate}.

\subsection{A Bellman-gap recursion}

\paragraph{Errors are evaluated using the current value bounds}
At a fixed state $s$ and local commitment policy $\pi$, write $p_h\defeq\nu_h(\cdot\mid s,\pi)$ and evaluate candidate responses at the same $(s,\pi)$.
For a state-action triple $v=(s,a,b)$ in episode $t$, put
\begin{align}
 T_{t,h}^\pm(v)&=\bar u_h(v)+P_h\bar W_{t,h+1}^\pm(v),\nonumber
\\
 e_{t,h}^{\rm prim}(v)&=
  H^{-1}\left(|\bar U_{t,h}^+(v)-T_{t,h}^+(v)|+
             |\bar U_{t,h}^-(v)-T_{t,h}^-(v)|\right),\nonumber
\\
 e_{t,h}(s,\pi)&=\E_{\prA\sim \pi,\prB\sim p_h}e_{t,h}^{\rm prim}(s,\prA,\prB),\qquad
 g_{t,h}^\pm(\prB;s,\pi)=H^{-1}\sum_{\prA\in\cA}\pi_{\prA}\bar U_{t,h}^\pm(s,\prA,\prB),\nonumber
\\
 p_{t,h}^{\rm err}(s,\pi)&= \left|\E_{\nu_{h,\beta_{t,h}^{+}}}g_{t,h}^{+}
             -\E_{p_h}g_{t,h}^{+}\right|
    + \left|\E_{\nu_{h,\beta_{t,h}^{-}}}g_{t,h}^{-}
             -\E_{p_h}g_{t,h}^{-}\right|.
 \label{d019:eq:charges}
\end{align}
Here $\beta_{t,h}^\pm$ is a maximizing or minimizing response candidate in $F_{t,h}^\pm$, the current upper or lower bound on the commitment's value at the executed query.
The normalized action-value averages in \eqref{d019:eq:charges} are fixed before the current follower label.
Along the executed trajectory, define the sums
\begin{align*}
 E_n&=\sum_{t\le n,\,h\le H}e_{t,h}(S_{t,h},\pi_{t,h}),
 &P_n^{\rm err}&=\sum_{t\le n,\,h\le H}p_{t,h}^{\rm err}(S_{t,h},\pi_{t,h}),\\
 R_n^{\rm ch}&=E_n+P_n^{\rm err},
 &G_n&= H^{-1} \sum_{t\le n,\,h\le H} \left(\bar W_{t,h}^+(S_{t,h})-\bar W_{t,h}^-(S_{t,h})\right).
\end{align*}
The notation $R_n^{\rm ch}$ is a nonnegative analytical charge, not the observed reward and not the conditional pseudo-regret.
Both the environment charge and the response charge are bounded by two at each step.

\begin{lemma}[Bellman-gap recursion and episode conversion]
\label{d019:lem:bridge}
On the confidence event, for the executed commitment $\pi=\pi_h^t(\cdot\mid s)$,
\begin{equation}
 H^{-1}\left(\bar W_{t,h}^+(s)-\bar W_{t,h}^-(s)\right)
 \le e_{t,h}(s,\pi)+p_{t,h}^{\rm err}(s,\pi)
       +P_{h,\pi}\left[H^{-1}\left(\bar W_{t,h+1}^+ - \bar W_{t,h+1}^-\right)\right](s),
 \label{d019:eq:gap-recursion}
\end{equation}
where $P_{h,\pi}$ averages the transition kernel over $\pi\otimes p_h$.
Inequality \eqref{d019:eq:gap-recursion} also holds with $\bar W_{t,j}^-$ replaced by $\bar W_j^{\boldsymbol\pi^t}$ for $j=h,h+1$.
Consequently, after allocating a constant number of conversion events, simultaneously for $n\le T$,
\begin{equation}
 G_n\le C H(R_n^{\rm ch}+HL),
 \qquad
 \Reg(n)\le C H(R_n^{\rm ch}+HL).
 \label{d019:eq:bridge}
\end{equation}
\end{lemma}
\begin{proof}[Proof of \Cref{d019:lem:bridge}]
At the selected $\pi$, $\bar W_{t,h}^+(s)\le F_{t,h}^+(s,\pi)$ and
$\bar W_{t,h}^-(s)\ge F_{t,h}^-(s,\pi)$.
Insert the true response into the difference of the two current bounds on the commitment's value, then insert the corresponding Bellman targets for each action pair.
The reward means cancel, and the remaining continuation difference is exactly
$P_{h,\pi}(\bar W_{t,h+1}^+-\bar W_{t,h+1}^-)$ with coefficient one.
This proves \eqref{d019:eq:gap-recursion}.
Using only the current upper bound on the commitment's value and the Bellman equation for the executed policy proves the other recursion.
Past value bounds are used only for the inequalities just stated and for monotonicity.

Let $X_t=\sum_{h=1}^H(e_{t,h}+p_{t,h}^{\rm err})(S_{t,h},\pi_{t,h})\in[0,4H]$.
Conditional on the pre-episode history and announced policy, telescoping the recursion and averaging the initial state under its true fixed law $\rho_0$ gives normalized episode pseudo-regret at most $\E[X_t\mid\cF_{t,0}]$.
The planner optimizes statewise and never evaluates this average, so knowledge of $\rho_0$ is not needed.
It also gives $\E[G_t^{\rm ep}\mid\cF_{t,0}]\le H\E[X_t\mid\cF_{t,0}]$, where $G_t^{\rm ep}\in[0,H]$ is the episode's contribution to $G_n$.
Apply \cref{d019:lem:conversion} at episode boundaries, first to $X_t$ and then to $G_t^{\rm ep}$.
The original-reward conversion multiplies the normalized regret by $2H$.
The resulting additive conversion terms are $O(H^2L)$, proving \eqref{d019:eq:bridge}.
\end{proof}

\subsection{Joint outcome and action-value variances}

\begin{lemma}[Joint-outcome and action-value variance budgets]
\label{d019:lem:variances}
Under the hypotheses of \Cref{thm:valid-rectangle}, with probability at least $1-O(\delta)$, simultaneously for all $n\le T$,
\begin{align}
 \sum_{t\le n,\,h\le H}\Var_{P_h}(\bar W_{t,h+1}^+)(S_{t,h},\prA_{t,h},\prB_{t,h})
   &\le C H^2(n+L),\nonumber
\\
 \sum_{t\le n,\,h\le H}P_hD_{t,h+1}(S_{t,h},\prA_{t,h},\prB_{t,h})
   &\le C H(G_n+L),\nonumber
\\
 \sum_{\substack{t\le n,\,h\le H\\\diamond\in\{+,-\}}}
 \Var_{p_h}(g_{t,h}^{\diamond})(S_{t,h},\pi_{t,h})
   &\le C(n+E_n+G_n+L).
 \label{d019:eq:variance-budgets}
\end{align}
The upper and lower transition-target variances together are at most $C H^2(n+G_n+L)$.
\end{lemma}

\begin{proof}[Proof of \Cref{d019:lem:variances}]
Within episode $t$, consider accumulated normalized shifted reward plus $\bar W_{t,h}^+(S_{t,h})/H$.
It belongs to $[0,1]$ because $\bar W_{t,h}^+\le H-h+1$.
Insert a node revealing the follower label, with value given by the true expectation of $(\bar Y_{t,h}+\bar W_{t,h+1}^+(S_{t,h+1}))/H$ over the leader action and outcome conditional on that label.
Insert another node revealing the leader action, followed by the joint reward/next-state outcome.
All these values belong to $[0,1]$ after adding the accumulated past reward.
The first conditional expectation is bounded by the current value by \eqref{d019:eq:supersolution}; the subsequent ones are equalities.
This is a bounded supermartingale, so \cref{d019:lem:qv} controls its summed conditional variances by $C(n+L)$.

Let $\mathcal F^a_{t,h}$ be the history $\sigma$-field after both current actions are revealed and before the reward and successor are observed, and put $W'=\bar W_{t,h+1}^+(S_{t,h+1})$.
At the realized row $v$,
\begin{equation*}
\begin{aligned}
 \Var_{P_h}(\bar W_{t,h+1}^+)(v)
 =\Var(W'\mid\mathcal F^a_{t,h})
 &\le2\Var(\bar Y_{t,h}+W'\mid\mathcal F^a_{t,h})+2\Var(\bar Y_{t,h}\mid\mathcal F^a_{t,h})\\
 &\le2\Var(\bar Y_{t,h}+W'\mid\mathcal F^a_{t,h})+\tfrac12.
\end{aligned}
\end{equation*}
Multiplying the normalized quadratic-variation budget by $H^2$ and summing the final $1/2$ over $nH$ rows proves the first assertion.
Apply \cref{d019:lem:conversion} at individual steps to
$D_{t,h+1}(S_{t,h+1})/H\in[0,1]$, using the filtration after the state and action pair are revealed.
Its realized sum is at most $G_n$, which proves the second assertion.
The same conversion from the pre-label query filtration controls $\sum_{t\le n,\,h\le H} P_{h,\pi}D_{t,h+1}/H$ by $C(G_n+L)$.

For the action-value averages over leader actions, put
$m^+(\prB)=H^{-1}\E_{\prA\sim \pi}[\bar u_h+P_h\bar W_{t,h+1}^+](s,\prA,\prB)$.
Its $p_h$-variance is included at the follower-label node of the supermartingale.
The difference $g^+-m^+$ is nonnegative on the confidence event and bounded at each label $b$ by $\E_{a\sim\pi}e_{t,h}^{\rm prim}(s,a,b)$, while its square is bounded by its absolute value.
Thus
$\Var_p(g^+)\le2\Var_p(m^+)+2\E_p[(g^+-m^+)^2]$ contributes at most $C(n+E_n+L)$ after summation.
Moreover,
\begin{equation*}
 0\le g^+(\prB)-g^-(\prB)
 \le\E_{\prA\sim \pi}e_{t,h}^{\rm prim}(s,\prA,\prB)
       +H^{-1}\E_{\prA\sim \pi}P_hD_{t,h+1}(s,\prA,\prB).
\end{equation*}
Both normalized action-value averages lie in $[0,1]$, so the squared difference is bounded by the difference.
The variance comparison with $g^+$, followed by the query-filtration gap conversion, proves the last line of \eqref{d019:eq:variance-budgets}.
Finally,
$\Var_P(\bar W^-)\le2\Var_P(\bar W^+)+2H P D$ gives the stated bound for both transition targets.
\end{proof}

\subsection{The complete learner on a fixed rectangle}

Keep the logarithmic factor $L$ in \eqref{eq:main-log}, the normalized feature rows $\psi_h$, and the shifted leader reward $\bar Y=(Y+1)/2$.
At a zero-dimensional response span use the known uniform response, as before.
For a fixed response rectangle $\mathbf z$, use the response parameter sets and local costs in \Cref{sec:public-costs}, and the likelihood confidence sets in \Cref{sec:algorithm-confidence}.
Use the parameters and radii in \eqref{eq:environment-tuning}.
For the analysis below, write
\[
 A_E=\mathsf a_E,\qquad D_E=D,\qquad \epsilon_E=\eps.
\]
Use the same numerical constants as in \Cref{sec:algorithm}.

Initialize $\Lambda_{1,h}=I$ and $\Sigma_{1,h}=H^{-2}I$.
Use all step-$h$ rows from completed episodes in \eqref{d019:eq:regressions}--\eqref{d019:eq:coarse-reg}, applying the stored weights only to the transition estimator $\Phat_{t,h}$.
The current action-value arrays are given by \eqref{eq:action-value-arrays}, and the optimistic commitments and monotone upper and lower value bounds are those of \eqref{d019:eq:Mpm}--\eqref{d019:eq:scalar-envelope}.
Use the uncertainty norms in \eqref{eq:environment-tuning} and the continuation gap defined in \Cref{sec:optimistic-planning}, and form $\widehat v_{t,h}$, $\widehat g_{t,h}$, and $\sigma_{t,h}^2$ by \eqref{d019:eq:weights}.
In that definition, $4A_EH\widehat g_{t,h}$ accounts for continuation uncertainty, while $4\kappa_EHu_{t,h}$ enforces the local range condition of \Cref{r9:lem:score}.
The learner stores the weight for the visited row after both actions are revealed and before the joint reward--successor observation.
There is no retrospective change of a stored weight.
Only completed episodes enter the next backward pass and complete announced policy.
Write $\mathsf A_{\mathrm{base}}(\mathbf z)$ for the learner with fixed radius vector $\mathbf z$.
RAGO (\Cref{alg:RAGO}) runs $\mathsf A_{\mathrm{base}}(\widehat{\mathbf z})$ with the radii selected before interaction in \eqref{eq:allocation}.

\begin{algorithm}[t]
\caption{Learning on a fixed response rectangle}
\label{alg:fixed-rectangle}
\KwIn{Feature maps, finite spaces, $H,T,\delta$, and a fixed response rectangle $\mathbf z$.}
Construct the determinant coordinates by \eqref{eq:determinant-normalization} and set the tuning parameters in \eqref{eq:environment-tuning}; initialize $\Lambda_{1,h}=I$ and $\Sigma_{1,h}=H^{-2}I$\;
\For{$t=1,\ldots,T$}{
 Form the likelihood sets in \eqref{d018:eq:confidence} and the reward and transition regressions from completed episodes, using frozen weights only for the weighted transition regression\;
 Run the backward planner and update the historical value envelopes as in \Cref{dep:three-mode-control}; compute \eqref{d019:eq:weights}\;
 Announce the complete policy $\boldsymbol\pi^t$ and keep it fixed throughout the episode\;
 Execute the announced policy; at each observed state and action triple store its pre-outcome weight and then its joint reward--successor observation\;
 Append these records without recomputing old weights\;
}
\end{algorithm}

\begin{theorem}[Regret on a fixed response rectangle]
\label{thm:valid-rectangle}
The algorithm constants $c_0,c_F,c_R,c_E,c_A,c_\kappa,c_v$, the response-cost constant $C$, and the constant $C_E$ in \eqref{eq:environment-allowance} can be fixed jointly, independently of all problem parameters.
For this choice, there is a numerical constant $C_{\rm b}>0$ such that the bound below holds for every legal model in \Cref{sec:model}, every $T\ge1$, and every $\delta\in(0,1)$.
Choose the radii from public inputs before sampling, with $1\le z_h\le H(T+1)$ on all positive-rank response steps, and suppose the true effective step scales satisfy $\varsigma_h\le z_h$ there.
With probability at least $1-\delta$, the execution of \Cref{alg:fixed-rectangle} then satisfies, simultaneously for $n\le T$,
\begin{equation*}
 \Reg(n)\le\min\left\{
 C_{\rm b} dH^{3/2}\sqrt n\,L^6+E_{\rm rb}(d,H,S,L)
 +C_{\rm b}\sum_{h=1}^H(H-h+1)\overline{\mathsf C}_h(z_h),\ 2Hn\right\},
\end{equation*}
where $E_{\rm rb}$ is defined in \eqref{eq:environment-allowance}.
The reward and successor may be conditionally correlated.
The conclusion also holds under the model extension following \Cref{thm:RAGO-regret}.
The response cost enters the control bound linearly.
\end{theorem}

\begin{proof}[Proof of \Cref{thm:valid-rectangle}]
We first establish simultaneous confidence for the reward and response estimates and for the transition regressions at the selected continuation targets.
We then bound the sum of stored transition-weight parameters using trajectory variances and close a scalar inequality for the combined environment and response error.
All occurrences of $C$ in this proof are numerical constants.
The response log odds have the linear contrast representation in \Cref{sec:structure}, and \eqref{eq:effective-scale} gives $\varsigma_h\le\max\{1,\eta_h\}$.
The response confidence sets and sparse-support reduction therefore apply.
Under the relaxed outcome law, the conditional mean of $\bar Y_h+f(S_{h+1})$ given the full pre-outcome history is $\bar u_h(s,a,b)+(P_hf)(s,a,b)$ for every bounded continuation $f$ measurable with respect to that history.
Backward conditioning, given the pre-episode history and announced policy, gives the same policy-value recursion, and the reward and transition scores are centered under the same filtration as in the fixed-kernel case.
The conditional variance comparisons below use these moments and bounded rewards, so they hold for each conditional joint law.

\par\noindent\textbf{Normalization, coarse events, and entropy.}\quad
The coordinate and coefficient bounds in \Cref{dep:three-mode-control} apply to this rectangle.
With $D_E=D$ and $\epsilon_E=\eps$, \Cref{d019:lem:coarse} supplies a joint reward and coarse-moment event of probability at least $1-\delta/4$, including the variance bound \eqref{d019:eq:variance-upper}.
For the weighted-score argument, fix a deterministic grid of mesh at most $H\epsilon_E$ in $[0,H]^{\mathcal S}$.
Its cardinality $m_E$ obeys
\[
 \log m_E\le S\log(2+\epsilon_E^{-1})\le C(S+1)L.
\]
The last inequality follows from \eqref{eq:main-log} and \eqref{eq:environment-tuning} using $\log L\le L$.
The algorithm regresses its selected functions and their squares; the grid is a proof device.
The reward score has no state-grid union.
The stepwise truth-containment events and uniform bounds on cumulative past Hellinger error follow
by applying the fixed-net argument of \Cref{d018:lem:likelihood} at each component radius.
Its proof uses only that step's radius and rank; allocating its confidence budget across steps gives the stated common event.
Their hypotheses depend on the predictable sequence of executed commitments and the fixed rectangle, not the environmental weight calibration.

\par\noindent\textbf{Predictably stopped weighted scores.}\quad
Stop before the first episode with an invalid pre-episode reward or coarse-moment confidence inequality, confidence inequality for the weighted transition regression, likelihood truth inclusion, or value sandwich.
All these tests use completed data and fixed true quantities, so this is a predictable analytical stop, including the coarse events needed by the conditional-variance premise.
Both covariates and noise increments are set to zero after this analytical stopping point.
Before the stop, the covariates and noise increments agree with those along the algorithm's execution.
During the backward pass at the first possibly invalid episode, use induction from the terminal continuation.
Previously valid arrays and the current already established next-step sandwich are the only induction hypotheses.

For an old row $i<t$ at a fixed step $h$, write $D_i=\bar W_{i,h+1}^+-\bar W_{i,h+1}^-$.
Linearity of the weighted regression and the two previous confidence bounds imply
\begin{equation}\label{r9:eq:gap-upper}
 P_hD_i\le\widehat g_{i,h}\le P_hD_i+4\beta_Eu_{i,h}.
\end{equation}
The truncation in \eqref{d019:eq:weights} preserves the lower inequality because $0\le P_hD_i\le H$.
It follows from \eqref{d019:eq:variance-upper}, the sandwich, and variance comparison that
\[
 \operatorname{Var}_{P_h}(\bar W_{h+1}^*)
 \le2\operatorname{Var}_{P_h}(\bar W_{i,h+1}^+)+2HP_hD_i
 \le\sigma_{i,h}^2.
\]
The last step uses $A_E\ge1$ and the two corresponding entries in the maximum defining $\sigma^2$.

Use $x_i=\psi_{i,h}/\sigma_{i,h}$ and first take
$\epsilon_i=\{\bar W_{h+1}^*(s_{i,h+1})-P_h\bar W_{h+1}^*(v_{i,h})\}/\sigma_{i,h}$.
Here $x_i$ is the normalized regression covariate.
For \Cref{r9:lem:score}, one has $X=1$, $\lambda=H^{-2}$, $v=1$, and the predictable noise bound $R_i=H/\sigma_{i,h}$.
Moreover the last entry in \eqref{d019:eq:weights} guarantees
\begin{equation*}
 R_i\|x_i\|_{\Sigma_{i,h}^{-1}}
 =\frac{H u_{i,h}}{\sigma_{i,h}^2}
 \le\frac{1}{4\kappa_E}.
\end{equation*}
For the fixed optimal target, an allocation over steps only gives
$K_*\le C(d+1)L$ in that lemma.
The constants in \eqref{eq:environment-tuning} enforce
$1/(4\kappa_E)\le1/(8\sqrt{K_*})$.
Thus all fixed-target score norms are at most $C\sqrt{(d+1)L}$.

For each deterministic grid target $f$, instead use the predictable mask
\[
 f_i(s)=\min\{f(s),D_i(s)+H\epsilon_E\},\qquad
 \epsilon_i=\{f_i(s_{i,h+1})-P_hf_i(v_{i,h})\}/\sigma_{i,h}.
\]
The masks need not be linearly represented: only their centered scores are being bounded.
Before the stop,
\[
 \frac{\operatorname{Var}_{P_h}(f_i)}{\sigma_{i,h}^2}
 \le\frac{HP_hD_i+H^2\epsilon_E}{\sigma_{i,h}^2}
 \le\frac1{2A_E}.
\]
Indeed the first term is at most $1/(4A_E)$ by \eqref{r9:eq:gap-upper}; the floor $\sigma^2\ge1$ and $H^2\epsilon_E\le1/(4A_E)$ control the second.
Use $v=1/(2A_E)$ in \Cref{r9:lem:score} and union over the predetermined grid targets and steps.
The resulting budget is
\begin{equation*}
 K_E\le C(d+S+1)L.
\end{equation*}
It is additive in dimension and grid log-cardinality, not their product.
The local-range premise is satisfied as soon as
$\kappa_E\ge2\sqrt{2A_EK_E}$, which follows from
$\kappa_E=c_\kappa\sqrt{d+1}A_E L$ and
$A_E=c_A(d+S+2)/(d+1)$ with sufficiently large numerical constants.
The score bound is then
\begin{equation}\label{r9:eq:masked-score}
 \left\|\sum_{i<t}\frac{\psi_{i,h}}{\sigma_{i,h}^2}
    \{f_i(s_{i,h+1})-P_hf_i(v_{i,h})\}\right\|_{\Sigma_{t,h}^{-1}}
 \le C\sqrt{K_E/A_E}\le C\sqrt{(d+1)L}.
\end{equation}
All calibrations can be made simultaneously: the constants introduced inside grid logarithms grow only logarithmically with $c_A,c_\kappa$, while the two local-range inequalities have polynomial slack in those constants.
Choosing the constants once, before collection, is therefore possible without a statistical or model-dependent input.

\par\noindent\textbf{Returning to the actual future target.}\quad
Temporal monotonicity gives
$0\le \bar W_{t,h+1}^+-\bar W_{h+1}^*\le D_i$ and
$0\le \bar W_{h+1}^*-\bar W_{t,h+1}^-\le D_i$ at every old row $i<t$.
For either of these functions select a representative from the fixed grid within $H\epsilon_E$.
Its mask is inactive on all states for every old row, so \eqref{r9:eq:masked-score} applies to the required centered score, with approximation error at most $2H\epsilon_E\sqrt T$ in self-normalized norm.
This bound follows from the norm at most one of the normalized design operator and $\sigma_i\ge1$.
The grid event was proved before this representative was selected.
For the complete target $\bar W_{t,h+1}^{\pm}$, the transition coefficient has norm at most $H\sqrt{d_h}$ and hence ridge bias at most $\sqrt{d_h}$.
Combining fixed-target score, moving-target score, approximation, and ridge gives
\[
 |\widehat P_{t,h}\bar W_{t,h+1}^{\pm}(v)-P_h\bar W_{t,h+1}^{\pm}(v)|
 \le\beta_Eu_{t,h}(v).
\]
Together with reward and likelihood inclusion, \Cref{d019:lem:planner} proves the current sandwich and upper supersolution.
Backward induction and then induction over episodes rule out the first failure on these allocated events.

\par\noindent\textbf{The weight sum on this same execution.}\quad
Let $E_n,P_n^{\rm err},R_n^{\rm ch},G_n$ be the normalized nonnegative charges of \eqref{d019:eq:charges} and its following definitions, and put
\[
 W_n=\sum_{t\le n,\,h\le H}\sigma_{t,h}^2,\qquad
 K_n^{\rm det}=2dH\log(1+nH^2/d)\le CdHL.
\]
The frozen designs have additive positive-semidefinite increments.
The determinant identity and Cauchy--Schwarz give
\[
 \sum_{t\le n,\,h\le H}u_{t,h}\le\sqrt{K_n^{\rm det}W_n}+HK_n^{\rm det},
 \qquad
 \sum_{t\le n,\,h\le H}v_{t,h}\le CH\sqrt{dnL}.
\]
The high-probability conversions and bounded-process proof in \Cref{d019:lem:conversion,d019:lem:variances,d019:lem:bridge} use the planner properties just proved and the calibration in \eqref{eq:environment-tuning}.
In particular they give the raw variance sum $CH^2(n+L)$, the gap-mean sum $CH(G_n+L)$, and
\begin{equation}\label{r9:eq:bridge}
 G_n\le CH(R_n^{\rm ch}+HL),\qquad
 \Reg(n)\le CH(R_n^{\rm ch}+HL).
\end{equation}

Bound the maximum in \eqref{d019:eq:weights} by the sum of its four entries.
The coarse variance error contributes $CH^3\sqrt{dD_EL}\sqrt n$; its true-variance part contributes $CH^2(n+L)$.
The gap entry contributes $CA_EH^2(G_n+L)+CA_EH\beta_E\sum_{t\le n,\,h\le H} u_{t,h}$.
The range entry contributes $C\kappa_EH\sum_{t\le n,\,h\le H} u_{t,h}$.
Young's inequality, applied to the square-root term in the preceding potential bound, yields
\begin{equation}\label{r9:eq:weight-sum}
 W_n\le C\left\{H^2(n+A_EG_n+A_EL)
     +H^3\sqrt{dD_EL}\sqrt n
     +H^2(A_E\beta_E+\kappa_E)^2K_n^{\rm det}\right\}.
\end{equation}
The floor contributes at most $nH$ and the mesh errors at most a numerical constant, both already covered here.
Because $\kappa_E\le CA_E\beta_E$, the range control incurs no extra dimension power in this display.

\par\noindent\textbf{Environmental charge and the fixed point.}\quad
On the established environment confidence event, the sum of the two action-value errors in \eqref{d019:eq:charges} before normalization is bounded by a numerical multiple of $\min\{\beta_Rv_{t,h}+\beta_Eu_{t,h},H\}$.
Apply \Cref{d019:lem:conversion} to its nonnegative normalized realized and conditional sums, and use the two potential bounds displayed above.
The reward term is at most $C d\sqrt n L^2$ after division by $H$.
The transition term is at most $C\beta_EH^{-1}\sqrt{K_n^{\rm det}W_n}+C\beta_EK_n^{\rm det}$, so
\[
 E_n\le C\left\{d\sqrt n L^2+
    \frac{\beta_E}{H}\sqrt{K_n^{\rm det}W_n}+\beta_E K_n^{\rm det}+L\right\}.
\]
Substituting \eqref{r9:eq:weight-sum} shows
\begin{equation}\label{r9:eq:environment-charge}
 E_n\le a\sqrt n+a\sqrt{A_EG_n}+B_E,\quad
 a=Cd\sqrt H L^2,\quad
 B_E=CA_E(d+1)^2(H+1)^2L^4.
\end{equation}
For the quarter-power term, use the deterministic upper bound $CdHL$ for $K_n^{\rm det}$ and set
\[
 q_0=C\beta_E\sqrt{K_n^{\rm det}H}(dD_EL)^{1/4}.
\]
Young's inequality bounds $q_0n^{1/4}$ by a numerical fraction of $a\sqrt n$ plus $Cq_0^2/a$.
The latter is at most
\[
 C(d+1)^2(H+1)^{3/2}
       \sqrt{1+(S+1)/(d+1)}\,L^2\le B_E.
\]
The range term contributes at most
$C\beta_E(A_E\beta_E+\kappa_E)K_n^{\rm det}\le B_E$.

On the stepwise likelihood event, every current candidate satisfies \eqref{d018:eq:allfit}, and $\varsigma_h\le z_h$ gives $p_{t,h}(b)\ge e^{-2z_h}/B$ at every active step.
The two tests $g_{t,h}^{\pm}$ in \eqref{d019:eq:charges} take values in $[0,\ell_h/H]$, where $\ell_h=H-h+1$.
At each active step, apply \Cref{r5:lem:any-candidate} at radius $z_h$ and projected count $\mathsf N_h(z_h)$ along the executed sparse commitments to each test divided by $\ell_h/H$, then multiply back.
The leading term uses the variance of the original test, and each additive cost is multiplied by $\ell_h/H$.
At zero response rank the response is known and the error vanishes.
Cauchy--Schwarz across steps and the two tests, together with \eqref{d019:eq:variance-budgets}, gives
\[
 P_n^{\rm err}\le Cd\sqrt H L^2
      \sqrt{n+E_n+G_n+L}+B_F,
 \qquad B_F=CH^{-1} \sum_{h=1}^H (H-h+1)\overline{\mathsf C}_h(z_h).
\]
Set $R=R_n^{\rm ch}=E_n+P_n^{\rm err}$ and substitute \eqref{r9:eq:bridge} into this display and \eqref{r9:eq:environment-charge}.
Since $E_n\le R$ and $A_E\ge1$, this yields
\[
 R\le Cd\sqrt{Hn}L^2+CdH\sqrt{A_E}L^2\sqrt R+CB_E+B_F.
\]
The terms from $HL$ in \eqref{r9:eq:bridge} are also bounded by $CB_E$.
One application of Young's inequality absorbs half of $R$ and adds $CA_Ed^2H^2L^4$, which is already covered by $B_E$.
Consequently $R\le Cd\sqrt{Hn}L^2+CB_E+CB_F$.
By \eqref{r9:eq:bridge} and \eqref{eq:environment-tuning}, the bound in the original reward units is
\[
 \Reg(n)\le CdH^{3/2}\sqrt n L^6+
 C(d+1)(d+S+2)(H+1)^3L^6
 +C\sum_{h=1}^H(H-h+1)\overline{\mathsf C}_h(z_h).
\]
The deterministic cap holds simultaneously.
Allocate $\delta/4$ to the joint reward and coarse-moment event from \Cref{d019:lem:coarse}, and $\delta/8$ to each of the six remaining event families: likelihood, fixed-target scores, masked scores, quadratic variation, and the two collections of nonnegative conversions.
Their step and prefix unions are included in $L$ or the displayed $K$ budgets.
This proves the claimed probability and all-prefix statement for the specified program.
\end{proof}

\subsection{Stepwise response costs on the same execution}

\begin{lemma}[Local response costs on one fixed rectangle]\label{lem:local-rectangle}
For any radius vector $\mathbf z\in[1,H(T+1)]^{\mathcal J}$ chosen from public inputs before sampling, suppose $\varsigma_h\le z_h$ on the active steps.
Set $z_h=1$ at zero-rank steps.
Under the model conditions of \Cref{thm:valid-rectangle}, with probability at least $1-\delta$, the base learner simultaneously satisfies
\[
 \Reg(n)\le2H\min\Bigg\{a_0\sqrt n+e_{\mathrm{env}}+\sum_{h\in\mathcal J}c_h(z_h),n\Bigg\},
 \qquad n\le T.
\]
\end{lemma}

\begin{proof}[Proof of \Cref{lem:local-rectangle}]
Apply \Cref{thm:valid-rectangle} to the base learner on the fixed rectangle $\mathbf z$.
The response costs vanish at zero-rank steps.
Dividing the bound by $2H$ then gives, on the same event of probability at least $1-\delta$ and simultaneously for all $n\le T$,
\[
 \frac{\Reg(n)}{2H}\le\min\left\{
 \frac{C_{\rm b}}{2} d\sqrt{Hn}\,L^6+e_{\mathrm{env}}
 +\frac{C_{\rm b}}{2}\sum_{h\in\mathcal J}\frac{\ell_h}{H}\overline{\mathsf C}_h(z_h),\ n\right\}.
\]
By \eqref{eq:public-budget}, choosing $C_a,C_c\ge\max\{1,C_{\rm b}/2\}$ gives the asserted bound.
\end{proof}

\subsection{Scale allocation and the main theorem}\label{app:RAGO-regret-proof}

\begin{proof}[Proof of \Cref{thm:RAGO-regret}]
Fix the true model and public inputs, and consider only the one rectangle selected by \eqref{eq:allocation}.
If $\mathcal J$ is empty, \Cref{lem:local-rectangle} applies to the known-response base and the conclusions follow with $D_\omega=0$.
Assume henceforth $\mathcal J\ne\varnothing$.
Both entries in the minimum defining $D_\omega$ dominate $c_\Sigma(1)$.
For uniform weights, monotonicity gives $\sum_{h\in\mathcal J} c_h(\varsigma_h)\le c_\Sigma(\varsigma_*)$, while the weighted maximum dominates $\sum_{h\in\mathcal J} c_h(\varsigma_h)$ for any weights summing to one.
For uniform weights the latter maximum is at most $m\sum_{h\in\mathcal J} c_h(\varsigma_h)$, proving \eqref{eq:cost-comparison}.

First suppose $w_T<T$ and \eqref{eq:stepwise-budget} holds, as it does whenever $D_\omega\le w_T$.
Both costs at each active step dominate $c_h(\varsigma_h)\ge\varsigma_h/H$, so $\varsigma_h\le Hw_T<HT$.
Thus all these scales lie in the allowed radius interval.
If $c_\Sigma(\varsigma_h)\le w_T$ at some active step, then $c_\Sigma(1)\le w_T$. Otherwise $c_h(\varsigma_h)\le\omega_hw_T$ at every active step, and summing gives the same conclusion.
Thus $z_0$ exists, and at each active step \eqref{eq:allocation} gives $z_0\ge\varsigma_h$ or $z_h^\omega\ge\varsigma_h$.
In either case $\widehat z_h\ge \varsigma_h$ at every active step.

The cost of this rectangle is at most $2w_T$.
Let $J_+=\{h\in\mathcal J:z_h^\omega>z_0\}$.
For $h\in J_+$, the defining set of $z_h^\omega$ is nonempty since $z_h^\omega>z_0\ge1$. Hence $c_h(z_h^\omega)\le\omega_hw_T$ and
\[
 \sum_{h\in\mathcal J}c_h(\widehat z_h)
 \le c_\Sigma(z_0)+\sum_{h\in J_+}c_h(z_h^\omega)
 \le w_T+\sum_{h\in J_+}\omega_hw_T\le2w_T.
\]
\Cref{lem:local-rectangle} yields normalized regret at most $a_0\sqrt T+e_{\mathrm{env}}+2w_T=3w_T$.
This proves \eqref{eq:affordable} in the nontrivial case.
If $w_T\ge T$, the deterministic cap gives the same conclusion.

For \eqref{eq:RAGO-regret-bound}, it remains to consider $D_\omega>w_T$.
Since $w_T=a_0\sqrt T+e_{\mathrm{env}}$, we have $(D_\omega-e_{\mathrm{env}})_+^2/a_0^2>T$.
Thus the right side of \eqref{eq:RAGO-regret-bound} equals $2HT$, and the bound is deterministic.
These cases also cover $c_\Sigma(1)>w_T$ and true scales above the search limit $Z_T$.
Only in the valid-rectangle case is a confidence event invoked, and that event has failure probability at most $\delta$.
The constants and the program do not depend on the model-specific case used in this proof.

Finally, use \eqref{eq:P-fixed-B} and $\varsigma_h\le\max\{1,\eta_h\}$ in \eqref{eq:profile-cost}.
For each fixed $B$, the resulting cost, its square, and the environment allowance are polynomial in the displayed structural parameters and $\eta_{\max}$, with only logarithmic dependence on $T/\delta$.
The leading term is $6Ha_0\sqrt T=6C_adH^{3/2}\sqrt T L^6$.
No inverse minimum response probability is used to obtain this projected envelope.
\end{proof}

\subsection{The heterogeneous-rectangle example}\label{mat:heterogeneous-certificate}

Use $H=S=A=2$, $B=3$ and orthogonal coordinates $e_c,e_1,e_2,e_3,e_4$, with
\[
\begin{aligned}
 \phi_1(s,a,b)&=e_c+\mathbf1\{a=0,b=1\}e_1+\mathbf1\{a=0,b=2\}e_2\\
 &\qquad \, +\mathbf1\{a=1,b=1\}e_3+\mathbf1\{a=1,b=2\}e_4,\\
 \phi_2(s,a,b)&=e_c+(b-1)e_1+\mathbf1\{s=g\}e_2.
\end{aligned}
\]
The feature matrices at the two steps have ranks five and three, and the response ranks are four and one.
The constant row coordinate admits legal kernels; the whole class of admissible models is retained.
At $\boldsymbol\eta=(1,R)$, $T=\lceil R^3\rceil$, $\delta=(T+1)^{-3}$ and equal allocation weights, the stepwise costs satisfy
\[
 c_1(1)\le CL^2,\qquad c_2(R)\le CRL^2,\qquad
 D_{(1/2,1/2)}(1,R)\le CRL^2.
\]
Indeed, the first step's full-support projected rank is four and the second step's rank is one.
Thus $\mathsf N_1(z)$ and $\mathsf N_2(z)$ are polynomials in $z$ of degrees four and one, respectively.
The rectangular affordable case of \Cref{thm:RAGO-regret} therefore yields $C\sqrt T L^6+CL^6$ uniformly over this complete class for large $R$.
In contrast, the common-radius cost $c_\Sigma(R)$ is at least $cR^4L^2$.
Its squared-allowance evaluation exceeds $T$ because $(c_\Sigma(R)-e_{\mathrm{env}})_+^2/a_0^2\ge cR^8/L^8>T$.
The common-radius regret bound therefore equals the deterministic cap $2HT$ on this sequence.

For clarity, the ranks and cost comparison can be checked directly.
At step one, each singleton leader support spans two distinct contrast directions, and the two-action support spans all four.
Both states have the same contrasts.
At step two, the state-dependent $e_2$ coordinate cancels in every follower contrast, leaving one contrast direction on each of the three nonempty supports.
Consequently the projected counts in \eqref{eq:local-fees} are
\[
 \mathsf N_1(z)=1+4(1+Cz)^2+2(1+Cz)^4,
 \qquad \mathsf N_2(z)=1+6(1+Cz).
\]
The constant feature coordinate and the four separate step-one indicators give rank five.
At step two, the constant coordinate, the follower contrast and the state indicator are independent, giving a feature matrix of rank three.
For these fixed ranks, $B_{0,h}=c_{\rm fit}(k_h+1)L$, so the rank and projected costs have order $L^2z^4$ at step one and $L^2z$ at step two for $z\ge1$.
The direct costs are proportional to $e^{2z}L^3$, in addition to the nonnegative stable charge.
Since $e^{2z}/z^4$ has a positive infimum on $[1,\infty)$, minimizing the three costs retains a lower bound $cz^4L^2$ for the first step.
The rank or projected branch supplies the corresponding upper bound and the linear upper bound for the second step.
This proves the displayed cost estimates uniformly over this model class, using $\varsigma_1\le1$ and $\varsigma_2\le R$ for $R\ge1$.
Taking $\theta_2=e_1$ gives a maximum follower reward difference of two and hence $\varsigma_2=R$.
With $T=\lceil R^3\rceil$, the logarithmic factor satisfies $L=O(\log R)$, $a_0\asymp L^6$ and $e_{\mathrm{env}}\asymp L^6$.
Hence $RL^2=o(\sqrt T L^6)$, while $R^8/L^8>T$ for sufficiently large $R$.
These are the comparisons underlying the stepwise and common-radius regret bounds.

\section{Regret lower bounds}\label{app:lower}

The transition-learning and follower-learning lower bounds both use informative events of probability of order $1/H$ that change the continuation value by order $H$.

\subsection{Unknown transitions in a compatible rich class}

\begin{theorem}[Compatible rich-family lower benchmark]\label{thm:rich-leading-lower}
For $d\ge3$, $H\ge2$,
and any fixed rationality parameter $\boldsymbol\eta\in(0,\infty)^H$, there is a linear family $\mathfrak M_{\rm rich}$, fixed independently of $T$, with public norm bounds $(C_\phi,C_F,C_L,C_\mu)=(1,1,1,3)$, a deterministic initial state, two states, actual rank $d$, $A=2^{d-2}$ leader actions, and two follower actions.
For every $T\ge C(d-2)^2H$, this family satisfies
\[
 \inf_{\mathsf A\in\mathfrak A_{\mathrm{rev}}}\sup_{M\in\mathfrak M_{\rm rich}}\E_M\Reg_{\mathsf A}(T)\ge c dH^{3/2}\sqrt T.
\]
Follower rewards are zero, and the lower bound still holds when $\boldsymbol\eta$, the initial distribution, and the leader reward are revealed.

An all-budget extension retains the same norm bounds and the same mixed-policy comparator.
For every $m\ge1$, $d\ge m+2$, $S\ge2$, $A\ge2^m$, $B\ge1$, $H\ge4$, and prescribed initial distribution $\rho_0$, there is a family $\mathfrak M_{\rm sign}$ fixed independently of $T$ such that, for every $T\ge1$,
\[
 \inf_{\mathsf A\in\mathfrak A_{\mathrm{rev}}}\sup_{\mathsf M\in\mathfrak M_{\rm sign}}\E_{\mathsf M}\Reg_{\mathsf A}(T)
 \ge c\min\{HT,mH^{3/2}\sqrt T\}.
\]
Its maximum stepwise feature rank is $m+2$.
The extension holds for any fixed rationality parameter; the follower reward is zero, and revealing that parameter, the initial distribution, the follower coefficient, and the deterministic leader reward leaves the bounds valid.
It also has a constant-probability form: for every learner there is an instance with $\Reg(T)$ at least $c$ times the displayed rate with probability at least a numerical $c'>0$.
The constants are independent of all displayed parameters.
\end{theorem}

\subsubsection{A fixed-initial-state linear family}
\label{dep:environment-lower}
Fix $m\ge1$, $d\ge m+2$, $A\ge2^m$, $S\ge2$, $B\ge2$,
and $H\ge2$.
The construction has an active state $z$, which is the deterministic initial state, and an absorbing good state $g$.
Use a block $\R\oplus\R^m\oplus\R$, with unit vectors $e_c$ and $e_g$ in its first and last coordinates.
Identify $2^m$ leader actions with $v\in\{-1,1\}^m$ and use the same features at every step and for every follower action:
\[
 \phi_h(z,v,b)=(1/\sqrt2,v/\sqrt{2m},0),
 \qquad \phi_h(g,v,b)=e_g,
 \qquad \theta_h=0,
 \qquad \xi_h=e_g.
\]
The features have norm one and actual rank $m+2$.
The observed leader reward is deterministically zero at $z$ and one at $g$, while the follower is uniform for every finite $\eta$.
Thus the feature and reward-parameter envelopes can all be taken to be one.

Put $K=\lfloor H/2\rfloor$.
The family allows every collection of signs $\omega_h\in\{-1,1\}^m$, $1\le h\le K$, and every common transition amplitude $\Delta\in[0,2^{-16}/(mH)]$.
Write $\widetilde\omega_h=\omega_h$ for $h\le K$ and $\widetilde\omega_h=0$ otherwise, and set
\[
 \mu_h(g)=(\sqrt2/H,\sqrt{2m}\Delta\widetilde\omega_h,1),\qquad
 \mu_h(z)=(\sqrt2(1-1/H),-\sqrt{2m}\Delta\widetilde\omega_h,0).
\]
The probability of entering $g$ from the active state $z$ (the active-state hazard) is $H^{-1}+\Delta v^\top\widetilde\omega_h$, and $g$ is absorbing.
Since $m\Delta\le2^{-16}/H$, every hazard lies in $[(1-2^{-16})/H,(1+2^{-16})/H]$ and the rows are probability distributions.
The transition envelope is numerical:
\[
 \|\mu_h(g)\|_2+\|\mu_h(z)\|_2
 \le\sqrt{1+2/H^2+2m^2\Delta^2}
 +\sqrt{2(1-1/H)^2+2m^2\Delta^2}<3.
\]
Additional leader actions may duplicate existing rows, additional states may use the active-state row and transition into $\{z,g\}$, and unused coordinates are zero.
In particular, the feature map, initial state, norm bounds, and admissible family are fixed independently of the budget.
For the minimax comparison at budget $T$, select the legal amplitude
\[
 \Delta_T=2^{-16}\min\{(mH)^{-1},(TH)^{-1/2}\}.
\]

All active-state hazards are at most $2/H$.
Consequently, under every policy and every model in this family, each signal step $h\le K$ is reached in state $z$ with probability at least $c_0=1/4$ (for $H=2,3$, the only signal step is the initial one).
The optimal continuation gap satisfies
\[
 D_h:=W^*_{h+1}(g)-W^*_{h+1}(z)\ge c_1H,
 \qquad 1\le h\le K,
\]
with, for example, $c_1=1/16$.
Indeed, starting from $z$ at step $h+1$, this difference is the expected number of future steps spent in $z$ under an optimal policy.
There are at least $H/2$ remaining steps, and the survival probability for $j$ transitions is at least $(1-2/H)^j$.
Summing these probabilities over the first $\lfloor H/2\rfloor$ remaining steps proves the bound for $H\ge4$; for $H=2,3$, $D_1\ge1$.
At a signal step the optimal leader action is $v=\omega_h$.
Its Bellman advantage over a sampled sign action $v$ at state $z$ is
\[
 \Delta_T(m-v^\top\omega_h)D_h
 =2\Delta_TD_h\sum_{i=1}^m\mathbf1\{v_i\ne\omega_{h,i}\}.
\]
The same identity holds after averaging over any announced mixed commitment.

Fix a signal step $h$ and a coordinate $i$, and pair two models that agree in every sign except $\omega_{h,i}$.
Conditionally on any realized action at that step, their active-state transition probabilities differ by at most $2\Delta_T$.
Their follower laws and observed rewards are identical.
For Bernoulli parameters in the displayed hazard interval,
\[
 \operatorname{KL}(p,q)\le\frac{(p-q)^2}{q(1-q)}\le 16H\Delta_T^2.
\]
The chain rule for conditional KL therefore bounds the divergence between the complete adaptive transcript laws by $16TH\Delta_T^2\le16\cdot2^{-32}$.
This calculation includes all learner randomization and permits arbitrary mixed commitments: on the same past history the learner has the same policy-selection and action-sampling kernels in both models.
By Pinsker's inequality and restriction to a prefix, the total variation distance between the two laws through any current sampled leader action is at most $2^{-14}<c_0/2$.

At episode $t$, compare the sign error jointly with active-state visitation.
Let $E=\{s_h^t=z,\ v_i(a_h^t)=+1\}$, where a duplicated action inherits its original sign vector.
Writing $\PP_+$ and $\PP_-$ for the two paired laws gives
\[
 \begin{aligned}
 &\PP_+\{s_h^t=z,\ v_i(a_h^t)=-1\}
 +\PP_-\{s_h^t=z,\ v_i(a_h^t)=+1\}\\
 &\qquad=\PP_+\{s_h^t=z\}-\PP_+(E)+\PP_-(E)
 \ge c_0-\TV(\PP_+,\PP_-)
 \ge c_0/2.
 \end{aligned}
\]
This inequality accounts for the dependence between visitation and the sign error.
Average it over the other signs, and then sum over $t$, $h\le K$, and $i\le m$.
The performance-difference identity and $D_h\ge c_1H$ imply
\begin{equation}\label{eq:dep-env-lower}
 \sup_M\E_M\Reg(T)
 \ge c mH^2T\Delta_T
 \ge c\min\{HT,mH^{3/2}\sqrt T\}.
\end{equation}
All observations in this argument are ordinary trajectory observations, including the actual leader action and the complete follower label.

\begin{proof}[Proof of \Cref{thm:rich-leading-lower}]\label{proof:P22}
Take $m=d-2$, $S=2$, $A=2^m$, and $B=2$ in the preceding construction.
The feature map has actual rank $d$ at every step and is legal with norm bounds $(C_\phi,C_F,C_L,C_\mu)=(1,1,1,3)$.
If $T\ge C(d-2)^2H$, then $\Delta_T=2^{-16}(TH)^{-1/2}$ after choosing the numerical budget constant at least one.
Since $d-2\ge d/3$ for $d\ge3$,
\eqref{eq:dep-env-lower} yields $cdH^{3/2}\sqrt T$.
The feature map, deterministic initial state, and admissible family are fixed independently of $T$; the budget only selects a hidden coefficient from that family.
Because the follower reward is zero, revealing any fixed rationality parameter, the initial distribution, and the deterministic leader reward does not distinguish the paired models.
The bound therefore remains valid with that additional information.
\end{proof}

\subsubsection{Initial-law and probability extensions}
\label{dep:reset-environment-lower}
\begin{proof}[Proof of \Cref{thm:rich-leading-lower} (all-budget extension)]
Use the sign rows of \Cref{dep:environment-lower} at every step $h\ge2$ and the informative set $\mathcal I=\{2,\ldots,\lfloor H/2\rfloor\}$.
At step one replace every feature row, including the row of $g$, by $e_c/\sqrt2$, set $\xi_1=0$, and use the sole nonzero transition column $\mu_1(z)=\sqrt2 e_c$.
Thus every initial state moves to $z$ with zero reward, regardless of the prescribed $\rho_0$.
This reset uses the first of the original $H$ steps.
The original deterministic-initial-state family remains unchanged in \Cref{dep:environment-lower}; the reset step in the present extension has rank one.

The norm and probability calculations above remain valid, and the reset has transition norm $\sqrt2$.
Conditional on any pre-episode history and announced complete policy, the probability of visiting $z$ at each informative step is at least $1/16$.
Indeed each hazard is at most $(1+2^{-16})/H$, and
\[
 (1-(1+2^{-16})/H)^H\ge1/16,\qquad H\ge4,
\]
which follows from $\log(1-x)\ge-x/(1-x)$.
There are at least $H/2$ reward steps after any $h\in\mathcal I$, so the same survival estimate gives
$W_{h+1}^*(g)-W_{h+1}^*(z)\ge H/32$.
Also $|\mathcal I|\ge H/8$ for every $H\ge4$.

Choose $\Delta_T=2^{-16}\min\{(mH)^{-1},(TH)^{-1/2}\}$ from the fixed admissible family.
Flipping one sign changes a transition probability by at most $2\Delta_T$.
Its Bernoulli KL is at most $16H\Delta_T^2$, because all compared hazards lie in $[(1-2^{-16})/H,(1+2^{-16})/H]$.
The chain rule for the complete adaptive history before any episode gives KL at most $16TH\Delta_T^2$ and total variation at most $\sqrt8\,2^{-16}<1/8$.
The compared experiments include the sampled leader action and the follower label; the action-selection kernels are identical conditional on a common past, and all follower laws and deterministic reward laws coincide.

Let $\Omega$ denote the set of all sign arrays $(\omega_h)_{h\in\mathcal I}$.
For a paired sign coordinate, let $q(\mathcal H)$ be the probability of choosing its positive value in the announced array at $z$, including any current independent policy-selection random seed in $\mathcal H$.
The two conditional error functions are $1-q$ and $q$.
Their expectations under the two history laws sum to at least $1-\TV\ge7/8$.
Multiply these errors by the uniform conditional visitation bound $1/16$, average over all other signs, and sum over episodes, informative steps, and coordinates.
Each wrong coordinate has Bellman loss at least $2\Delta_T(H/32)$.
The performance-difference identity therefore yields, for a numerical $c_0>0$,
\[
 \frac1{|\Omega|}\sum_{\omega\in\Omega}\E_\omega\Reg(T)
 \ge c_0 m\Delta_T H^2T.
\]
This argument factors visitation outside the history comparison.
For every sign array at the chosen amplitude $\Delta_T$ and every announced policy sequence the same identity gives the deterministic family-specific bound
$0\le\Reg(T)\le m\Delta_T H^2T=:U_T$.
Select an instance with expected regret at least $c_0U_T$.
Then
\[
 c_0U_T\le\E\Reg(T)
 \le c_0U_T/2+U_T\PP\{\Reg(T)\ge c_0U_T/2\},
\]
which proves the stated constant-probability conclusion as well as the expectation bound.
Using identical rows for all follower actions permits every $B\ge1$; duplicating leader rows, using active rows for additional states at $h\ge2$, and padding feature coordinates preserve the trajectory feedback structure and the bounds.
The maximum stepwise rank is $m+2$.
\end{proof}

\subsection{Unknown follower behavior with a known environment}\label{app:independent}

\begin{theorem}[Follower-only lower bound with known environment]\label{fol:thm:follower-only-lower}
There are numerical constants $c,C>0$ such that the following statement holds.
Within this theorem and its construction, $r$ counts the varying sign coordinates, while the actual behavioral feature span has rank $r_{\rm beh}=r+1$.
Let $H\ge3$, let $r\ge1$,
let $d=r+3$, and suppose $T\ge Cr^2H$.
There exists a linear subclass $\mathfrak M_{\rm fol}$ with $S=2$, $A=2^r$, $B=2$, known leader rewards, known transitions, and a known common rationality parameter
\begin{equation}
 \eta^{(H)}=2\log(H-1),
 \label{fol:eq:lower-eta}
\end{equation}
for which
\begin{equation}
 \inf_{\mathsf A\in\mathfrak A_{\mathrm{rev}}}\sup_{M\in\mathfrak M_{\rm fol}}\E_M\Reg_{\mathsf A}(T)
 \ge c\,rH^{3/2}\sqrt T.
 \label{fol:eq:follower-only-lower}
\end{equation}
The norm bounds can be taken as $(C_\phi,C_F,C_L,C_\mu)=(1,1,2,4)$, and the follower rewards lie in $[0,1]$.
The initial state is deterministic, and the feature rank is $r+3$.
Since $r\le r_{\rm beh}\le2r$ for $r\ge1$,
\eqref{fol:eq:follower-only-lower} gives a lower bound of $(c/2)r_{\rm beh}H^{3/2}\sqrt T$.
\end{theorem}

The logarithmic scale in \eqref{fol:eq:lower-eta} makes an informative follower event have probability of order $1/H$ while changing order-$H$ continuation value.
The result is a follower-learning lower bound, not a price of hiding rationality: $\eta^{(H)}$ is disclosed.

\begin{proof}[Proof of \Cref{fol:thm:follower-only-lower}]
Set $n=\lfloor H/2\rfloor$ and write $s_h,z_h$ for the alive and dead states at step $h$.
These are step-indexed names for the same two states; the model is time-inhomogeneous.
The initial state is $s_1$.
Once the process reaches $z_h$, it stays dead and receives zero reward for the rest of the episode.
At an alive state the leader action space is
\[
 \cA=\{-1,+1\}^r,
\]
and the follower action space is $\cB=\{0,1\}$.
For a commitment $\pi\in\Delta(\cA)$, its mean action is $x(\pi)=\sum_{a\in\cA}\pi_a a\in[-1,1]^r$.
Within this construction, we write $x$ for this mean when the commitment is understood.
The follower rewards specified below are affine in the leader action, so the myopic response to a mixed commitment depends on this mean rather than the subsequently sampled leader action.

Let $\alpha=2^{-1/2}$ and use the coordinate order $\R^r\oplus\R\oplus\R\oplus\R$.
At an alive state define
\begin{equation*}
 \phi_h(s_h,a,1)=\left(\alpha a/\sqrt r,\alpha,0,0\right),
 \qquad
 \phi_h(s_h,a,0)=\left(0,0,\alpha,0\right),
\end{equation*}
and at a dead state define
\begin{equation*}
 \phi_h(z_h,a,b)=\left(0,0,0,\alpha\right).
\end{equation*}
Every feature has Euclidean norm at most one.
Choose the known leader-reward parameter
\[
 \xi_h=(0_r,\alpha^{-1},\alpha^{-1},0).
\]
Consequently the leader receives deterministic reward one at every alive state and zero at every dead state, independently of the two actions.
The coefficient $\xi_h$ has Euclidean norm two.

For $h<H$, define the signed-measure vectors of the known transition model by
\begin{equation*}
 \mu_h(s_{h+1})=(0_r,\alpha^{-1},0,0),
 \qquad
 \mu_h(z_{h+1})=(0_r,0,\alpha^{-1},\alpha^{-1}),
\end{equation*}
and set all other next-state measure vectors to zero.
Then $b=1$ at an alive state deterministically moves to $s_{h+1}$, whereas $b=0$ deterministically moves to $z_{h+1}$, and a dead state remains dead.
The sum of the Euclidean norms of the two nonzero measure vectors is $\sqrt2+2$, so the transition envelope is a numerical constant.
At $h=H$, use the same columns with the next-state labels interpreted as terminal bookkeeping; they remain a legal stochastic kernel.

For every $h\le n$, draw an unknown sign vector $v_h\in\{-1,+1\}^r$.
For $h>n$ there is no unknown sign and we set the perturbation below to zero.
Put
\begin{equation}
 c_H=\log(H-1),
 \qquad
 \gamma=c_0\sqrt{\frac{Hr}{T}},
 \label{fol:eq:lower-gamma}
\end{equation}
where the numerical constant $c_0>0$ will be chosen sufficiently small.
For $h\le n$ define the follower reward parameter
\begin{equation*}
 \theta_{h,v_h}
 =\left(\frac{\gamma}{\alpha\eta^{(H)}}v_h,\frac{1}{2\alpha},0,0\right),
\end{equation*}
and for $h>n$ use the same vector with the first block set to zero.
By \eqref{fol:eq:lower-eta}, $\eta^{(H)}/2=c_H$.
At an alive state the follower reward is therefore
\begin{equation}
 r_{h,v_h}(s_h,a,1)
 =\frac12+\frac{\gamma}{\eta^{(H)}\sqrt r}a^\top v_h,
 \qquad
 r_{h,v_h}(s_h,a,0)=0.
 \label{fol:eq:lower-follower-reward}
\end{equation}
At a dead state it is zero.
The condition $T\ge Cr^2H$ and a sufficiently small $c_0$ imply $\gamma\sqrt r\le1/8$.
Since $\eta^{(H)}\ge2\log2$,
\eqref{fol:eq:lower-follower-reward} then belongs to $[0,1]$.
More precisely,
$\|\theta_{h,v_h}\|_2^2=1/2+2\gamma^2r/(\eta^{(H)})^2\le1/2+1/(32(\eta^{(H)})^2)<1$.
The alive response-difference rows span the $r$ sign coordinates and one fixed difference of the two alive offset coordinates, so their rank is $r+1$.
The dead feature adds the final independent feature direction, giving feature rank $r+3$.

If the leader announces a mixed action with mean $x\in[-1,1]^r$, the follower probability of $b=1$ at step $h\le n$ is
\begin{equation}
 \nu_{h,v_h}(x)
 =\sigma\left(c_H+\frac{\gamma}{\sqrt r}x^\top v_h\right),
 \qquad
 \sigma(y)=\frac{e^y}{1+e^y}.
 \label{fol:eq:lower-logistic}
\end{equation}
For $h>n$ the same formula holds without the perturbation.
All logits in \eqref{fol:eq:lower-logistic} lie in $[c_H-1/8,c_H+1/8]$.
For every $y$ in this interval and $H\ge3$,
elementary algebra gives numerical constants $c_q,C_q>0$ such that
\begin{equation}
 \frac{c_q}{H}\le \sigma'(y)=\sigma(y)(1-\sigma(y))\le\frac{C_q}{H},
 \qquad
 \sigma(y)\ge1-\frac{2}{H}.
 \label{fol:eq:lower-logistic-derivative}
\end{equation}
For example one can take smaller $c_q$ and larger $C_q$ than the extrema obtained by substituting the two endpoints of the interval.

We next lower-bound the Bellman advantage of an incorrect mixed action.
The optimal action at an alive state $s_h$, $h\le n$, is the pure action $v_h$, because it uniquely maximizes the survival probability in \eqref{fol:eq:lower-logistic}.
Under any actions and any sign instance, the probability of remaining alive at each preceding step is at least $1-2/H$ by \eqref{fol:eq:lower-logistic-derivative}.
Hence, for every $h\le n$ and every episode policy,
\begin{equation*}
 \Pr(S_h=s_h)\ge(1-2/H)^{h-1}\ge c_s
\end{equation*}
for a numerical $c_s>0$.
The same bound under the optimal policy implies that the optimal continuation value from $s_{h+1}$ satisfies
\begin{equation*}
 W_{h+1}^*(s_{h+1})
 \ge \sum_{j=0}^{H-h-1}(1-2/H)^j
 \ge c_VH
\end{equation*}
for every $h\le n$ and a numerical $c_V>0$.
The first inequality counts the future alive rewards.

For an arbitrary local commitment policy $\pi$ at $s_h$, let $x=\sum_{a\in\cA}\pi_a a\in[-1,1]^r$ be its mixed-action mean.
The mean-value theorem and the lower derivative in \eqref{fol:eq:lower-logistic-derivative} give
\begin{equation*}
 \nu_{h,v_h}(v_h)-\nu_{h,v_h}(x)
 \ge
 \frac{c_q\gamma}{H\sqrt r}\left(r-x^\top v_h\right).
\end{equation*}
The current alive reward is the same for all actions and $b=0$ moves to a zero-valued dead state.
Therefore the optimal Bellman advantage at $s_h$ is at least
\begin{equation}
 W_h^*(s_h)-\sum_{a\in\cA}\sum_{b\in\cB}\pi_a\nu_h(b\mid s_h,\pi)U_h^*(s_h,a,b)
 \ge
 \frac{c_A\gamma}{\sqrt r}\left(r-x^\top v_h\right),
 \label{fol:eq:lower-bellman-gap}
\end{equation}
where $c_A=c_qc_V$.

It remains to show that no adaptive learner can make the mismatch term in \eqref{fol:eq:lower-bellman-gap} small simultaneously over all signs.
Fix a step $h\le n$ and a coordinate $i\in[r]$.
Consider two complete problem instances that agree everywhere except that the $i$th coordinate of $v_h$ is flipped.
Conditional on reaching $s_h$ and on any mixed action mean $x$, the two Bernoulli natural parameters differ by at most
\[
 \frac{2\gamma}{\sqrt r}.
\]
The Bernoulli logistic log-partition function has second derivative $\sigma'(y)$.
Every point on the segment between the two natural parameters lies in the interval of \eqref{fol:eq:lower-logistic-derivative}, so the one-observation KL divergence is at most
\begin{equation*}
 \frac{C_q}{2H}\left(\frac{2\gamma}{\sqrt r}\right)^2
 \le \frac{2C_q\gamma^2}{Hr}.
\end{equation*}
There is at most one step-$h$ follower observation per episode.
The adaptive KL chain rule therefore bounds the KL divergence between the two complete histories before any episode-step decision, and also between the full $T$-episode histories, by
\begin{equation}
 \frac{2C_qT\gamma^2}{Hr}=2C_qc_0^2.
 \label{fol:eq:lower-history-kl}
\end{equation}
Choose $c_0$ so small that Pinsker's inequality makes the resulting total-variation distance at most $c_s/4$.

We now place the uniform prior on all sign vectors $(v_1,\ldots,v_n)$.
Let $I_{t,h}=\ind\{S_{t,h}=s_h\}$ and let $X_{t,h,i}\in[-1,1]$ be the $i$th coordinate of the mixed-action mean selected by the learner at that alive state, with an arbitrary value assigned when the state is dead.
Pair the prior instances that differ only in $v_{h,i}$.
For a fixed choice of all other signs, write $P_+$ and $P_-$ for the two paired history laws and $\E_+$ and $\E_-$ for the corresponding expectations.
The random variable $I_{t,h}X_{t,h,i}$ is bounded by one in absolute value, so \eqref{fol:eq:lower-history-kl} and the variational definition of total variation give
\begin{equation}
 \begin{aligned}
 &\frac12\E_+\!\left[I_{t,h}(1-X_{t,h,i})\right]
 +\frac12\E_-\!\left[I_{t,h}(1+X_{t,h,i})\right]\\
 &\qquad=
 \frac12(\E_+I_{t,h}+\E_-I_{t,h})
 +\frac12\left(\E_-[I_{t,h}X_{t,h,i}]-\E_+[I_{t,h}X_{t,h,i}]\right)\\
 &\qquad\ge c_s-\TV(P_+,P_-)
 \ge \frac{3c_s}{4}.
 \end{aligned}
 \label{fol:eq:lower-assouad-coordinate}
\end{equation}
Averaging over the other signs and summing \eqref{fol:eq:lower-assouad-coordinate} over $i,h,t$ yields
\begin{equation}
 \E_{\rm prior}\left[
 \sum_{t=1}^T\sum_{h=1}^n
 I_{t,h}\left(r-X_{t,h}^\top v_h\right)
 \right]
 \ge c_Br nT
 \label{fol:eq:lower-mismatch-sum}
\end{equation}
for a numerical constant $c_B>0$.

The finite-horizon performance-difference identity expresses the regret of any executed policy as the expected sum, under that policy's state visitation law, of its optimal Bellman advantages.
Combining this identity with \eqref{fol:eq:lower-bellman-gap} and \eqref{fol:eq:lower-mismatch-sum} gives the Bayes regret lower bound
\begin{equation*}
 \E_{\rm prior}\Reg(T)
 \ge
 \frac{c_A\gamma}{\sqrt r}\,c_BrnT
 \ge c_C\gamma\sqrt r\,HT.
\end{equation*}
Substituting \eqref{fol:eq:lower-gamma} gives
\[
 \E_{\rm prior}\Reg(T)
 \ge c_D rH^{3/2}\sqrt T.
\]
Yao's minimax principle converts this Bayes lower bound into \eqref{fol:eq:follower-only-lower} for arbitrary randomized algorithms.
All environment quantities were fixed and known throughout the family, and the common rationality \eqref{fol:eq:lower-eta} was fixed and known as well.
This completes the proof.
\end{proof}

\subsection{Proof of the statistical comparison}

\begin{proof}[Proof of \Cref{cor:main-minimax}]
Apply \Cref{thm:RAGO-regret} to the same program on each model, with $\delta=(T+1)^{-3}$.
The failure event adds at most $2HT\delta$ to the expected regret.
The uniform remainder condition, or alternatively the affordable conclusion, bounds the class supremum by the displayed statistical upper envelope.
The failure contribution is absorbed by its numerical constant for $d,H,T\ge1$.
A revealed learner may ignore its additional input and execute this rationality-agnostic program, giving the middle inequality.
The first inequality follows from the rich sign subfamily in \Cref{thm:rich-leading-lower}, whose rewards and information satisfy the stated inclusion conditions.
\end{proof}

\subsection{Rationality misspecification and planning}\label{app:chen-misspec}

For a supplied rationality parameter $\widehat\eta$ and a specified follower-reward candidate class $\Theta$, let $\widehat\nu^{\pi,\theta}$ be the response predicted from $(\widehat\eta,\theta)$.
Write $\widehat J_\theta(\pi)$ for the return evaluated using that predicted response and the game's true leader reward and transition kernel.
This is an analysis quantity; the learner may estimate the environment when forming its actual planning score.
Throughout interaction, the follower responds according to the true parameters $(\eta^*,\theta^*)$, and $\Reg(T)$ is evaluated in this true game.
For an announced commitment sequence, define its \emph{nominal decision loss} by
\begin{equation}\label{eq:eta-nominal-loss}
 \mathcal I_T=\sum_{t=1}^T\iota(\pi_t),\qquad
 \iota(\pi)=\inf_{\theta\in\Theta}
  \left\{\sup_{\pi'}\widehat J_\theta(\pi')-\widehat J_\theta(\pi)\right\}.
\end{equation}
Thus $\iota(\pi)$ is small when some candidate regards $\pi$ as nearly optimal; the learner need not compute it.

\begin{proposition}[Linear regret under rationality misspecification]\label{prop:eta-misspec-frontier}
Fix a nondegenerate closed reward interval $\mathcal R\subseteq[-1,1]$.
For every $\varepsilon>0$, there exist a finite linear leader--follower Markov game with follower rewards in $\mathcal R$ and parameters $\eta^*,\widehat\eta>0$ satisfying $0<|\widehat\eta-\eta^*|\le\varepsilon$ with the following properties.
Let $\Theta$ be the full class of coefficients of linear follower rewards taking values in $\mathcal R$.
All candidate returns $\widehat J_\theta$, $\theta\in\Theta$, have the same set of optimal commitments, each with true per-episode regret $\Delta_\varepsilon>0$.
There is a threshold $\tau_\varepsilon>0$, of order $\Theta_{\mathcal R}(\varepsilon^2)$ as $\varepsilon\downarrow0$, such that, for each fixed $0\le\rho<\tau_\varepsilon$, every learner satisfying $\Pr\{\mathcal I_T\le\rho T\}\to1$ also satisfies
\[
 \Pr\{\Reg(T)\ge c_{\varepsilon,\rho}T\}\longrightarrow1
 \quad\text{for some }c_{\varepsilon,\rho}>0.
\]
This threshold is exact for the stated nominal-loss criterion: when $\rho\ge\tau_\varepsilon$, the constraint $\mathcal I_T\le\rho T$ admits a commitment sequence with zero true regret.
Moreover,
\[
 \begin{aligned}
 \mathcal I_T=o_{\mathbb P}(T)&\ \Longrightarrow\
        \Reg(T)/T\xrightarrow{\mathbb P}\Delta_\varepsilon,\\
 \Reg(T)=o_{\mathbb P}(T)&\ \Longrightarrow\
        \mathcal I_T/T\xrightarrow{\mathbb P}\tau_\varepsilon.
 \end{aligned}
\]
For every $\lambda>0$, there is also an optimal constant $\kappa_\varepsilon(\lambda)>0$ such that every realized commitment sequence satisfies
\[
 \Reg(T)+\lambda\mathcal I_T\ge\kappa_\varepsilon(\lambda)T,
 \qquad T\ge1.
\]
Here optimality is over all commitment sequences, and $\kappa_\varepsilon(\lambda)=\Theta_{\mathcal R,\lambda}(\varepsilon^2)$ as $\varepsilon\downarrow0$.
\end{proposition}

\begin{proof}[Proof of \Cref{prop:eta-misspec-frontier}]
Write $\mathcal R=[\underline r,\overline r]$ and $w=\overline r-\underline r>0$.
Fix $\varepsilon>0$, let $z\in(1,2)$ be the unique solution of $ze^z=1+e^z$, and choose $\widehat\eta=2z/w$ and $\eta^*=2z/w+\varepsilon$.
Consider a single-state, single-step game with $A=B=d=2$.
With standard basis vectors $e_1,e_2$, set
\[
\phi(a_0,b_0)=\phi(a_1,b_0)=\frac{e_1+e_2}{2},\qquad
\phi(a_0,b_1)=e_2,\quad\phi(a_1,b_1)=e_1.
\]
Let the leader reward coefficient be $\xi^*=e_1$, the true follower reward coefficient be $\theta^*=(\underline r,\overline r)^\top$, and the follower-reward candidate class be $\Theta=[\underline r,\overline r]^2$.
The features $e_1,e_2$ force each candidate coordinate to lie in $\mathcal R$, while their midpoint imposes no further restriction, so $\Theta$ is exactly the full class inducing follower rewards in $\mathcal R$.
The leader rewards lie in $[0,1]$; take deterministic reward observations and the single-state transition coefficient $(1,1)^\top$.
Write $x=\pi_{a_1}\in[0,1]$ for an independent mixed commitment.
For the contingent prescriptions of \citet{chen2023}, use $x=\pi(a_1\mid b_1)$; the prescription at $b_0$ affects neither player's reward nor the transition law because the corresponding feature vectors coincide.
Both commitment classes therefore induce the same follower responses and leader returns as $x$ varies, and have the same optimal value.
For any nominal $\theta=(\theta_1,\theta_2)\in\Theta$, put $k=\widehat\eta(\theta_2-\theta_1)\in[-2z,2z]$ and let $\sigma(v)=(1+e^{-v})^{-1}$.
The candidate response assigns probability $\sigma(-k(x-1/2))$ to $b_1$, giving the nominal leader return
\[
\widehat J_\theta(x)=F_k(x)=\frac12+\left(x-\frac12\right)\sigma\!\left(-k\left(x-\frac12\right)\right).
\]

The identity $z\sigma(z)=1$ implies the uniform nominal separation
\[
F_k(1)-F_k(x)\ge c_0(1-x)^2,\qquad c_0=\frac{1}{2(1+e^z)}>0,
\]
for all $x\in[0,1]$ and $k\in[-2z,2z]$.
To see this, write $s=x-1/2$ and $g_k(s)=s\sigma(-ks)$; for $s<0$ the claim is immediate from $g_k(s)<0$ and $g_k(1/2)\ge c_0$.
For $0\le s\le1/2$, direct differentiation gives $g_k'(s)=\sigma(-ks)\{1-ks\sigma(ks)\}$.
If $k\le0$ this derivative is at least $1/2$, whereas for $0\le k\le2z$ the identities $z\sigma(z)=1$ and $(v\sigma(v))'\ge1/2$ on $[0,z]$ give $g_k'(s)\ge z\sigma(-z)(1/2-s)$.
Integrating establishes the claimed quadratic separation.
Define the continuous nominal loss $\iota(x):=\inf_{k\in[-2z,2z]}\{F_k(1)-F_k(x)\}$, so $\mathcal I_T=\sum_{t\le T}\iota(x_t)$ and $\iota(x)=0$ only at $x=1$.

The actual follower uses $(\eta^*,\theta^*)$, whose effective contrast is $k^*=\eta^*w=2z+w\varepsilon$, so the true return is $F_{k^*}(x)$, with its unique maximizer $x^*=1/2+z/k^*<1$.
Indeed, for $s=x-1/2\ge0$, the sign of the derivative of $F_{k^*}$ is the sign of $1-k^*s\sigma(k^*s)$, which crosses zero exactly once because $v\sigma(v)$ is strictly increasing on $[0,\infty)$; for $s<0$ the return is below $1/2$.
Write $r_\varepsilon(x)=F_{k^*}(x^*)-F_{k^*}(x)$, so $\Reg(T)=\sum_{t\le T}r_\varepsilon(x_t)$ and $r_\varepsilon(x)=0$ only at $x=x^*$.
Since $F_{k^*}''(x^*)=-k^*\sigma(-z)<0$, the ratio $r_\varepsilon(x)/(x-x^*)^2$ extends continuously at $x^*$ with value $k^*\sigma(-z)/2$.
It is positive elsewhere, so compactness gives $\mu_\varepsilon>0$ such that $r_\varepsilon(x)\ge\mu_\varepsilon(x-x^*)^2$ for every $x$.
Moreover, $\inf_{0<\varepsilon\le\varepsilon_0}\mu_\varepsilon>0$ for some fixed $\varepsilon_0>0$, by continuity and the strictly curved maximizer at $\varepsilon=0$.

The function $\iota$ is Lipschitz with constant $L_0=1+2z/8$, since each $F_k$ has this Lipschitz bound.
Consequently,
\[
\left|\frac{\mathcal I_T}{T}-\iota(x^*)\right|
\le L_0\sqrt{\frac{\Reg(T)}{\mu_\varepsilon T}}.
\]
Set $\tau_\varepsilon=\iota(x^*)>0$.
Since $c_0(1-x^*)^2\le\tau_\varepsilon\le F_{2z}(1)-F_{2z}(x^*)=O((1-x^*)^2)$, we have $\tau_\varepsilon=\Theta_{\mathcal R}(\varepsilon^2)$ as $\varepsilon\downarrow0$.
Whenever $\mathcal I_T/T\le\rho<\tau_\varepsilon$, the preceding inequality implies the explicit pathwise bound
\[
\frac{\Reg(T)}{T}\ge
\frac{\mu_\varepsilon}{L_0^2}(\tau_\varepsilon-\rho)^2>0.
\]
This proves the high-probability implication in the proposition.
The threshold is exact because the constant policy $x_t=x^*$ has zero true regret and $\mathcal I_T/T=\tau_\varepsilon$.

The true return is $L_\varepsilon$-Lipschitz with $L_\varepsilon=1+k^*/8$.
Writing $\Delta_\varepsilon=F_{k^*}(x^*)-F_{k^*}(1)>0$, the nominal quadratic separation and Cauchy--Schwarz give
\[
 \left|\frac{\Reg(T)}T-\Delta_\varepsilon\right|
 \le\frac{L_\varepsilon}{\sqrt{c_0}}
       \sqrt{\frac{\mathcal I_T}T}.
\]
This proves the first convergence assertion, and the displayed bound on $|\mathcal I_T/T-\iota(x^*)|$ proves the second convergence assertion.

Finally, consider the weighted relation.
For $\lambda>0$, define
\[
\kappa_\varepsilon(\lambda):=\min_{x\in[0,1]}\{r_\varepsilon(x)+\lambda\iota(x)\}>0.
\]
Compactness and the disjoint zero sets imply positivity, and summing this one-step inequality gives the asserted pathwise bound.
Choosing at every episode a minimizing $x$ shows that the coefficient is optimal among all commitment sequences.
Writing $d_\varepsilon=1-x^*=w\varepsilon/[2(2z+w\varepsilon)]$, completion of the square yields
\[
\kappa_\varepsilon(\lambda)\ge\frac{\lambda c_0\mu_\varepsilon}{\mu_\varepsilon+\lambda c_0}d_\varepsilon^2.
\]
Choosing $x=1$ gives the matching upper bound $\kappa_\varepsilon(\lambda)\le r_\varepsilon(1)=\Theta_{\mathcal R}(\varepsilon^2)$, proving the asserted order.
\end{proof}

The intervals $\mathcal R=[0,1]$ and $\mathcal R=[-1,1]$ give the full candidate boxes $[0,1]^2$ and $[-1,1]^2$, with supplied scales $2z$ and $z$, respectively.

The same construction also covers learners that choose commitments near the common model optimum in only a positive fraction of episodes.
For $0<r<d_\varepsilon=1-x^*$, let $N_T(r)=\#\{t\le T:\iota(x_t)\le c_0r^2\}$, with $c_0$ and $\mu_\varepsilon$ as in the proof.
The nominal separation gives $x_t\ge1-r$ on these episodes, so
\[
 \Reg(T)\ge\mu_\varepsilon(d_\varepsilon-r)^2 N_T(r).
\]
Thus $\Pr\{N_T(r)\ge pT\}\to1$ for any fixed $p\in(0,1]$ also implies high-probability linear regret, regardless of the commitments in the remaining episodes.

\paragraph{Planning rules covered by the nominal loss.}
The condition on \eqref{eq:eta-nominal-loss} covers several common planning rules.
Condition on the current history and the learner's internal randomization.
Let $\mathcal C_t\subseteq\Theta$ be nonempty, and let $\Psi_t$ be a monotone, translation-equivariant functional on bounded real-valued functions on $\mathcal C_t$: $f\le g$ implies $\Psi_t(f)\le\Psi_t(g)$, and $\Psi_t(f+c)=\Psi_t(f)+c$.
Use the same functional and candidate set for all commitments, and put $G_t(\pi)=\Psi_t(\theta\mapsto\widehat J_\theta(\pi))$.
This includes evaluation at a fitted or sampled candidate, the supremum or infimum over $\mathcal C_t$, and averaging with history-dependent candidate weights.
Suppose the actual score $\widetilde G_t$ has uniform error at most $e_t$ relative to $G_t$, and the selected policy has optimization error at most $\gamma_t$.
On the constructed game, all candidates share the maximizer $x=1$, so monotonicity and translation equivariance give
\[
 \iota(x_t)\le G_t(1)-G_t(x_t)\le2e_t+\gamma_t,
 \qquad
 \mathcal I_T\le\sum_{t=1}^T(2e_t+\gamma_t).
\]
Thus cumulative estimation and planning errors of $o_{\mathbb P}(T)$ suffice, even if individual errors do not converge to zero.
These error conditions concern the data generated by the true follower.
Allowing arbitrary policies in $N_T=o_{\mathbb P}(T)$ episodes adds at most $N_T$ to this bound, since $0\le\iota\le1$ on the constructed game.

\paragraph{A fixed game for all underestimates.}
Use the construction and notation of the proof of \Cref{prop:eta-misspec-frontier} and fix the true rationality $\eta^*>2z/w$.
The true return is $F_{k^*}$ with $k^*=w\eta^*$ and maximizer $x^*=1/2+z/k^*$.
For each fixed $0<\widehat\eta<\eta^*$, the full candidate class induces the returns $F_k$ for $|k|\le w\widehat\eta$.
Set $x_{\min}=\min\{1,1/2+z/(w\widehat\eta)\}>x^*$.
For $1/2\le x<x_{\min}$, we have $k(x-1/2)<z$ for every candidate, so the derivative formula in that proof gives $F_k'(x)>0$.
For $x<1/2$, we have $F_k(x)<1/2<F_k(x_{\min})$.
Thus every candidate strictly prefers $x_{\min}$ to every smaller commitment.

Fix $0<r<x_{\min}-x^*$.
By compactness, there is a uniform gap $m_r>0$ such that $F_k(x_{\min})-F_k(x)\ge m_r$ for $|k|\le w\widehat\eta$ and $0\le x\le x_{\min}-r$.
The number of episodes with $x_t\le x_{\min}-r$ is then at most $\mathcal I_T/m_r$, with $\mathcal I_T$ evaluated at $\widehat\eta$ as in \eqref{eq:eta-nominal-loss}.
In every other episode the true regret is at least $F_{k^*}(x^*)-F_{k^*}(x_{\min}-r)$, since $F_{k^*}$ is decreasing to the right of $x^*$.
Let $\Delta_{\widehat\eta}=F_{k^*}(x^*)-F_{k^*}(x_{\min})>0$.
For every $\alpha>0$, choosing a sufficiently small fixed $r$ and then letting $T\to\infty$ gives
\[
 \mathcal I_T=o_{\mathbb P}(T)
 \quad\Longrightarrow\quad
 \Pr\!\left\{\frac{\Reg(T)}{T}\ge\Delta_{\widehat\eta}-\alpha\right\}
 \longrightarrow1.
\]
The constant commitment $x_{\min}$ attains this coefficient with zero nominal loss, because it maximizes the admissible candidate $F_{w\widehat\eta}$.

For the planning scores $G_t$ defined above, monotonicity and translation equivariance give $G_t(x_{\min})-G_t(x_t)\ge m_r$ on every episode with $x_t\le x_{\min}-r$.
On each such episode, $G_t(x_{\min})-G_t(x_t)\le 2e_t+\gamma_t$ by the score and optimization error bounds.
Thus the same regret bound holds when $\sum_{t=1}^T(2e_t+\gamma_t)=o_{\mathbb P}(T)$.

\begin{corollary}[Confidence-set planning with a misspecified input]\label{cor:chen-s4-calibration}
Consider the $\mathcal R=[0,1]$ instance constructed in the proof of \Cref{prop:eta-misspec-frontier}.
Run Algorithm~3 with Scheme~4 of \citet{chen2023} using the admissible follower-reward parameter set $\Theta=[0,1]^2$ and supplied rationality $\widehat\eta=2z$.
Calibrate the bonus and likelihood tolerance as in their Theorem~6.1, with any fixed confidence input $\delta_{\rm alg}\in(0,1)$.
Then
\[
 \mathcal I_T=o_{\mathbb P}(T),\qquad
 \Reg(T)/T\xrightarrow{\mathbb P}\Delta_\varepsilon>0.
\]
\end{corollary}

\begin{proof}[Proof of \Cref{cor:chen-s4-calibration}]
Let $x_t$ be the decision-relevant component of the announced prescription and $\phi_t$ the observed feature.
Let $\mathcal F_{t-1}$ contain the past observations and the announced prescription for episode $t$, including any randomization used to select it.
Both true follower-action probabilities are at least $q_\varepsilon=(1+e^{\eta^*/2})^{-1}$, so, with $v=(e_1+e_2)/2$,
\[
 \begin{aligned}
 \mathbb E[\phi_t\phi_t^\top\mid\mathcal F_{t-1}]
 &\succeq q_\varepsilon\{vv^\top+x_t e_1e_1^\top+(1-x_t)e_2e_2^\top\}
 \succeq\chi_\varepsilon I_2,\\
 \chi_\varepsilon&=q_\varepsilon(3-\sqrt5)/4>0.
 \end{aligned}
\]
The matrix in braces has trace $3/2$ and determinant $1/4+x_t(1-x_t)$, giving the last inequality.
Fix $\alpha\in(0,1)$ and put $n=\lceil\alpha T\rceil-1$.
Applying Azuma's inequality to the four centered matrix entries, each bounded in absolute value by one, gives with probability at least $1-T^{-1}$
\[
 \left\|\sum_{i=1}^{n}\bigl(\phi_i\phi_i^\top-
 \mathbb E[\phi_i\phi_i^\top\mid\mathcal F_{i-1}]\bigr)\right\|_{\rm op}
 \le2\sqrt{2n\log(8T)}.
\]
For $\Lambda_t=I_2+\sum_{i<t}\phi_i\phi_i^\top$, positive-semidefinite monotonicity therefore gives, for all sufficiently large $T$,
\[
 \lambda_{\min}(\Lambda_t)\ge\chi_\varepsilon\alpha T/4,
 \qquad \lceil\alpha T\rceil\le t\le T.
\]
The observed reward is $u_t=\phi_t^\top\xi^*$ with $\xi^*=e_1$, hence $\widehat\omega_t=\xi^*-\Lambda_t^{-1}\xi^*$.
The original bonus coefficient is $a_T=2C_1\sqrt{\log(4T^2/\delta_{\rm alg})}$, where $C_1$ is fixed.
As truncation to $[0,1]$ does not increase error, on this event the actual leader score obeys
\[
 \sup_{\lceil\alpha T\rceil\le t\le T}\sup_{a,b}
 |\widehat U_t(a,b)-u(a,b)|
 \le\frac4{\chi_\varepsilon\alpha T}
  +a_T\sqrt{\frac4{\chi_\varepsilon\alpha T}}
 =:e_{T,\alpha}\longrightarrow0.
\]
The likelihood loss is continuous on compact $\Theta$, so its sublevel confidence set is compact and nonempty for the original nonnegative tolerance.
For Scheme~4's selected candidate, comparing the selected commitment with $x=1$ yields $\iota(x_t)\le2e_{T,\alpha}$ on this suffix.
Since $\iota\le1$ during the initial episodes,
\[
 \frac{\mathcal I_T}T\le\alpha+2e_{T,\alpha}
\]
with probability at least $1-T^{-1}$ for all sufficiently large $T$.
First let $T\to\infty$ and then $\alpha\downarrow0$ to obtain $\mathcal I_T=o_{\mathbb P}(T)$.
Apply \Cref{prop:eta-misspec-frontier} to conclude.
\end{proof}

For a fixed reward interval of width $w$, the persistent loss is
\[
 \Delta_\varepsilon
 =\frac{z-1}{2z+w\varepsilon}
  -\frac1{2(1+e^{z+w\varepsilon/2})}
 =\frac{z-1}{16z^2}w^2\varepsilon^2+O_w(\varepsilon^3),
\]
where $z$ is defined in the proposition's proof.
For the $[0,1]$ instance, supplying the correct input $\eta^*$ restores the sublinear regret guarantee of \citet[Theorem~6.1]{chen2023}.
On every constructed instance, RAGO requires no rationality input and achieves a regret bound $\widetilde O_{\mathcal R,\varepsilon,\delta}(\sqrt T)=o(T)$ with probability at least $1-\delta$ for each fixed $\mathcal R$, $\varepsilon>0$, and $\delta\in(0,1)$ (\Cref{thm:RAGO-regret}).
Its response domains are chosen from public inputs and the episode budget, so this guarantee does not depend on external rationality calibration.

\section{Search lower bounds and parameter dependence}\label{app:search}

\subsection{From realized losses to their conditional means}

In the proof of \Cref{thm:search}, the lemma below transfers a lower bound on the probability of a large cumulative realized loss to a corresponding bound for the sum of its one-episode conditional means.
In that construction, subtracting $n(H-J_M^*)$ from this sum gives the pseudo-regret over $n$ episodes.

\begin{lemma}[A nonnegative predictable-budget transfer]
\label{r8:lem:predictable-tail}
Let $Z_i\ge0$ be integrable losses adapted to a sequential filtration, let $\mathcal F_i$ be the information just before $Z_i$, and let $\mu_i=\E[Z_i\mid\mathcal F_i]$.
Suppose $Z_i$ is observed before $\mathcal F_{i+1}$.
For $S_n=\sum_{i\le n}Z_i$, $A_n=\sum_{i\le n}\mu_i$, and any $a,b>0$,
\begin{equation}\label{r8:eq:predictable-tail}
 \Pr\{S_n\ge a,\ A_n\le b\}\le b/a.
\end{equation}
In particular, $\Pr\{S_n\ge a\}\ge p$ implies $\Pr\{A_n>ap/2\}\ge p/2$.
\end{lemma}

\begin{proof}[Proof of \Cref{r8:lem:predictable-tail}]
The sums $A_i$ are nondecreasing, and the indicator $I_i=\ind\{A_i\le b\}$ is $\mathcal F_i$-measurable.
For every realization, $\sum_{i\le n}I_i\mu_i\le b$.
By conditional expectation and nonnegativity,
\[
 \E\sum_{i\le n}I_i Z_i=\E\sum_{i\le n}I_i\mu_i\le b.
\]
On $\{A_n\le b\}$ every $I_i$ equals one, so the event in \eqref{r8:eq:predictable-tail} implies $\sum_{i=1}^n I_iZ_i\ge a$.
Markov's inequality proves the bound.
Taking $b=ap/2$ gives the last assertion.
The indicator excludes an increment before its conditional mean crosses the budget; including a crossing increment would not give the displayed pathwise budget inequality.
\end{proof}

\subsection{Parallel--serial search with trajectory feedback}

\begin{proof}[Proof of \Cref{thm:search}: construction and expectation bound]
If all $N_h=1$, the assertion is trivial.
Otherwise call a step active when $N_h\ge2$.

\par\noindent\textbf{Packing on a spherical cap.}\quad
For an active step put $\gamma_h=2L_J/\eta_h$ and $\delta_h=4\sqrt{\gamma_h}$.
The definition of $N_h$ implies $\gamma_h<1/64$.
A maximal $\delta_h$-separated subset of $\mathbb B_2^p(1/2)$ covers that ball by radius-$\delta_h$ balls.
Comparison of volumes shows that its cardinality is at least $(1/(2\delta_h))^p$.
The map $z\mapsto(z,\sqrt{1-\|z\|_2^2})$ into the unit sphere in $\mathbb R^{p+1}$ does not decrease distances.
We may therefore select $N_h$ public unit vectors $v_{h,a}$ with mutual distances at least $4\sqrt{\gamma_h}$, because
\[
 (1/(2\delta_h))^p=(\eta_h/(128L_J))^{p/2}\ge N_h.
\]
Extra leader actions are aliases of the first vector.
For $\bar v_h(\pi)=\sum_{a\in\cA} \pi_av_{h,a}$ let
\[
 R_{h,a}=\{\pi\in\Delta(\cA):v_{h,a}^{\top}\bar v_h(\pi)>1-2\gamma_h\},\qquad a\in[N_h].
\]
Since $\|\bar v_h(\pi)\|_2\le1$, membership implies
$\|v_{h,a}-\bar v_h(\pi)\|_2<2\sqrt{\gamma_h}$.
Two memberships would contradict the separation of the vectors.
Hence these regions are disjoint on the full simplex, not just on its vertices.

\par\noindent\textbf{Linear realization.}\quad
Use states $1,\ldots,J,\dagger$ and an independent uniform initial context in $[J]$ in each episode.
Other states, if present, are initially absent and have the absorbing row.
Use a global coordinate $e_0$ and $J$ disjoint blocks of dimension $p+2$; write $e_{c,0}$ for the first coordinate of block $c$.
At an active step set
\[
 \phi_h(c,a,1)=e_0+(1,v_{h,a})_c,\qquad
 \phi_h(c,a,b)=e_0\ (b\ne1),\qquad
 \phi_h(\dagger,a,b)=e_0.
\]
Set $\mu_h(c)=e_{c,0}$ and
$\mu_h(\dagger)=e_0-\sum_{c=1}^J e_{c,0}$.
The target label keeps the current context alive, while every other label enters $\dagger$.
The leader coefficient is $\xi_h=\sum_{c=1}^J e_{c,0}$, and the actual reward is the resulting zero--one mean.
For hidden indices $a^*_{c,h}\in[N_h]$, choose follower block $c$ to be
\[
 \bigl(-(1-\gamma_h)/2,\ v_{h,a^*_{c,h}}/2\bigr),
\]
with zero coefficient on $e_0$.
The target follower reward lies in $[-1,\gamma_h/2]$ and all other rewards are zero.
This verifies the reward bounds and validity of the transition kernels.
The rank is at most $1+J(p+2)$.
The reward and successor may be perfectly correlated, as permitted by the original model.
At an inactive step use $\phi_h(c,a,b)=e_0+e_{c,0}$ for all pairs, the same transition and leader coefficients, and zero follower coefficients.
That step survives and earns one regardless of its uniformly distributed label.
The absorbing state earns zero at every step.
All columns for unused extra states are zero.

\par\noindent\textbf{What the trajectory feedback reveals.}\quad
For a live context at an active step, the target logit is
\[
 \frac{\eta_h}{2}\{v_{h,a^*_{c,h}}^{\top}\bar v_h(\pi)-1+\gamma_h\},
\]
while all other logits are zero.
At the correct vertex it equals $L_J$, and outside its region it is at most $-L_J$.
Let $\epsilon=B e^{-L_J}$.
The correct vertex succeeds with probability at least $1-\epsilon$, and every off-region query succeeds with probability at most $\epsilon$.
Conditional on failure, the full decoy label is uniform on $\{2,\ldots,B\}$, independently of the hidden index.
The sampled leader action has its announced law and is conditionally independent of the label; it adds no hidden-index information.
The policy using all correct vertices has value at least $H-H^2\epsilon$ in each episode.

\par\noindent\textbf{An experiment that is easier than the original one.}\quad
Temporarily suppress target events outside the hidden region.
A stronger oracle can test one chosen index at each live step and receive its exact equality bit.
Upon a correct test it knows that hidden index, receives reward one and proceeds to the next step; an incorrect test ends this episode with zero reward from that step on.
The oracle is also allowed within-episode decisions.
It can simulate every suppressed-feedback strategy: a query lies in at most one region, an equality bit identifies whether that region is the hidden one, and all remaining labels can then be simulated from public laws.
If the simulated strategy fails after a correct oracle test, the oracle may continue and collect at least as much reward.
Allowing this additional information and control only increases achievable return.

Give each active hidden index the independent uniform prior.
In the oracle, an already discovered index should always be used, and at an undiscovered step a never-tested index is weakly optimal.
An unsuccessful repeated test has no information or reward benefit; replacing it by a fresh test cannot delay progress.
Conditional exchangeability implies that the failure count before discovering index $(c,h)$ is
$U_{c,h}\sim\operatorname{Unif}\{0,\ldots,n_h\}$.
These counts are independent across contexts and steps; set $U_{c,h}=0$ when $n_h=0$.
After $K_c$ episodes arriving at context $c$, the number with no reward at step $j$ is exactly
\[
 \min\{K_c,S_{c,j}\},\qquad S_{c,j}=\sum_{h\le j}U_{c,h}.
\]
Correct tests can proceed within an episode, whereas each failed test consumes one such episode.
Thus the oracle's minimum Bayes cumulative loss is the sum of these expectations over $c,j$.

\par\noindent\textbf{Random context arrivals.}\quad
Let $M_j=\sum_{h\le j}n_h$.
For $M_j>0$, symmetry of $S_{c,j}$ about $M_j/2$ gives
$\Pr\{S_{c,j}\ge M_j/2\}\ge1/2$.
The count $K_c$ is independent of the indices and has law $\operatorname{Bin}(n,1/J)$ on a prefix of $n$ episodes.
For a binomial variable $K$ with mean $\mu$ and any $a\ge1/2$,
\[
 \mathbb E\min\{K,a\}\ge\frac1{16}\min\{\mu,a\}.
\]
Indeed, if $\mu\le1$, then
$\Pr(K\ge1)\ge\mu/(1+\mu)\ge\mu/2$, which proves the bound with factor $1/4$.
If $\mu\ge1$, the second-moment inequality gives
$\Pr(K\ge\mu/2)\ge\mu^2/(4\mathbb E K^2)\ge1/8$.
It follows that
\[
 \sum_{c=1}^J\mathbb E\min\{K_c,S_{c,j}\}
 \ge\frac1{64}\min\{n,JM_j\}.
\]
This includes arbitrarily infrequent context visits.

\par\noindent\textbf{Returning to noisy observations without a budget-dependent instance.}\quad
Let $M_H>0$ and take only $n=\min\{T,JM_H\}$ episodes for the comparison.
Couple the original and suppressed experiments until an off-region target event occurs.
The probability of such an event is at most $nH\epsilon$.
Since total observed reward is in $[0,nH]$, the expected total reward discrepancy is at most $H^2n^2\epsilon$.
The true optimal-value shortfall from the oracle's per-episode value $H$ is at most $H^2\epsilon$.
Consequently the original Bayes pseudo-regret over this prefix is at least
\[
 \frac1{64}\sum_{j=1}^H\min\{n,JM_j\}
       -H^2(n^2+n)\epsilon.
\]
Here $M_H\le H(A-1)$ and
$\epsilon=B(2^{14}BJH^2A)^{-2}$, so the error is at most $2^{-27}$.
The nonzero profile is at least one; weakening the numerical constant yields a lower bound of $G_{J,p}(\boldsymbol\eta,n)/128$.
If $n<T$, all prefix counts are saturated at $n=JM_H$, so $G_{J,p}(\boldsymbol\eta,n)=G_{J,p}(\boldsymbol\eta,T)$.
Pseudo-regret increments are nonnegative, and the prefix of a $T$-budget learner is an admissible strategy in the oracle comparison.
This proves the all-budget bound with the same fixed noisy family.
Averaging over the finite prior and then taking a supremum over its containing full general class proves the minimax lower bound.
\end{proof}

\begin{proof}[Proof of \Cref{thm:search}: constant-probability bound]
The case $G_{J,p}=0$ is vacuous, so suppose $M_H=\sum_{h\le H}(N_h-1)>0$.
Fix the parallel--serial construction and independent uniform priors on its hidden indices $a^*_{c,h}$.
Put $M_j=\sum_{h\le j}(N_h-1)$ and $n=\min\{T,JM_H\}$.
The same fixed construction is used for all $T$.
In particular,
\begin{equation*}
 G_{J,p}(\boldsymbol\eta,n)=G_{J,p}(\boldsymbol\eta,T)=:G.
\end{equation*}
Indeed, if $n<T$ then $n=JM_H\ge JM_j$ for every $j$.

\par\noindent\textbf{Pathwise domination by equality search.}\quad
Consider the stronger oracle described in the proof of \Cref{thm:search}.
It tests one index at a live step and receives its exact equality bit, may act within an episode, and proceeds after a correct test with reward one.
It simulates the off-region-suppressed categorical experiment.
For a query outside all regions it needs no hidden information; for a query in a region, an equality test determines whether its index is correct.
If correct, that hidden index is known and the inside-region success probability can be simulated exactly; if incorrect, the suppressed target probability is zero and all decoy labels have their common uniform law.
The leader action is sampled from its announced law and has no additional hidden-index information.
If the virtual suppressed process fails after an oracle success, the oracle may continue while simulating an absorbing virtual suffix, increasing its own reward.
Consequently, on a coupling, the virtual suppressed learner's realized loss is at least that of an admissible equality-oracle strategy.

Deferred decisions make the comparison valid for arbitrary adaptive index choices.
At each pair $(c,h)$ the discovery rank in the order of distinct tests is uniform on $\{1,\ldots,N_h\}$.
One can draw these ranks independently in advance, reveal a positive equality bit at its assigned fresh-test rank, and complete the untested identities after the experiment.
This generates independent uniform hidden indices under any causal choice of which remaining identity to test.
The ranks can be drawn independently of the complete initial-context sequence.
Thus write $U_{c,h}\sim\operatorname{Unif}\{0,\ldots,N_h-1\}$ independently, using zero at inactive steps.
An oracle cannot earn reward at step $j$ before discovering the indices at the active steps through $j$.
Each failed fresh test consumes one context episode; repeated failures and deliberate stopping cannot reduce that number.
For the context counts $K_c$ in the first $n$ episodes, every oracle strategy therefore has realized loss at least
\[
 Z_{\rm orc}=\sum_{c=1}^J\sum_{j=1}^H
         \min\left\{K_c,\sum_{h\le j}U_{c,h}\right\}
\]
on the deferred-decision coupling.
The vector $(K_c)$ is multinomial with parameters $n$ and uniform context probabilities, independently of the ranks.
This is a domination statement about every strategy, not just a computation of an optimal strategy's expected reward.

\par\noindent\textbf{The oracle loss is bounded by the correct profile.}\quad
Since $\sum_{c=1}^JK_c=n$ and $\sum_{h\le j}U_{c,h}\le M_j$,
\[
 0\le Z_{\rm orc}\le\sum_{j=1}^H\min\{n,JM_j\}=G.
\]
The symmetry and binomial argument in the preceding expectation proof gives $\E Z_{\rm orc}\ge G/64$.
Using the upper bound by $G$, not by $nH$, now implies
\begin{equation}\label{r8:eq:oracle-tail}
 \Pr\{Z_{\rm orc}\ge G/128\}\ge1/128.
\end{equation}

\par\noindent\textbf{Return to the actual full-label observations.}\quad
In the fixed noisy family, let
\[
 \epsilon=B e^{-L_J}=\frac{1}{2^{28}B J^2H^4A^2}.
\]
Every off-region target event has conditional probability at most $\epsilon$.
Couple the actual process to its suppressed version until the first such event.
The probability of a discrepancy during $n$ episodes is at most $nH\epsilon\le2^{-28}$, because $n\le JH(A-1)$.
This is a comparison of complete histories, including the decoy label, sampled leader action, reward and successor.
Let $Z_i=H-\sum_{h=1}^HY_{i,h}$ in this construction; its leader rewards are zero or one, so $Z_i\in[0,H]$.
From the oracle domination and \eqref{r8:eq:oracle-tail}, their sum $S_n$ satisfies
\[
 \Pr\{S_n\ge G/128\}\ge1/256.
\]
This probability averages over the prior on hidden models, the observations, and the learner's randomization.

\par\noindent\textbf{From realized nonnegative loss to pseudo-regret.}\quad
For analysis include the fixed hidden model and the current announced policy in the pre-episode filtration.
Then $\mu_i=H-J_M(\boldsymbol\pi^i)\ge0$, and
\[
 A_n=\sum_{i\le n}\mu_i
     =\Reg(n)+n(H-J_M^*).
\]
The policy using the correct vertices has value at least $H-H^2\epsilon$, hence
$0\le n(H-J_M^*)\le nH^2\epsilon\le2^{-28}$.
Apply \Cref{r8:lem:predictable-tail} with $a=G/128$ and $p=1/256$.
It gives $\Pr\{A_n>G/65536\}\ge1/512$.
The positive integer profile has $G\ge1$, so subtracting the optimal-value bias and weakening constants proves
\[
 \Pr\{\Reg(n)\ge2^{-18}G\}\ge2^{-10}.
\]
The original pseudo-regret has nonnegative increments, and $n\le T$, so the same bound holds for $\Reg(T)$.
Finally, averaging these probabilities over the finite prior selects a family member $M$ with the claimed probability for the specified learner and budget.
The construction of the family, including its noise level, did not depend on $T$.
\end{proof}

\subsection{The saturated search window}

\begin{corollary}[A larger matched linear-regret region]\label{cor:search-saturation}
Under the conditions on $(d,H,S,A,B)$ and $J,p$ of \Cref{thm:search}, suppose the time-weighted number of search alternatives satisfies
\[
 \sum_{h=1}^H(H-h+1)(N_h-1)\ge H^2A/8.
\]
This holds, in particular, when $\eta_h\ge128L_J A^{2/p}$ for all $h\in[H]$; the components need not be equal.
Then
\[
 \mathfrak R_T^{\mathrm{rev,lin}}(\boldsymbol\eta)
 \ge cH\min\{T,JHA\}.
\]
For $1\le T\le JHA$, the revealed general-class minimax risk is $\Theta(HT)$.
The same worst-case lower bound and the deterministic upper bound $2HT$ apply to every rationality-agnostic algorithm, giving matching order without scale information in this region.
For each learner, some legal instance also satisfies
$\Pr\{\Reg(T)\ge c'HT\}\ge c''$ there, for numerical positive $c',c''$.
\end{corollary}

\begin{proof}[Proof of \Cref{cor:search-saturation}]
Put $x_j=\sum_{h\le j}(N_h-1)\le HA$.
Then $\min\{T,Jx_j\}\ge(x_j/(HA))\min\{T,JHA\}$, and the assumed weighted sum gives
\[
 \sum_{j=1}^H\min\{T,Jx_j\}
 \ge\frac H8\min\{T,JHA\}.
\]
The stated local scale condition implies $N_h=A$ at every step and hence the weighted sum condition, since $A-1\ge A/2$.
Apply Theorem~\ref{thm:search} and the deterministic $2HT$ upper bound.
In the saturated window, for each learner there is an instance with expectation at least $c_0HT$.
For a variable $0\le Z\le2HT$, this implies
$\Pr\{Z\ge c_0HT/2\}\ge c_0/4$ after weakening constants.
\end{proof}

\subsection{Tuple search with a fixed follower action space}\label{app:fixed-alphabet-tuple-proof}

\begin{theorem}[Tuple-search obstruction with a fixed follower action space]\label{thm:fixed-alphabet-tuple}
Fix $q=B-1\ge1$, $H\ge2$,
$S\ge2$, and $A\ge qn$ for an integer $n\ge n_{0,B}$.
For a sufficiently large constant $c_B$, set
\[
 \varepsilon_A=\frac1{c_B\log(A+1)},\qquad
 p_A=\left\lceil c_B\varepsilon_A^{-2}\log(A+1)\right\rceil,
 \qquad d\ge B(1+q+qp_A)+1.
\]
Suppose the disclosed rationality parameter obeys, for every $h<H$,
\begin{equation}\label{eq:fixed-alphabet-tuple-onset}
 (q^2-q+1)(\log n+s_B)
 +\left|\log\frac{q}{H-1}\right|+C_B\le2\eta_h,
\end{equation}
where $s_B,C_B,n_{0,B}$ are constants depending only on $B$.
Then, for every $T\ge1$, the revealed-rationality minimax risk over the full model class satisfies
\begin{equation*}
 \mathfrak R_T^{\mathrm{rev,lin}}(\boldsymbol\eta)
 \ge c'_B H\min\{T,Hn^q\}.
\end{equation*}
The hard family uses two states, one live and one absorbing, and common known feature maps with stepwise ranks at most $B(1+q+qp_A)+1$.
It remains legal after padding to the displayed parameter values.
The lower bound holds even when the environmental kernels, initial distribution and rationality parameter are disclosed and the full categorical follower labels are observed.
\end{theorem}
For fixed $B=3$ and $H=4$, one may take $n=\lfloor A/2\rfloor$, dimension $d=O(\log^3(A+1))$, and a disclosed scale $\eta_h=O(\log A)$ satisfying \eqref{eq:fixed-alphabet-tuple-onset}.
Then the search-limited linear-regret range reaches $T=\Theta(A^2)$, whereas the parallel--serial profile in \Cref{thm:search} is at most $10(A-1)$ for $H=4$ and $S=2$.
The proof below gives the reward normalization and the corresponding aggregate-mass argument.

\begin{proof}[Proof of \Cref{thm:fixed-alphabet-tuple}]
Throughout the proof $q=B-1\ge1$ is fixed,
and constants indexed by $B$ depend on the follower action-space size but not on $n,H,T$.
Set $M=n^q$ and choose unit vectors $v_1,\ldots,v_n\in\mathbb R^{p_A}$ satisfying $|v_i^\top v_j|\le\varepsilon_A$ for $i\ne j$.
Such a family exists by choosing independent random sign vectors with coordinates $\pm1/\sqrt{p_A}$ and applying Hoeffding's inequality and a union bound.

First take $qn$ leader actions indexed by $(r,i)\in[q]\times[n]$ and follower labels $b\in\{0,1,\ldots,q\}$.
If the prescribed leader action space is larger, duplicate one of the rows; aggregating the duplicate commitment weights recovers the same observation laws and cannot facilitate identification.
At the live state $u$, define the shared features
\[
 f(r,i)=(1,e_r,e_r\otimes v_i),\qquad
 \phi_h(u,(r,i),b)=\frac{e_b\otimes f(r,i)}{\sqrt3}.
\]
At the absorbing state $g$, set $\phi_h(g,a,b)=e_g$ in a disjoint last coordinate.
Each row has norm at most one, and the total ambient dimension is $D=B(1+q+qp_A)+1\le d$.
Use the leader coefficient $\xi_h=e_g$ and the two transition columns
\[
 \mu_h(g)=\sqrt3(e_0\otimes e_{\rm int})+e_g,
 \qquad \mu_h(u)=\sqrt3\sum_{r=1}^q(e_r\otimes e_{\rm int}),
\]
where $e_{\rm int}$ denotes the intercept coordinate in $f$.
These columns implement deterministic transition to $g$ under label zero, transition back to $u$ under every nonzero label, and absorption at $g$.
The leader receives zero reward at $u$ and one at $g$.
The displayed transition probabilities define valid stochastic kernels, and the leader rewards lie in $[0,1]$.
The initial state is the known state $u$.

Choose independent hidden tuples $j_h=(j_{h,1},\ldots,j_{h,q})\in[n]^q$ for $h=1,\ldots,H-1$.
For any commitment $\pi$ aggregate the weights of duplicate actions, put $z_r=\sum_{i=1}^n \pi_{r,i}$, and define
\[
 L_j(\pi)=\sum_{r=1}^q\sum_{i=1}^n \pi_{r,i}\,v_{j_r}^{\top}v_i,
 \quad \alpha=q(\log n+s_B),\quad \beta=(q-1)\alpha,
 \quad D_0=\log\frac q{H-1}.
\]
At state $u$ and step $h<H$, prescribe effective softmax logits
\[
 \ell_{0,j_h}(\pi)=D_0+\alpha(L_{j_h}(\pi)-1),
 \qquad \ell_r(\pi)=\beta(z_r-1/q),\quad r\in[q].
\]
They are affine in $\pi$ and are representable in the displayed label-specific feature blocks: the target block has intercept $D_0-\alpha$ and code coefficients $\alpha v_{j_{h,r}}$, while decoy block $r$ has intercept $-\beta/q$ and group coefficient $\beta e_r$.
Coherence implies $-\varepsilon_A\le L_j(\pi)\le1$.
The total range of these logits across all leader actions and follower labels is no larger than
$\alpha(1+\varepsilon_A)+\beta(1-1/q)+|D_0|$.
Since $\alpha=q(\log n+s_B)$ and $\beta=(q-1)\alpha$, this is bounded by the left side of \eqref{eq:fixed-alphabet-tuple-onset} for a suitable fixed $C_B$ and the declared choice of $c_B$.
Subtract a common midpoint from every label intercept, and multiply the resulting affine coefficient arrays by $\sqrt3/\eta_h$ to account for the feature normalization.
This leaves the softmax response unchanged and realizes all follower rewards inside $[-1,1]$.
At the absorbing state, set the follower rewards to zero.
At the final step $h=H$, set the follower coefficient to zero at both states; this step cannot affect any subsequent reward.

Write $p_j(\pi)$ for the probability of label zero under hidden tuple $j$ and $p_0(\pi)$ for that probability in the null model with target logit $D_0-\alpha$ and unchanged decoy logits.
Since $\sum_{r=1}^q\ell_r=0$, convexity gives $\sum_{r=1}^q e^{\ell_r}\ge q$.
Also $L_j\le1$, so for every $j$ and every mixed commitment,
\begin{equation}\label{eq:tuple-single-mass}
 p_j(\pi)\le\frac{e^{D_0}}{q+e^{D_0}}=\frac1H.
\end{equation}
The balanced mixture placing weight $1/q$ on the actions $(r,j_r)$ attains equality, because $L_j=1$ and each $z_r=1/q$.
Thus the optimal model-specific commitment has target-response probability $1/H$ at each live step.

We next bound the \emph{aggregate} response mass over all $M$ candidate tuples, uniformly over the whole continuous commitment simplex.
By coherence,
\[
 L_j(\pi)\le\varepsilon_A+(1-\varepsilon_A)\sum_{r=1}^q \pi_{r,j_r}.
\]
Writing $t=\max_{r\in[q]}z_r\ge1/q$ and using the largest decoy exponential in the denominator yields
\[
 \sum_{j\in[n]^q}p_j(\pi)
 \le e^{D_0+\alpha\varepsilon_A}e^{-\alpha-\beta(t-1/q)}
 \prod_{r=1}^q\bigl(n-1+e^{\alpha z_r}\bigr).
\]
Indeed $\sum_{i=1}^n e^{\alpha \pi_{r,i}}\le n-1+e^{\alpha z_r}$ follows from convexity and $\sum_{i=1}^n \pi_{r,i}=z_r$.
For a subset $I\subset[q]$ of size $s\in\{1,\ldots,q-1\}$, the corresponding product term has the exponent
$-\alpha(1-\sum_{r\in I}z_r)-\beta(t-1/q)$.
Because $\sum_{r\in I}z_r\le\min\{st,1\}$, minimizing
$\alpha(1-\min\{st,1\})+\beta(t-1/q)$ over $t\in[1/q,1]$ gives
\[
 \alpha(1-\sum_{r\in I}z_r)+\beta(t-1/q)
 \ge\frac{q-s}{q}\min\{\alpha,\beta/s\}.
\]
The two boundary cases $s=0$ and $s=q$ contribute at most $n^qe^{-\alpha}$ and $1$, respectively.
Consequently,
\begin{align*}
 \sum_{j\in[n]^q}p_j(\pi)\le e^{D_0+\alpha\varepsilon_A}K_q,\qquad
 K_q=1+n^qe^{-\alpha}+
 \sum_{s=1}^{q-1}\binom qs n^{q-s}
 e^{-(q-s)\min\{\alpha,\beta/s\}/q}.
\end{align*}
Our choice $\beta=(q-1)\alpha$ makes $\min\{\alpha,\beta/s\}=\alpha$ for $1\le s\le q-1$.
Thus $K_q\le(1+e^{-s_B})^q$, while $\alpha\varepsilon_A\le1$ for a sufficiently large $c_B$.
Since $e^{D_0}=q/(H-1)$ and $q$ is fixed, for a constant $C'_B$,
\begin{equation}\label{eq:tuple-aggregate-mass}
 \sup_{\pi\in\Delta(\cA)}\sum_{j\in[n]^q}p_j(\pi)\le\frac{C'_B}{H}.
\end{equation}
The decoy-label law conditional on a nonzero label is identical in the hidden and null models.
Therefore the categorical total variation is exactly $|p_j(\pi)-p_0(\pi)|$.
The null probability satisfies $Mp_0(\pi)\le e^{D_0}n^qe^{-\alpha}/q\le C'_B/H$, and hence
\begin{equation}\label{eq:tuple-null-variation}
 \sup_{\pi\in\Delta(\cA)}\sum_{j\in[n]^q}\operatorname{TV}(\nu_j(\cdot\mid \pi),\nu_0(\cdot\mid \pi))
 \le\frac{2C'_B}{H}.
\end{equation}
These are bounds for the complete observed follower label.
Conditional on the announced commitment, the realized leader action is sampled according to $\pi$ and is independent of the hidden tuple; revealing that action therefore does not invalidate the same categorical total-variation bound.

We now use the uniform prior on the independent hidden tuples at the $H-1$ active steps.
For a fixed step $h$, construct a null experiment in which the step-$h$ categorical law is $\nu_0$ while the other steps retain their true laws.
Replacing the past realized observations one by one and applying \eqref{eq:tuple-null-variation} shows that the prior-averaged total variation between the actual and null histories before the step-$h$ query in episode $t$ is at most
$2C'_B(t-1)/(HM)$: there is at most one such step-$h$ query in each earlier episode.
Under the null history, the learner's announced commitment at that query is independent of $j_h$.
Thus \eqref{eq:tuple-aggregate-mass} bounds the average target-label probability there by $C'_B/(HM)$.
Since its conditional value is always in $[0,1/H]$ by \eqref{eq:tuple-single-mass}, the total-variation replacement adds at most $2C'_B(t-1)/(H^2M)$.
These conclusions remain valid when the query is not reached: set the target-probability test to zero on nonvisits, preserving its range $[0,1/H]$.
Summing over the $H-1$ possible active steps, and upper-bounding by $H$ the number of rewards obtainable after a successful transition, shows that the prior-averaged expected reward in episode $t$ is at most
\begin{equation}\label{eq:tuple-learner-return}
 \mathbb E_{\rm prior}J_M(\boldsymbol\pi^t)
 \le C''_B\left(\frac H M+\frac t M\right).
\end{equation}
In contrast, the comparator that knows all hidden tuples announces the corresponding balanced mixtures and reaches $g$ in each active step with probability $1/H$ whenever still in $u$.
Its value is
\[
 \sum_{h=1}^{H-1}(H-h)\,\frac1H\left(1-\frac1H\right)^{h-1}
 \ge \frac H8\qquad(H\ge2).
\]
For $H=2,3$ the sum is $1/2$ and $8/9$, respectively.
Choose $n_{0,B}$ large enough and then $c_B^\star>0$ small enough that \eqref{eq:tuple-learner-return} is at most $H/16$ for all $t\le\lfloor c_B^\star H M\rfloor$.
The prior-averaged pseudo-regret is then at least $H/16$ per such episode.
Pseudo-regret increments are nonnegative, so truncating the argument at this episode count proves
$\mathbb E_{\rm prior}\Reg(T)\ge c'_BH\min\{T,HM\}$ for all $T\ge1$ after adjusting constants.
Averaging over the finite prior selects a fixed legal hidden-tuple family member attaining the same lower bound for the given learner and budget.
The learner may also be given the environmental kernels, initial distribution, and rationality parameter.
All coefficients and the finite witness family are fixed independently of $T$, concluding the proof.
\end{proof}

\paragraph{The necessary degree in the leader action-space size.}
\Cref{thm:fixed-alphabet-tuple} also quantifies the dependence on $A$ in polynomial additive costs.
Fix $B\ge2$,
put $q=B-1$, and consider $H=4$, $S=2$, and $A=qn$ as $n\to\infty$.
The construction permits $d=O_B(\log^3(A+1))$ and a homogeneous rationality parameter $\eta=\Theta_B(\log(A+1))$ satisfying its onset condition.
At $T=\lceil Hn^q\rceil$, the revealed-rationality lower bound is $\Omega_B(A^q)$.
Consequently, an expected-regret guarantee uniform over the full finite-state class of the form
\[
 \widetilde O(dH^{3/2}\sqrt T)
 +A^{\alpha_B}P_B\bigl(d,H,S,\eta_{\max},\log(A+1),\log(T+1)\bigr)
\]
requires $\alpha_B\ge B-1$, where $P_B$ has coefficients and a degree depending only on $B$, and the suppressed factors have fixed logarithmic powers.
Indeed, on this sequence the two terms are respectively
$A^{q/2}\operatorname{polylog}_B(A)$ and
$A^{\alpha_B}\operatorname{polylog}_B(A)$; both would be $o(A^q)$ if $\alpha_B<q$.
The conclusion also applies to guarantees valid for every confidence level with polynomial dependence on $\log(1/\delta)$:
the cap $\Reg(T)\le2HT$ and the choice $\delta=(T+1)^{-2}$ convert such a guarantee to the same expected rate plus $2HT/(T+1)^2$.
Thus, for polynomial additive costs of this form, the degree in $A$ must grow at least linearly with $B$.

\subsection{Polynomial-sized action spaces and exponentially many regions}

The next construction addresses a different question from a fixed-$B$ polynomial upper bound.
Both action spaces have size polynomial in $d$, yet a finite-budget search cost is exponential along a joint parameter sequence.
\begin{theorem}[Lower bound with polynomial-sized action spaces]
\label{jpoly:thm:lower}
For each even $k\ge128$, set $d=k+2$.
There is a family of linear games with $S=1$, $A=k$, $B=2k+1$, actual feature rank $d$, and norm bounds $(C_\phi,C_F,C_L,C_\mu)=(1,3,2,2)$, such that for every
\begin{equation}
 \eta\ge10k\log\{2(2k+1)\},
 \qquad H,T\ge1,
 \label{jpoly:eq:lower-range}
\end{equation}
every algorithm obeys
\begin{equation}
 \sup_M\E_M\Reg(T)
 \ge\frac{H}{64}\min\{T,\exp(k/64),\exp(\eta/(10k))\}.
 \label{jpoly:eq:main-lower}
\end{equation}
The conclusion holds even if the algorithm is told $\eta$, the leader reward, the transition kernel, and the follower reward functions for all but one follower action.
It allows arbitrary mixed commitments and the full follower action label as feedback.
For each $(k,H,\eta)$, the family of features and possible hidden coefficients is fixed independently of $T$.
\end{theorem}

\begin{proof}[Proof of \Cref{jpoly:thm:lower}]
\par\noindent\textbf{Balanced codes and disjoint favorable regions.}\quad
Let $k=2m\ge128$ and $N=\lfloor e^{m/32}\rfloor$.
There exist $w_1,\ldots,w_N\in\{-1,1\}^m$ with $w_i^\top w_j\le m/2$ for all $i\ne j$.
To see this, draw the vectors independently and uniformly.
For a pair, Hoeffding's inequality bounds the probability of $w_i^\top w_j>m/2$ by $e^{-m/8}$.
The union bound is at most $\tfrac12N^2e^{-m/8}\le\tfrac12e^{-m/16}<1$.
Put
\begin{equation*}
 v_i=(w_i,-w_i)\in\{-1,1\}^k.
\end{equation*}
These vectors are balanced, their pairwise Hamming distance is at least $k/4$, and
\begin{equation*}
 \mathbf{1}^\top v_i=0,\qquad \norm{v_i+v_j}_1\le3k/2\quad(i\ne j).
\end{equation*}

The leader has actions $[k]$ and can commit to any $\pi\in\Delta_k$.
The follower has a distinguished action $0$ and decoy actions $(j,\sigma)$ for $j\in[k]$ and $\sigma\in\{-1,1\}$.
Set $\alpha=6/5$ and $c=1/(10k)$.
The expected immediate rewards of the decoy actions, known even in the lower-bound experiment, are
\begin{equation}
 g_{j,\sigma}(\pi)=\sigma(\pi_j-1/k),\qquad
 F(\pi)=\max_{(j,\sigma)\in[k]\times\{-1,1\}}g_{j,\sigma}(\pi)=\norm{\pi-\mathbf{1}/k}_\infty.
 \label{jpoly:eq:decoys}
\end{equation}
Under hidden index $i$, the distinguished action has expected immediate reward
\begin{equation}
 h_i(\pi)=\frac\alpha k v_i^\top \pi-c.
 \label{jpoly:eq:hidden-utility}
\end{equation}
The leader's reward is $\mathbf{1}\{b=0\}$ and the one state transitions to itself deterministically at each step.

Define the open favorable regions
\begin{equation*}
 \mathcal D_i=\{\pi\in\Delta_k:h_i(\pi)-F(\pi)>-c\}
 =\{\pi:\alpha v_i^\top \pi/k>F(\pi)\}.
\end{equation*}
They are pairwise disjoint on the entire mixed-action simplex.
Indeed, if $\pi\in\mathcal D_i\cap\mathcal D_j$, then, writing $y=\pi-\mathbf{1}/k$ and using balance,
\begin{equation*}
 F(\pi)<\frac\alpha{2k}(v_i+v_j)^\top y
 \le\frac{3\alpha}{4}\norm y_\infty
 =\frac9{10}F(\pi),
\end{equation*}
a contradiction.
This proof includes boundary points and arbitrary nonuniform mixtures through the strict inequality defining the regions.

At the feasible commitment $\pi_i=(\mathbf{1}+v_i)/k$, one has $F(\pi_i)=1/k$, $v_i^\top \pi_i=1$, and $h_i(\pi_i)-F(\pi_i)=c$.
For the fixed rationality $\eta$, put $\rho=e^{-\eta/(10k)}$.
The response probability satisfies
\begin{equation}
 p_i(0\mid \pi)\le\rho\quad\text{outside }\mathcal D_i,
 \qquad
 p_i(0\mid \pi_i)\ge1-2k\rho.
 \label{jpoly:eq:rare-event}
\end{equation}
The second inequality follows by comparing each of the $2k$ decoy exponentials with the distinguished exponential and using $1/(1+z)\ge1-z$.

Crucially, conditional on a nonzero follower action, its complete label has law
\begin{equation}
 \PP_i\{b=(j,\sigma)\mid b\ne0,\pi\}
 =\frac{e^{\eta g_{j,\sigma}(\pi)}}{\sum_{(j',\sigma')\in[k]\times\{-1,1\}}e^{\eta g_{j',\sigma'}(\pi)}},
 \label{jpoly:eq:decoy-law}
\end{equation}
which is independent of the hidden index.
Thus the lower bound accounts for every observed categorical label.

\par\noindent\textbf{Embedding in the exact linear class.}\quad
Let $U$ be a known $k\times(k-1)$ matrix whose columns form an orthonormal basis of $\mathbf{1}^\perp$ and set $z_a=U^\top e_a$.
For an action pair $(a,b)$, put $g(a,0)=0$ and
\begin{equation*}
 g(a,(j,\sigma))=\sigma(\mathbf{1}\{a=j\}-1/k).
\end{equation*}
Use the shared feature vector in dimension $d=k+2$,
\begin{equation}
 \phi(a,b)=\frac12\big(1,\mathbf{1}\{b=0\},\mathbf{1}\{b=0\}z_a,g(a,b)\big).
 \label{jpoly:eq:lower-feature}
\end{equation}
The parameters are
\begin{equation*}
 \theta_i=\big(0,-2c,(2\alpha/k)U^\top v_i,2\big),\quad
 \xi=(0,2,0,0),\quad \mu(s)=(2,0,0,0).
\end{equation*}
Their inner products with \eqref{jpoly:eq:lower-feature} give exactly \eqref{jpoly:eq:decoys}--\eqref{jpoly:eq:hidden-utility}, the leader success reward, and the unit self-transition probability.
Every feature has norm at most $\sqrt3/2<1$, $\norm{\theta_i}\le3$, and $\norm\xi=\norm{\mu(s)}=2$.
Every follower reward lies in $[-1,1]$.
The finite hidden family lies within the public norm envelope $\|\theta\|_2\le3$.
It therefore defines a lower-bound subclass of the full admissible coefficient class.
This set and the feature map do not depend on $T$ or $\eta$.

The actual feature span has dimension $k+2$.
Rows with $b\ne0$ span the constant coordinate and the decoy coordinate, because their last entries vary.
Differences between rows with $b=0$ span the $k-1$ coordinates of $\mathbf{1}^\perp$.
Their average adds the distinguished-category indicator coordinate independently of the preceding coordinates.
Use the same feature map at each step and allow an independent hidden index $I_h$ in each step's coefficient $\theta_h$, as permitted by the original model.

\par\noindent\textbf{Reference coupling and regret.}\quad
Place an independent uniform prior on $I_1,\ldots,I_H\in[N]$.
Reveal $\eta$, the leader reward, transitions, code, and the decoy reward functions to the learner; proving a lower bound with this extra information suffices.
Fix a step $h$ and condition on the other hidden indices.
Consider a reference experiment that forces $b_h\ne0$ and draws its full decoy label according to \eqref{jpoly:eq:decoy-law}, leaving all other observations generated normally.
This reference experiment, including every committed policy it induces, is independent of $I_h$.
By disjointness, the first $n$ reference commitments at step $h$ visit favorable regions for at most $n$ hidden indices.
The probability that none of the first $n$ reference commitments lies in the favorable region indexed by $I_h$ is at least $(1-n/N)_+$.

Couple the true and reference experiments using the same algorithm randomness, leader actions, and conditional decoy draws, and independent uniforms for the event $b_h=0$.
When the true index was not visited by those reference commitments, its success probability at every such query is at most $\rho$ by \eqref{jpoly:eq:rare-event}.
If each of the $n$ uniforms exceeds $\rho$, the true and reference histories coincide by induction.
This event has probability at least
\begin{equation*}
 (1-n/N)_+(1-\rho)^n.
\end{equation*}
It includes the full observations from other steps and episodes, so those observations cannot invalidate the coupling.
On this event, each of the first $n$ policies incurs step-$h$ value gap at least $1-(2k+1)\rho$.
The optimum step reward is at least its reward at $\pi_{I_h}$, and outside its favorable region the selected step reward is at most $\rho$.
Because this is a one-state self-transition game, episode value is the sum of its step values, and the optimum separates across steps.
All step gaps are nonnegative.
Taking expectations and summing steps therefore gives, for any $n\le T$,
\begin{equation}
 \sup_M\E_M\Reg(T)
 \ge Hn\,[1-(2k+1)\rho]\,(1-n/N)_+(1-\rho)^n.
 \label{jpoly:eq:coupling-lower}
\end{equation}
Under \eqref{jpoly:eq:lower-range}, $\rho\le[2(2k+1)]^{-1}$.
Choose
\begin{equation*}
 n=\min\{T,\lfloor N/4\rfloor,\lfloor\rho^{-1}/4\rfloor\}.
\end{equation*}
The gap factor is at least $1/2$, the unvisited factor at least $3/4$, and Bernoulli's inequality gives $(1-\rho)^n\ge1-n\rho\ge3/4$.
Thus \eqref{jpoly:eq:coupling-lower} is at least $9Hn/32$.
Since $N=\lfloor e^{k/64}\rfloor\ge7$ and $\rho^{-1}\ge2(2k+1)$,
the floor inequalities imply
\begin{equation*}
 n\ge\frac1{16}\min\{T,e^{k/64},\rho^{-1}\}.
\end{equation*}
The constant $9/512$ exceeds $1/64$, proving \eqref{jpoly:eq:main-lower}.
\end{proof}

\begin{proof}[Proof of \Cref{jpoly:cor:impossible}]
Take $H=S=1$, $\eta=k^2$, $A=k$, $B=2k+1$, and $T=\lfloor\lfloor e^{k/64}\rfloor/4\rfloor$ for sufficiently large even $k$.
The rationality threshold holds, while $e^{\eta/(10k)}=e^{k/10}$ is larger than $e^{k/64}$.
The lower bound is therefore $\Omega(T)$ with $T=\Theta(e^{k/64})$.
Every argument of $P$ and $Q$ in \eqref{jpoly:eq:forbidden} is bounded by a fixed polynomial in $k$, including $\log(T+1)$.
Its right side is at most $\operatorname{poly}(k)e^{k/128}+\operatorname{poly}(k)$, a contradiction for large $k$.
For the high-probability claim, run the learner with declared budget $n=\lfloor T/k\rfloor$ and write $N=\lfloor e^{k/64}\rfloor$ and $\rho=e^{-k/10}$.
Under the uniform hidden-index prior, the reference coupling above gives
\[
 \Pr\{\Reg(n)\ge n[1-(2k+1)\rho]\}\ge(1-n/N)(1-\rho)^n=1-o(1),
\]
since $n/N\to0$ and $n\rho\to0$.
Averaging over the prior gives a fixed model on which this lower bound holds for the same learner and budget.
The proposed upper bound at budget $n$ is $o(n)$, which contradicts any fixed failure probability $\delta_0<1$.
Each member of this sequence is a separate experiment with fixed finite rationality and fixed finite action spaces.
The impossibility for step-dependent rationality follows by restricting to the homogeneous subclass, where $\eta_{\max}=\eta$.
\end{proof}

\subsection{Strategic search with quadratic dimension dependence}\label{word:sec:search}
The following construction gives a search lower bound on a finite state space.
It permits arbitrary mixed commitments and the complete observation protocol, even with the environment and rationality revealed.
Throughout this subsection, let $H\ge2$ and $B\ge2$.

\paragraph{The response experiment.}
Fix
\begin{equation}\label{word:eq:parameters}
\begin{split}
&\eta\ge\log(3(B-1)),
\qquad m=\lceil128\eta\rceil,\qquad k\ge128\eta,\\
&\chi=(B-1)e^{2\eta},\qquad
\alpha=2+\eta^{-1}\log(3(B-1)),\qquad \tau=(3\eta)^{-1}.
\end{split}
\end{equation}
Here $k$ is a positive integer and $2\le\alpha\le3$.
The hidden word $\theta=(\theta_1,\ldots,\theta_k)$ ranges over $[m]^k$.
The leader action space is $\{0\}\cup[m]^k$, where $0$ is safe.
For an arbitrary mixed commitment $\pi$, define
\[
w=\sum_{a\in[m]^k}\pi_a,\qquad
w_{gj}=\sum_{a\in[m]^k:\,a_g=j}\pi_a,\qquad
c_\theta(\pi)=\frac1k\sum_{g=1}^k w_{g,\theta_g}.
\]
The marginal arrays satisfy $w_{gj}\ge0$ and $\sum_{j=1}^mw_{gj}=w\le1$.
No product restriction is imposed on the mixture over risky words.
The successful follower label has probability
\begin{equation}\label{word:eq:true}
p_\theta(\pi)=\frac1{1+\chi\exp\{-\alpha\eta c_\theta(\pi)\}}.
\end{equation}
Conditional on failure, the follower label is uniform over the $B-1$ failure labels.
A matching pure word has success probability exactly $3/4$.

For the information proof only, introduce
\begin{equation}\label{word:eq:aux}
\widetilde p_\theta(\pi)=\left( 1+\chi\exp\{-\alpha\eta\min\{c_\theta(\pi),\tau\}\} \right)^{-1}.
\end{equation}
This is an auxiliary probability kernel, not a claimed member of the linear model class.
It agrees exactly with \eqref{word:eq:true} when $c_\theta(\pi)\le\tau$.
The auxiliary logit increment $\alpha\eta\min\{c_\theta(\pi),\tau\}$ lies in $[0,1]$.

\begin{lemma}[Uniform forward information for a clipped query]\label{word:lem:local}
Let $\theta^{g\to j}$ be obtained from $\theta$ by replacing its $g$th coordinate by $j$.
For every $\theta$ and every mixed commitment,
\begin{equation}\label{word:eq:local}
\sum_{g=1}^k\frac1m\sum_{j=1}^m
\KL\bigl(\operatorname{Ber}(\widetilde p_\theta(\pi))
\Vert\operatorname{Ber}(\widetilde p_{\theta^{g\to j}}(\pi))\bigr)
\le\frac{16\eta}{\chi k}.
\end{equation}
\end{lemma}
\begin{proof}[Proof of \Cref{word:lem:local}]
Put $b(u)=\log(1-p_0+p_0e^u)$ with $p_0=(1+\chi)^{-1}$.
The Bernoulli divergence between tilts $u,v$ is $b(v)-b(u)-b'(u)(v-u)$.
For $u,v\in[0,1]$, $b''\le e/\chi$, so this divergence is at most $e(u-v)^2/(2\chi)$.
Changing one word coordinate changes $c_\theta(\pi)$ by $(w_{gj}-w_{g,\theta_g})/k$, whose magnitude is at most $1/k$.
If $c_\theta(\pi)>\tau+1/k$, all neighboring words give the same clipped tilt, and every divergence in \eqref{word:eq:local} is zero.
Otherwise clipping is one-Lipschitz and
\[
\begin{split}
\sum_{g=1}^k\frac1m\sum_{j=1}^m(w_{g,\theta_g}-w_{gj})^2
\le\sum_{g=1}^k w_{g,\theta_g}^2+\frac1m\sum_{g\in[k],\,j\in[m]}w_{gj}^2
\le k\tau+1+k/m.
\end{split}
\]
The first inequality drops the nonpositive cross term; the second uses $w_{gj}\le1$ and the equal-mass marginal constraints.
Consequently the left side of \eqref{word:eq:local} is at most
\[
\frac{e\alpha^2\eta^2}{2\chi k}
\left(\tau+\frac1k+\frac1m\right)
\le\frac{16\eta}{\chi k}.
\]
The last inequality follows from \eqref{word:eq:parameters}.
\end{proof}

\begin{lemma}[Conditional information tensorization]\label{word:lem:tensor}
Let $\Theta$ be uniform on $[m]^k$, and let $Z$ have law $P_\theta$ conditional on $\Theta=\theta$.
Write $\Theta^{g\to j}$ for the word with coordinate $g$ replaced by $j$, and $\operatorname{I}(\Theta;Z)$ for mutual information.
Then
\begin{equation}\label{word:eq:tensor}
\operatorname{I}(\Theta;Z)
\le\E_\Theta\sum_{g=1}^k\frac1m\sum_{j=1}^m
\KL(P_\Theta\Vert P_{\Theta^{g\to j}}).
\end{equation}
\end{lemma}
\begin{proof}[Proof of \Cref{word:lem:tensor}]
The conditional entropy chain rule and conditioning reducing entropy give
\[
\mathcal H(\Theta\mid Z)\ge\sum_{g=1}^k \mathcal H(\Theta_g\mid\Theta_{-g},Z).
\]
Since the coordinates are initially independent,
$\operatorname{I}(\Theta;Z)\le\sum_{g=1}^k\operatorname{I}(\Theta_g;Z\mid\Theta_{-g})$.
For a fixed value of $\Theta_{-g}$, the latter conditional information is the average divergence from each coordinate law to their uniform mixture.
Convexity of divergence in its second argument bounds it by the average of all ordered pairwise divergences.
Averaging over $\Theta_{-g}$ proves \eqref{word:eq:tensor}.
\end{proof}

\begin{lemma}[Adaptive transcript information]\label{word:lem:transcript}
Let $\Theta$ be uniform on $[m]^k$.
Suppose queries use the clipped response law, while all other observations conditionally have kernels independent of $\theta$ given the history and the current actions.
Let $N$ count the informative queries in a transcript $Z$ of an arbitrary adaptive randomized learner.
Then
\begin{equation}\label{word:eq:info}
\operatorname{I}(\Theta;Z)\le\frac{16\eta}{\chi k}\E N.
\end{equation}
The bound remains valid conditional on any fixed values of independent hidden parameters governing other tasks, provided their conditional observation kernels are the same in each coordinate comparison.
\end{lemma}
\begin{proof}[Proof of \Cref{word:lem:transcript}]
Use \eqref{word:eq:tensor} for the laws of the entire transcript, including all announced policies and learner randomization as needed.
The adaptive KL chain rule cancels common policy-selection and auxiliary-observation kernels.
At each informative query sum the ordered neighbor divergences before taking the source-model expectation.
Lemma~\ref{word:lem:local} applies to the actually chosen mixture at that history and gives \eqref{word:eq:info}.
\end{proof}

\begin{lemma}[A high-overlap list needs information]\label{word:lem:list}
Let $Z$ encode at most $n$ mixed commitments $\pi_1(Z),\ldots,\pi_n(Z)$.
Under the independent product of the uniform prior on $\Theta$ and the marginal law of $Z$,
\[
\Pr\{\max_{t\le n}c_\Theta(\pi_t(Z))>\tau\}
\le n e^{-k/(2\eta)}.
\]
For any joint law with that prior and transcript marginal, if
$D_n=k/(2\eta)-\log n>0$, then
\begin{equation}\label{word:eq:list}
\Pr\{\max_{t\le n}c_\Theta(\pi_t(Z))>\tau\}
\le\frac{\operatorname{I}(\Theta;Z)+\log2}{D_n}.
\end{equation}
\end{lemma}
\begin{proof}[Proof of \Cref{word:lem:list}]
For a fixed commitment set $Y_g=w_{g,\Theta_g}$.
These variables are independent, lie in $[0,1]$, and have means at most $1/m$.
For $s\ge0$, convexity on $[0,1]$ gives
$\E e^{sY_g}\le1+(e^s-1)/m\le\exp((e^s-1)/m)$.
Take $s=\log(m\tau)>0$ and use Chernoff's inequality to obtain
\[
\Pr\{\textstyle\sum_{g=1}^kY_g>k\tau\}
\le\exp\{-k[\tau\log(m\tau)-\tau+1/m]\}
\le e^{-k/(2\eta)}.
\]
The last inequality follows from $m\ge128\eta$ and $\tau=(3\eta)^{-1}$.
The union bound proves the independent-product statement, including when the list is selected through $Z$.
Write $P$ for the joint law and $Q$ for its independent product.
For any event $E$, data processing gives
$\operatorname{I}(\Theta;Z)=\KL(P\Vert Q)\ge P(E)\log(1/Q(E))-\log2$.
Apply this to the list event to obtain \eqref{word:eq:list}.
\end{proof}

\paragraph{Linear realization and the complete-policy comparator.}
Let $r=\lfloor H/2\rfloor$.
There are waiting states $s_1,\ldots,s_r$ and absorbing states $g,f,b_-,z$.
The initial distribution assigns mass $1/(2r)$ to each $s_j$ and mass $1/2$ to $z$.
Thus the construction uses $r+4$ states; extra states can be added without informative initial mass or incoming transitions.
At step $j\le r$, state $s_j$ is active and has a hidden word $\theta^{(j)}\in[m]^k$.
We refer to the search for this word as task $j$.
All words are drawn independently for the proof's fixed prior.
A waiting state that is not active stays where it is, has zero rewards, and has a uniform follower response.
The state $z$ has zero rewards at every step.

At an active row let $q_a=\ind\{a\ne0\}$ and let $c_b=1$ for successful label $b=1$, and $c_b=-1$ otherwise.
For a pure word let $o_\theta(a)=k^{-1}\sum_{g=1}^k\ind\{a_g=\theta_g\}$, and set $q_ao_\theta(a)=0$ for a safe action.
The follower rewards are
\begin{equation}\label{word:eq:physical-follower}
r_\theta(s_j,a,b)=c_b\left[-1+\frac\alpha2 q_ao_\theta(a)\right].
\end{equation}
The leader reward is $\frac12(1-q_a)+q_a\ind\{b=1\}$.
A safe action leads to $f$, a successful risky pair leads to $g$, and an unsuccessful risky pair leads to $b_-$.
At $g,f,b_-,z$ the leader receives respectively $1,1/2,0,0$ at every remaining step, and the state is absorbing.
Follower rewards at these absorbing states are zero.
Fix the same rationality vector for all hidden words, with $\eta_h=\eta$ for $h\le r$ and arbitrary positive components thereafter.
All follower rewards after step $r$ are zero.
For an active mixed commitment, this model has exactly the response \eqref{word:eq:true}.

\begin{proposition}[Linear representation and informative dimension]\label{word:prop:physical}
This is a legal linear QSE family with a feature map of dimension at most
\[
d_0=km+r+5,
\]
and $A_0=1+m^k$ leader actions.
Its actual row rank is at least $k(m-1)$ at each active step.
At each active step, the nonzero follower-feature contrasts occur at one state and span a space of dimension at least $k(m-1)$.
Additional safe duplicates permit any $A\ge A_0$ without providing information.
All environmental kernels and the initial distribution are common across hidden words and can be revealed to the learner.
\end{proposition}
\begin{proof}[Proof of \Cref{word:prop:physical}]
The follower reward in \eqref{word:eq:physical-follower} lies in $[-1,1]$ because $0\le q_ao_\theta(a)\le1$ and $2\le\alpha\le3$.
The leader rewards are in $[0,1]$.
Every transition is a deterministic probability row.

Use an environmental feature block consisting of the $r+4$ indicators for the possible successor categories $s_1,\ldots,s_r,g,f,b_-,z$.
Exactly one is one at each state and action triple.
The leader reward is the fixed linear functional assigning weights $1$ and $1/2$ to the $g$ and $f$ coordinates and zero to the others.
The corresponding point-mass coefficient measures represent the deterministic transition.

Add a follower block consisting of an active-row indicator times
\[
c_b\bigl(1,\ q_a(\ind\{a_g=j\})_{g\in[k],j\in[m]}\bigr).
\]
Its coefficients are $-1$ in the first coordinate and
$\alpha\ind\{j=\theta^{(h)}_g\}/(2k)$ in coordinate $(g,j)$ at step $h\le r$.
They are zero at the other steps.
This yields \eqref{word:eq:physical-follower} and proves the shared representation.
Dividing every feature row by $\sqrt{k+2}$ and multiplying all coefficients by the same number gives a unit-row representation.

Differences of two risky words differing only in coordinate $g$ generate $m-1$ independent directions for that group.
Across the groups, this gives $k(m-1)$ independent row differences and the same number of follower-contrast directions.
All nonactive-state contrasts are zero because their entire feature row is independent of the follower label.
The active state therefore accounts for the entire nonzero contrast space at that step.
Safe duplicates have identical rewards, features and feedback kernels to action $0$.
\end{proof}

For a complete commitment $\boldsymbol\pi_t$, put $\pi_t^{(j)}=\pi_{t,j}(\cdot\mid s_j)$, $w_{t,j}=w(\pi_t^{(j)})$, and $U_j=H-j+1$.
Waiting-prefix observations do not change this announced mixture.
The model's value conditional on initial state $s_j$ is
\[
U_j\left[\frac12(1-w_{t,j})+w_{t,j}p_{\theta^{(j)}}(\pi_t^{(j)})\right].
\]
Its optimum is exactly $3U_j/4$, attained by the matching pure word.
Indeed every mixture has response probability at most $3/4$ and hence value at most $3U_j/4$.
If $c_{\theta^{(j)}}(\pi_t^{(j)})\le\tau$, its response probability is at most $e/\chi<1/2$, so its gap is at least $U_j/4$.
This calculates the gap against all mixed policies.

\begin{theorem}[A search plateau with quadratic dimension dependence]\label{word:thm:lower}\label{word:cor:dimension}
Let \eqref{word:eq:parameters} hold and put
\begin{equation}\label{word:eq:search-time}
t_*=\left\lfloor\frac{r\chi k^2}{2^{16}\eta^2}\right\rfloor.
\end{equation}
Assume $t_*\ge1$ and
\begin{equation}\label{word:eq:list-size-condition}
k\ge\max\{128\eta,\ 4\eta\log t_*\}.
\end{equation}
For every learner and every declared episode count $T\ge1$, there is a fixed member of the family in Proposition~\ref{word:prop:physical} satisfying
\[
\Pr\left\{\Reg(T)\ge\frac H{32}\min\{T,t_*\}\right\}\ge\frac34.
\]
The learner may know the rationality vector, the environmental kernels and the initial distribution.
The family and $t_*$ depend on its fixed parameters, not on the declared $T$.
The hard member can depend on the learner and $T$, as in a minimax lower bound, but is fixed throughout that experiment.
If additionally $r\le km$ and $t_*\ge2$, then $d_0\asymp k\eta$, its actual informative rank is of the same order, and
\[
\Pr\left\{\Reg(T)\ge c\min\left\{HT,
\frac{(B-1)e^{2\eta}H^2d_0^2}{\eta^4}\right\}\right\}\ge\frac34
\]
for a fixed member chosen with the same quantifiers.
The action requirement is $A\ge1+\lceil128\eta\rceil^k$.
\end{theorem}
In the clipped experiment, \Cref{word:lem:transcript} bounds the information about a task by $16\eta/(\chi k)$ times its expected number of queries.
Under \eqref{word:eq:list-size-condition}, a list of at most $t_*$ announced mixtures that attains high overlap with probability at least $1/4$ requires $\Omega(k/\eta)$ information (\Cref{word:lem:list}).
A task is visited with probability $1/(2r)$ per episode, with $r=\lfloor H/2\rfloor$, giving the scale $r\chi k^2/\eta^2$ in $t_*$.
The continuation gap contributes another factor of order $H$ to regret, and $k\asymp d_0/\eta$ in the dimension bound.
\begin{proof}[Proof of \Cref{word:thm:lower}]
Fix an integer $1\le n\le\min\{T,t_*\}$
and use the independent uniform prior on the $r$ hidden words.
For each task $j$ define $E_j$ to be the event that at least one of the first $n$ complete announced policies has
$c_{\theta^{(j)}}(\pi_t^{(j)})>\tau$.
The event concerns a policy's specified mixture even when that task is not visited.

Fix all other hidden words.
In a hybrid auxiliary experiment replace only task $j$'s response by \eqref{word:eq:aux}; keep every other task and every environmental channel unchanged.
In comparisons of two values of $\theta^{(j)}$, all conditional kernels outside task $j$ are common.
There is a task-$j$ query precisely when the initial state is $s_j$, of probability $1/(2r)$ per episode, independent of past observations.
Lemma~\ref{word:lem:transcript} therefore gives, for the hybrid transcript $Z$ of the first $n$ episodes,
\[
\operatorname{I}(\theta^{(j)};Z)\le\frac{8\eta n}{r\chi k}.
\]
The list in Lemma~\ref{word:lem:list} is the list of $n$ announced mixtures at $s_j$.
Condition~\eqref{word:eq:list-size-condition} implies $D_n\ge k/(4\eta)$.
Consequently the hybrid probability of $E_j$ is at most
\[
\frac{32\eta^2n}{r\chi k^2}+\frac{4\eta\log2}{k}
\le\frac1{2048}+\frac{\log2}{32}<\frac1{32}.
\]
The numerical bound uses $n\le t_*$ and $k\ge128\eta$.

The original and hybrid experiments assign the same probability to $E_j$.
To see this, couple the two experiments until the first announced task-$j$ mixture with overlap exceeding $\tau$.
Before that announcement all observed task-$j$ response kernels agree exactly, even if the task was visited; all other kernels are always the same.
The event is determined at announcement, before the potentially different response is observed.
Thus the first-event probabilities agree, including the event of never announcing such a mixture.
This is an exact stopping argument.
It holds for every fixed choice of the other hidden words, so after averaging, the same probability bound for $E_j$ holds in the original experiment under this prior.

By Markov's inequality, the probability that at least $r/2$ tasks satisfy $E_j$ is at most $(2/r)\sum_{j=1}^r\Pr(E_j)$.
On the complementary event at least $r/2$ tasks have gap at least $U_j/4$ in every one of the first $n$ complete policies.
Since $U_j\ge H/2$ and each such initial state has mass $1/(2r)$, their total policy-value regret is at least $Hn/32$.
Losses from other initial states are nonnegative.
Regret is nondecreasing, so $\Reg(T)\ge\Reg(n)$.
Averaging over the finite prior gives a fixed model $M$ for this choice of $n$ satisfying
\begin{equation}\label{word:eq:prefix-lower}
 \Pr_M\{\Reg(T)\ge Hn/32\}
 \ge1-\frac{64\eta^2 n}{r\chi k^2}-\frac{8\eta\log2}{k}\ge\frac{15}{16}.
\end{equation}
Taking $n=\min\{T,t_*\}$ gives the stated $3/4$ bound.

For the dimension consequence, assume $r\le km$ and $t_*\ge2$.
For $H\ge2$, $H/3\le r\le H$.
Also $128\eta\le m\le129\eta$, and $r\le km$ implies
$km\le d_0\le2km+5\le3km$.
The floor in \eqref{word:eq:search-time} loses only an absolute factor when $t_*\ge2$.
Substitute $k\asymp d_0/\eta$ into $Ht_*\asymp\chi Hr k^2/\eta^2$ and apply the first part of the lower bound.
The rank assertion follows from $k(m-1)\asymp km$.
\end{proof}

\paragraph{Action-space and rationality dependence.}
\Cref{word:thm:lower} also rules out a uniform bound whose square-root coefficient and additive term are both fixed-degree polynomials in
$d,\eta,\log(A+1),\log(T+1)$, even when $H=4$, $S=6$, and $B=2$.
To see this, let $\eta\to\infty$, take $r=2$, $m=\lceil128\eta\rceil$, $k=\lceil64\eta^2\rceil$, and $d=km+7$.
Then
\[
 t_*=\left\lfloor\frac{2e^{2\eta}k^2}{2^{16}\eta^2}\right\rfloor
       =\Theta(e^{2\eta}\eta^2),
 \qquad \log(2t_*)\le4\eta,
\]
for sufficiently large $\eta$, so the required conditions on $k$ hold.
Safe duplicates permit $A=2^{d-2}\ge1+m^k$.
At $T=t_*$, the lower bound implies expected regret at least $3HT/128$.
However, $d,\log(A+1)$ are $\Theta(\eta^3)$ and $\log(T+1)=\Theta(\eta)$, so any bound of the proposed form is
$e^\eta\operatorname{poly}(\eta)+\operatorname{poly}(\eta)=o(T)$.
For any fixed failure probability $\delta\in(0,1)$, take $n=\lfloor(1-\delta)t_*\rfloor$ in \eqref{word:eq:prefix-lower}.
The resulting lower bound on $\Pr_M\{\Reg(T)\ge Hn/32\}$ exceeds $\delta$ for large $\eta$, since $64\eta^2n/(r\chi k^2)\le(1-\delta)/1024$ and $\eta/k\to0$.
As $n/T\to1-\delta$, this gives the same obstruction for the high-probability guarantee.
Thus, within bounds with polynomial dependence on the feature dimension, polynomial rationality dependence requires more than a fixed power of the logarithm of the leader action-space size.

\subsection{Unbounded rationality with fixed model dimensions}
\label{app:fixed-signature-boundary}
The effect of taking a worst case over all rationality parameters is already visible with two leader actions and three follower actions.

\begin{proposition}[A rationality boundary with fixed model dimensions]
\label{prop:fixed-signature-boundary}
There is a feature map $\phi$ of rank four with $S=1$, $A=2$, and $B=3$, independent of $\eta,T,H$, such that for every $H,T\ge1$, the choice $\Phi=(\phi)_{h\in[H]}$ satisfies
\[
 \lim_{\eta\to\infty}\mathcal R_{\Phi,T}^{\mathrm{rev}}
          (\eta\mathbf1_H)=2HT.
\]
The lower bound holds even with a known leader reward and transition kernel, on hard instances satisfying the norm bounds $(1,2,2,2)$.
Consequently, every rationality-agnostic learner satisfies
\[
 \sup_{\boldsymbol\eta\in(0,\infty)^H}
 \mathcal U_T\bigl(\mathsf A,\boldsymbol\eta;
                 \mathfrak M_\Phi^=(\boldsymbol\eta)\bigr)=2HT.
\]
\end{proposition}

\begin{proof}[Proof of \Cref{prop:fixed-signature-boundary}]
Write $\cA=\{0,1\}$ and $\cB=\{0,L,R\}$, and suppress the unique state.
Use the rows
\[
 \phi(a,0)=\tfrac12(1,0,0,1),\qquad
 \phi(a,L)=\tfrac12(1,-a,1,-1),\qquad
 \phi(a,R)=\tfrac12(1,a,-1,-1).
\]
They have norm at most one and span $\R^4$.
Take $\xi_h=(0,0,0,2)$ and $\mu_h(s)=(2,0,0,0)$ at every step.
The transition is a deterministic self-loop, and the observed leader reward is deterministically $1$ on label $0$ and $-1$ on $L,R$.
For $\eta\ge16$, put $g=\log(\eta)/\eta$ and choose hidden centers $m_h\in I=[1/4,3/4]$.
Let $\theta_h=(0,1,m_h,g)$.
These coefficients have norm at most two, and the follower rewards are
\[
 r_h(a,0)=g/2,\qquad
 r_h(a,L)=(m_h-a-g)/2,\qquad
 r_h(a,R)=(a-m_h-g)/2,
\]
all in $[-1,1]$.
The feature map and the disclosed environmental quantities are independent of the centers and of $\eta,T,H$.

For a local commitment policy $\pi$, define
\[
 p_m(\pi)\defeq\nu(0\mid\pi)
 =\bigl[1+2\eta^{-1}\cosh\{\eta(\pi(1)-m)/2\}\bigr]^{-1}.
\]
Its maximum is $p_*=\eta/(\eta+2)$, attained at $\pi(1)=m$.
Thus the optimal $H$-step value is $H(2p_*-1)$.
The elementary envelope
\[
 p_m(\pi)\le
 \min\{\eta e^{-\eta|\pi(1)-m|/2},1\}
\]
gives, uniformly in $\pi$,
\[
 2\int_I p_m(\pi)\,dm\le j_\eta,
 \qquad j_\eta\defeq\frac{8(1+\log\eta)}{\eta}.
\]
This follows by integrating the envelope on the real line; the uniform density on $I$ is two.

Draw the centers independently and uniformly on $I$.
Fix a step $h$ and condition on the other centers, all learner and action-sampling random seeds, and the independent uniforms generating follower labels at the other steps.
These conditioned variables are independent of $m_h$.
The learner's complete history before episode $t$, and hence its announced step-$h$ commitment, can be reconstructed from these variables and the $t-1$ preceding step-$h$ labels.
For each of the at most $3^{t-1}$ label strings $w$, that commitment is a fixed policy $\pi_w$.
Writing $P_m(w)$ for the conditional probability of this string at center $m$, the conditional expected target probability is bounded by
\[
 \sum_{w\in\cB^{t-1}} 2\int_I P_m(w)p_m(\pi_w)\,dm
 \le3^{t-1}j_\eta.
\]
After averaging the conditioned variables, this gives $\E p_{m_h}(\pi_{t,h})\le3^{t-1}j_\eta$.
The reconstruction includes every observed follower label and action.
It also permits the learner to use the disclosed $\eta$.

Taking expectations of the policy regret and summing over the $H$ steps and $T$ episodes yields
\[
 \E_{\mathrm{prior}}\Reg(T)
 \ge 2HTp_*-Hj_\eta(3^T-1).
\]
For each learner the supremum over fixed center vectors is at least this average.
The bound is uniform over all learners, including those depending on $\eta$, so it lower-bounds the revealed minimax risk.
For fixed $H,T$, $p_*\to1$ and $j_\eta\to0$.
The universal cap $2HT$ proves the limit.
The same lower bound applies to each rationality-agnostic learner on the homogeneous slices, which proves the asserted supremum identity.
\end{proof}

The proof also gives a growing linear-regret window.
For each fixed $\gamma\in(0,1)$, $j_\eta3^T/T\to0$ uniformly over integers
$1\le T\le\gamma\log\eta/\log3$, so the ratio of the revealed minimax risk to $HT$ tends uniformly to $2$ on this window.
For every learning rule, including one supplied with the rationality parameter, and any fixed $H,T$ and $\epsilon,\delta\in(0,1)$, a sufficiently large finite $\eta$ admits a fixed instance with
$\PP\{\Reg(T)\ge(1-\epsilon)2HT\}\ge1-\delta$:
choose the Bayes deficit from $2HT$ smaller than $\epsilon\delta HT$, select a center vector with no larger deficit, and apply Markov's inequality to $2HT-\Reg(T)$.
The selected center vector may depend on the learner and the budget.
Every resulting instance fixes its rationality parameter and rewards throughout the $T$ episodes.

\section{Complete-class benchmarks and adaptation}\label{app:adaptation}

The one-step reduction gives upper bounds via RAGO at the low scale and the edge learner at the high scale.
The pyramid edges retain the full mixed-policy optimum.
Search and statistical constructions give the benchmark lower bounds.
Coupling to a common low-scale model gives the adaptation lower bound, and selecting between the learners using $N$ and $T$ gives the matching upper bound up to logarithmic factors.

\subsection{Complete model classes on the pyramid}\label{r4:app:family}

\paragraph{Exact rank and the reduction using episode returns.}
The sums of the two first-step label rows give the constant direction.
Their difference at the safe action gives one contrast direction.
Subtracting the safe-action difference from each risky-action difference leaves vectors proportional to $(1,v_i)$ in the last three coordinates, which span a three-dimensional space for $N\ge4$.
Thus the first-step feature and response ranks are five and four, respectively.
For every model in the complete class, actions after step one affect neither leader reward means nor transition probabilities, and the follower responses there are uniform.
The joint reward--successor laws after step one may still depend on actions; the action-independent leader reward means and transition probabilities suffice for the expected-value reduction below.
Let $V_2(s)$ be the unknown value of this passive suffix.
Given the initial state $s$ and first-step action pair $(a,b)$, the expected complete return is
\[
 u_1(s,a,b)+\sum_{s'\in\cS}P_1(s'\mid s,a,b)V_2(s').
\]
It is linear in the root feature row and lies in $[-H,H]$.
The reward--successor correlation does not change this identity, which uses only linearity of expectation and the Markov property for the suffix.
The first-step feature rows are identical at both states for each action pair; write $\phi_1(a,b)$ for this common row.
Thus the follower response and the expected complete return are identical at both states for every fixed commitment, and one common root commitment is optimal at both states.
For any root commitment used at both states, the observed normalized episode return $(H+\sum_{h=1}^H Y_h)/(2H)$ lies in $[0,1]$ and its mean given the first-step action pair is linear in the corresponding feature row, regardless of the initial distribution.
The law of the action pair $\pi\otimes\nu$ ensures that the leader's action still has law $\pi$ after conditioning on the root label.
Thus the feature row for the conditional return mean given follower label $b$ under commitment $\pi$ is exactly $\sum_{a\in\cA} \pi_a\phi_1(a,b)$.

For a root commitment $\pi$, put $p=\sum_{i=1}^N\pi_i$ and $z=\sum_{i=1}^N\pi_iv_i$.
Its sufficient coordinate $(p,z)$ belongs to the three-dimensional pyramid in the main text.
The binary logit and both conditional return means are affine in this coordinate.
Fix a globally optimal point and hold its logit fixed.
On the resulting slice, the objective is affine, so choose a vertex maximizing it.
If the minimal pyramid face containing that vertex had dimension at least two, its direction space would contain a nonzero vector in the kernel of the scalar logit, contradicting extremality in the slice.
The vertex therefore lies on an edge or a vertex of the original pyramid.
Its edges are precisely the $N$ spokes and the $N$ polygon edges.
Each edge is implemented by mixing the two pure leader commitments corresponding to its endpoints.
This proves that the entire $2N$-edge library retains the original continuous comparator for every coefficient in the complete class.
These edges are determined by the public feature geometry alone.

\subsection{A shared design on a union of lines}\label{r4:app:lines}

A tagged union treats two descriptions of the same commitment as two copies with the same observation law.
Within each phase we keep a separate copy of a shared endpoint for each accepted piece, since the return estimate can depend on the piece.

\begin{lemma}[A rationality-agnostic learner on a union of line segments]\label{r4:lem:lines}
Let $\mathcal X$ be a known tagged union of $F\ge1$ compact affine segments.
Fix an integer query budget $U\ge1$ and a confidence parameter $\delta\in(0,1)$.
At a query $x$, observe $b\in\{0,1\}$ and $W\in[0,1]$, with
\[
 p(x)=\PP(b=1\mid x)=\frac{e^{z(x)^\top\beta}}{1+e^{z(x)^\top\beta}},
 \qquad \E[W\mid x,b]=v_b(x)^\top\xi=:g_b(x)\in[0,1].
\]
The displayed conditional means and probabilities hold given the entire past and the current query.
The maps $z,v_0,v_1$ are affine in each segment's coordinate $t\in[0,1]$.
The span of all $z$ rows has rank at most $r$, and the \emph{joint} span of all $v_b$ rows, over both labels and every query, has rank at most $d$.
The unknown parameters are fixed, and $\sigma(t)=(1+e^{-t})^{-1}$.
No norm bound on their original coordinates is assumed.
Put $k=d+r+1$, and let $V$ be the maximum absolute slope of the true logit over the segments.
Assume only $V<\infty$, and write
\[
 D=1+\lceil\log_2(1+16V)\rceil,
 \qquad \ell=1+\log\frac{2^{30}(F+1)(k+1)(U+1)^6}{\delta}.
\]
Define the expected return $f(x)=(1-p(x))g_0(x)+p(x)g_1(x)$ and $f^*=\max_{x\in\mathcal X}f(x)$.
There is a learner using $U,\delta$ and the public maps, but neither $V$ nor its upper bound, that selects queries $x_1,\ldots,x_U$ and uses the completed history to choose a recommendation $\widehat x\in\mathcal X$.
With probability at least $1-\delta$,
\begin{align}
 \sum_{t=1}^U\{f^*-f(x_t)\}
 &\le\min\{C[FD\ell^3+k\sqrt{U\ell}],U\},\label{r4:eq:line-regret}\\
 f^*-f(\widehat x)
 &\le\min\{C[FD\ell^2/U+k\sqrt{\ell/U}],1\}.
\notag \end{align}
All samples in this statement are actual queries.
For a binary quantal response with follower reward differences bounded in absolute value by two, $V\le4\eta$ and $D\le1+\lceil\log_2(1+64\eta)\rceil$.
\end{lemma}

\begin{proof}[Proof of \Cref{r4:lem:lines}]
We give the execution and the probability argument together.
All unspecified constants in this proof are universal.
Null directions are deleted before inverses or determinants are taken.
A zero-rank fit is omitted and its represented mean is known exactly.

\paragraph{Endpoint probability estimation and sampling costs.}
Start with the whole tagged union $K=\mathcal X$ and precisions $\varepsilon_j=2^{-j}$, $j=1,2,\ldots$.
Stop refining after a completed precision is at most $1/U$.
At precision $\varepsilon$ set $\tau=2^{-20}\varepsilon$.
For each nonempty retained subset of a segment, start a tree at its closed convex hull, whose endpoints belong to $K$.
At a node take $n_q=\lceil2^{16}\ell/\tau\rceil$ fresh observations at each endpoint.
If the budget ends inside a block, retain the preceding $K$ and do not use that unfinished estimate.
For each label form empirical probabilities $\widehat p_b$ and intervals
\[
 L_b=\max\{0,(16\widehat p_b-\tau)/17\},\qquad
 U_b=\min\{(16\widehat p_b+\tau)/15,1\}.
\]
A label is inactive when its largest endpoint upper bound is at most $16\tau$.
Otherwise call it active if its smallest endpoint lower bound is at least $\tau$ and its largest upper bound is at most eight times that smallest lower bound.
Accept a node when both labels have been classified.
Otherwise split its hull at the midpoint, intersect both closed children with $K$, discard empty children, and replace their hulls by the actual retained hulls.
All endpoint queries therefore belong to $K$, including when $K$ is disconnected.
Singleton nodes use one endpoint block and the same rule.

Conditional on a block's starting history, the query is fixed and the labels have a fixed Bernoulli mean.
Scalar Bernstein gives, for every completed block,
\begin{equation}\label{r4:eq:prob-certificate}
 |\widehat p_b-p_b|\le(p_b+\tau)/16.
\end{equation}
For example the Bernstein exponent at this deviation is at least $n_q\tau/2^{10}$.
There are at most $U$ started nonempty observation blocks, so conditional failure probabilities bounded by $4e^{-4\ell}$ sum to less than $\delta/8$.
We work on this event until adding the fitting events below.
The intervals contain truth and obey
\[
 L_b\ge\max\{0,(15p_b-2\tau)/17\},\qquad
 U_b\le\min\{(17p_b+2\tau)/15,1\}.
\]
A label with true endpoint probability at least $\tau$ has $U_b/L_b\le323/195<2$ whenever $L_b>0$.

On a binary logit line each label probability is monotone.
An inactive label has probability at most $16\tau$ on the whole node hull.
If a node is rejected, some label has $p_{\max}>14\tau$ and $p_{\max}>2p_{\min}$.
Indeed $U_{\max}>16\tau$ implies the first inequality.
If $p_{\max}\le2p_{\min}$, then $p_{\min}>7\tau$ and the preceding interval bounds give $L_{\min}>\tau$ and $U_{\max}/L_{\min}<3$, so that label would be active.
Thus a rejected node contains a crossing of one of the probability levels $2^j\tau\le1$; levels at shared endpoints can be charged at most twice.
At any fixed depth the node interiors are disjoint, and each monotone label crosses each level at most once.
There are consequently at most $C(1+\log(1/\tau))$ rejected nodes at that depth on each original segment.
Also $\log p$ and $\log(1-p)$ have slopes at most $V$.
At depth $D$ their oscillations are at most $1/16$.
Such a node is accepted: if it is not inactive, $p_{\max}>14\tau$ and $p_{\min}\ge e^{-1/16}p_{\max}$ make the active test hold by the same interval bounds.
The total number of visited nodes, including one unfinished node, is at most
\begin{equation}\label{r4:eq:tree-count}
 C F D\{1+\log(1/\tau)\}\le C F D\ell.
\end{equation}
The last inequality is needed only before the stopping precision $1/U$.
Both labels cannot be inactive since their probabilities sum to one.
Tag each accepted piece either as active (both labels active) or dominant (one label inactive).
For the two fits and elimination in this phase, regard $K$ as the disjoint union of its intersections with the accepted pieces, keeping a separate copy at shared endpoints.

\paragraph{A shared response parameter set.}
At every active-piece endpoint, intersect the intervals for $p_1$ and $1-p_0$, and impose the resulting closed linear inequalities on $z(x)^\top\beta$ after applying the logit transform.
These intervals are contained in $[\tau,1-\tau]$ and contain the true probability.
The active endpoints span all the active rows because $z$ is affine on each line.
Their bounded logit inequalities therefore define a compact polytope $\mathcal B$ on that span.
For a parameter $\beta$, write $p_\beta(x)=\sigma(z(x)^\top\beta)$ for the probability of label one and $p_\beta(b\mid x)$ for the corresponding Bernoulli mass; use $p_*$ for the true response.
Select a reference $\beta_0\in\mathcal B$ using fixed measurable tie-breaking, and put $p_{\rm ref}(x)=p_{\beta_0}(x)$.
For every $\beta\in\mathcal B$, the endpoint probability ratios relative to truth are between $1/2$ and $2$ by \eqref{r4:eq:prob-certificate}.
Hence the endpoint logit differences are bounded by $\log4$.
Their affine interpolation gives the same bound throughout every active hull.
Writing $q_{\rm ref}(x)=p_{\rm ref}(x)(1-p_{\rm ref}(x))$, we obtain
\begin{equation}\label{r4:eq:local-comparison}
 \frac14\le\frac{p_\beta(b\mid x)}{p_*(b\mid x)}\le4,
 \qquad
 \frac14 q_{\rm ref}(x)\le p_\beta(x)(1-p_\beta(x))\le4q_{\rm ref}(x),
 \qquad q_{\rm ref}(x)\ge\tau/2.
\end{equation}
For the variance comparison, any candidate and the reference lie in the same endpoint intervals, whose upper-to-lower ratios are below two.
Their pairwise endpoint logit difference is therefore at most $\log4$, and affine interpolation retains this bound.
Use that $\log(\sigma(t)(1-\sigma(t)))$ is one-Lipschitz.
The reference is not required to approximate truth on dominant pieces; there we instead use the certified dominant label.

\paragraph{One shared design for the conditional return.}
On active pieces let $\widetilde\nu$ be the reference response; on dominant pieces let it be the point mass at the dominant label.
Choose a probability design $\lambda_E$ maximizing
\[
 \log\det G_E,\qquad
 G_E=\int\sum_{b=0}^1\widetilde\nu_b(x)v_b(x)v_b(x)^\top\,d\lambda_E(x)
\]
on the span of $\{v_b(x):x\in K,\ \widetilde\nu_b(x)>0\}$, of dimension $d_E$.
The tagged compact set and continuity on each piece ensure existence.
Differentiating toward a point mass proves
\begin{equation}\label{r4:eq:environment-design}
 \sum_{b=0}^1\widetilde\nu_b(x)v_b(x)^\top G_E^{-1}v_b(x)\le d_E\le d
 \quad(x\in K).
\end{equation}
Carath\'eodory's theorem gives a finite design supported on at most $d_E(d_E+1)/2+1$ actual retained queries.
Take $n_E=\lceil2^{60}k^2\ell/\varepsilon^2\rceil$ fresh queries drawn from this design, stopping if the query budget is exhausted.
Keep both labels on active pieces and only the dominant label on dominant pieces.
Let $I_i$ indicate whether observation $i$ is retained, and set $y_i=G_E^{-1/2}v_{b_i}(x_i)$ if $I_i=1$ and $y_i=0$ otherwise.
With $n$ queries from this design ($n=n_E$ for a full batch), use
\[
 W_E=I+\sum_{i=1}^n I_i y_i y_i^\top,\qquad
 \widehat\gamma=W_E^{-1}\sum_{i=1}^n I_i y_i W_i,
 \qquad \widehat g_b(x)=\operatorname{Trunc}_{[0,1]}
             (v_b(x)^\top G_E^{-1/2}\widehat\gamma).
\]
Dropped observations do not enter these sums.
In coordinates on the design span, write $\xi$ for the projected return coefficient.
The true transformed coefficient $\gamma_*=G_E^{1/2}\xi$ has norm at most one since
$\xi^\top G_E\xi=\int\sum_{b=0}^1\widetilde\nu_b g_b^2\,d\lambda_E\le1$.
Conditional on the history fixing the design, the expectation of $I_i y_i y_i^\top$ lies between $I/4$ and $4I$ in the positive-semidefinite order.
Moreover $\|y_i\|^2\le d_E/\tau$ by \eqref{r4:eq:environment-design} and the active-probability bound.

Here are explicit concentration steps used in both designs.
For centered scalar increments bounded by $M$ with cumulative conditional variance at most $s^2$, the exponential-series Bernstein argument gives deviations at most
$\sqrt{2s^2 a}+2Ma/3$ with two-sided failure at most $2e^{-a}$.
Apply this estimate to a $1/4$-net of the unit sphere (size at most $9^{d_E}$) for quadratic forms and a $1/2$-net (size at most $5^{d_E}$) for scores, with $a=16(d_E+\ell)$.
When $n\ge2^{20}k(k+\ell)/\tau$, it follows that
\[
 \lambda_{\min}(W_E)\ge n/8,
 \qquad
 \left\|\sum_{i=1}^n I_i y_i(W_i-g_{b_i}(x_i))\right\|
       \le2^{10}\sqrt{n(k+\ell)}
\]
outside probability $4e^{-4\ell}$.
The score is centered after the query and label have been revealed.
The ridge bias has norm at most one.
Consequently $\|\widehat\gamma-\gamma_*\|\le2^{14}\sqrt{(k+\ell)/n}$.
Cauchy--Schwarz and \eqref{r4:eq:environment-design} give the uniform probability-weighted bound
$\sum_{b\in\supp\widetilde\nu(x)}\widetilde\nu_b(x)|\widehat g_b(x)-g_b(x)|\le2^{18}k\sqrt{\ell/n}$ for $x\in K$.
On active pieces, replacing the reference probabilities by the true probabilities increases this upper bound by at most a factor of four by \eqref{r4:eq:local-comparison}.
On a dominant piece, the proxy puts weight one on the retained row, so the same design inequality also bounds that label's unweighted prediction error.
The omitted true probability on a dominant piece is at most $16\tau$.

\paragraph{One shared design for the response score.}
If active rows have positive rank, choose a design $\lambda_F$ on their retained union maximizing
\[
 \log\det G_F,\qquad G_F=\int q_{\rm ref}(x)z(x)z(x)^\top d\lambda_F(x).
\]
Let $r_F$ be the rank of the active response rows.
The design satisfies $q_{\rm ref}(x)z(x)^\top G_F^{-1}z(x)\le r_F\le r$.
Take another $n_F=\lceil2^{60}k^2\ell/\varepsilon^2\rceil$ fresh queries from this design and minimize the binary negative log likelihood over $\mathcal B$.
This is a finite-dimensional compact optimization.
The preceding Bernstein/net calculation gives
\[
 \sum_{i=1}^{n_F} q_{\rm ref}(x_i)z(x_i)z(x_i)^\top\succeq n_FG_F/2,
 \qquad
 \left\|G_F^{-1/2}\sum_{i=1}^{n_F} z(x_i)(b_i-p_*(x_i))\right\|
       \le2^{10}\sqrt{n_F(k+\ell)}.
\]
For the score, individual norms are at most $\sqrt{2r_F/\tau}$ and covariance is at most $4I$; for the Gram matrix the weighted row norm squared is at most $r_F$.
These observations justify the same sample threshold.
By \eqref{r4:eq:local-comparison}, the Hessian along every segment in $\mathcal B$ is at least $n_FG_F/8$.
Constrained optimality, comparison with truth, and Taylor's formula imply
\[
 \|\widehat\beta-\beta_*\|_{G_F}
       \le2^{14}\sqrt{(k+\ell)/n_F}.
\]
The mean value theorem and the design inequality therefore bound
$|p_{\widehat\beta}(x)-p_*(x)|$ uniformly on the active pieces by
$2^{18}k\sqrt{\ell/n_F}$.
If the active span is zero, its logit is known and this fit is unnecessary.

\paragraph{Elimination and the cumulative bound.}
On an active piece set
$\widehat f=(1-p_{\widehat\beta})\widehat g_0+p_{\widehat\beta}\widehat g_1$;
on a dominant piece use the fitted dominant mean.
On an active piece, adding and subtracting $\sum_{b=0}^1 p_*(b\mid x)\widehat g_b(x)$ and using $\widehat g_0,\widehat g_1\in[0,1]$ gives
\[
 |\widehat f(x)-f(x)|
 \le \sum_{b=0}^1 p_*(b\mid x)|\widehat g_b(x)-g_b(x)|+|p_{\widehat\beta}(x)-p_*(x)|.
\]
On a dominant piece, the value error is at most the retained-label prediction error plus the omitted probability.
The preceding bounds and the choices of $n_E,n_F,\tau$ give $\sup_{x\in K}|\widehat f(x)-f(x)|\le\varepsilon/8$.
After both fits finish, retain the closed tagged set
\[
 K_{\rm new}=\{x\in K:\widehat f(x)\ge\max_{x'\in K}\widehat f(x')-\varepsilon/2\}.
\]
On each accepted piece $\widehat f$ is continuous, so the retained subset of that piece is compact.
Before the next phase, take the union of these subsets on each original segment and use the resulting union, tagged by original segment, as the next $K$.
This finite union is compact regardless of the number of connected components, and the next phase starts at most one tree per original segment.
The retained set contains a maximizer of $f$, and every retained point has gap at most $\varepsilon$.
If a confidence domain is empty or a prescribed fit is singular outside the good event, use a fixed legal fallback query; the deterministic cap remains valid.

Each executed block is chosen from previous data and then frozen.
At most $U$ nonempty blocks are initiated, so the endpoint and fitting failure allocations sum to at most $\delta$ with the stated $\ell$.
By \eqref{r4:eq:tree-count}, a precision phase uses at most
\[
 A_U/\varepsilon+B_U/\varepsilon^2,
 \qquad A_U=CFD\ell^2,\quad B_U=Ck^2\ell
\]
queries.
Every one has gap at most $2\varepsilon$.
The two fits are global: their count does not multiply by $F$ or by the number of certified pieces.
Sum the coarse precision phases down to $\sqrt{B_U/U}$ using their displayed costs, and bound all subsequent queries by their current gap.
This gives $C(A_U\log(U+1)+\sqrt{B_UU})$; an incomplete phase is charged only its actual queries and satisfies the same bound.
Choose $\widehat x$ from the last completed retained set, or from $\mathcal X$ if no phase has been completed.
If refinement has stopped, its gap is at most $1/U$.
Otherwise, with current precision $\varepsilon$, the sum of the upper query quotas through that phase is at most $C(A_U/\varepsilon+B_U/\varepsilon^2)$ and is at least the already elapsed $U$ queries.
Solving this inequality gives $2\varepsilon\le C(A_U/U+\sqrt{B_U/U})$.
This proves both assertions, including the case of no completed phase by the unit cap.
\end{proof}

\subsection{Revealed-rationality benchmarks}

\paragraph{A common-environment hard experiment.}
For the lower bounds only, fix a point-mass initial state, let the first-step deterministic reward and good-state probability both equal $(1+\sigma_bp_a)/2$, and make the later good/bad states absorbing with rewards one/zero.
These means and probabilities are linear in \eqref{r4:eq:public-map} and in the later one-hot rows.
They define a legal full joint outcome kernel, shared by all alternatives and even disclosable to the learner.
Use zero follower rewards after step one.
At the low null set $r_1(a,b)=-\sigma_b$.
At high alternative $j$ set
\begin{equation}\label{r4:eq:hard-reward}
 r_{1,j}(a,b)=\sigma_b\left[-\frac{\lambda_N}{2\eta_+}
                      +\frac{v_j^\top(p_av_a)-\alpha_Np_a}{2}\right].
\end{equation}
At a risky row the expression in brackets is
$v_j^\top v_a/2-(1+\alpha_N)/4$, whose absolute value is at most $(3+\alpha_N)/4<1$.
At the safe row it is $-g_N/4$.
All follower rewards satisfy the prescribed reward bounds.
At a risky vertex with $v_j^\top v_a\le0$, the high-scale logit is strictly below $-\lambda_N$, whereas every low-scale logit allowed by the bound on follower reward differences lies in $[-\lambda_N,\lambda_N]$.
Thus no alternative reward--rationality decomposition at $\eta_-$ can reproduce that entire high response map, even with label-common shifts.
The null response is $\nu_0=\sigma(-\lambda_N)$ and high logits are
\[
 \log\frac{\nu_j(\pi)}{1-\nu_j(\pi)}=-\lambda_N+\eta_+(v_j^\top z-\alpha_Np).
\]
The complete return mean is $H[(1-p)/2+p\nu_j(\pi)]$.
In the low null the safe action is optimal and its policy gap is at least $Hp/4$.
Define
\[
 R_j=\{\pi:v_j^\top z-\alpha_Np>g_N/4\}.
\]
Membership implies $p>1/4$, since $v_j^\top z-\alpha_Np\le g_Np$.
The $R_j$ are disjoint on the \emph{entire} mixed simplex.
Indeed simultaneous membership for $j\ne k$ would give
$(v_j+v_k)^\top(z/p)>2\alpha_N$, whereas
$\|z/p\|\le1$ and $\|v_j+v_k\|\le2\cos(\pi/N)<2\alpha_N$.
Outside $R_j$, $\nu_j\le e^{-\lambda_N/2}=\epsilon_N$.
At the pure vertex $j$, $\nu_j=\sigma(\lambda_N)$.
Consequently every query outside $R_j$ has high-model gap at least
$H(1/2-e^{-\lambda_N})\ge H/3$.

\begin{proof}[Proof of the lower assertions in \Cref{r4:thm:known}]
First consider the high-scale search cost.
The constant null response $\nu_0$ is itself legal at $\eta_+$ by using follower reward $-\sigma_b g_N/4$.
For any learner receiving $\eta_+$, under this null at most one of the $N$ disjoint regions is queried per episode.
For $t_0=\min\{T,\lfloor N/4\rfloor\}$, some region is hit by time $t_0$ with null probability at most $t_0/N$.
Couple that alternative and the null, using common learner randomness, initial states, leader actions, and environmental outcomes.
Before its region is hit, only the root label law can differ, by at most $\epsilon_N$ per episode.
The coupled histories therefore remain identical until that hit except with probability at most $t_0\epsilon_N$.
With probability at least $1-t_0/N-t_0\epsilon_N\ge1/2$ all $t_0$ queries in the alternative have gap at least $H/3$.
Since $t_0\ge\min\{T,N\}/8$, the search lower is $cH\min\{T,N\}$.
Later regret is nonnegative.

For the statistical lower at either scale, disclose a constant response $\nu_1=3/4$, realized by $r_1(a,b)=\sigma_b\log3/(2\eta_\pm)$.
This reward is in $[-1,1]$ for the scales in \eqref{r4:eq:scales}.
Let the root reward be zero and set its good-state probability to
$1/2+\tau\rho\sigma_bp_a$, where $\tau\in\{-1,1\}$ and $\rho=1/(64\sqrt T)$.
Use the same absorbing suffix.
The two mean objectives are
$(H-1)(1/2+\tau\rho p/2)$.
Their optimal $p$ values are respectively one and zero, and their gaps are $(H-1)\rho(1-p)/2$ and $(H-1)\rho p/2$.
The complete per-episode divergence is at most $32\rho^2$ because only the root successor Bernoulli law differs; the reward and later path add no independent information once that successor is known.
The chain rule gives total divergence at most $32T\rho^2$, and Pinsker's inequality bounds history total variation by $1/8$.
Thus
$\E_+\sum_{t=1}^T(1-p_t)+\E_-\sum_{t=1}^T p_t\ge7T/8$.
One model has expected regret at least $c(H-1)\rho T\ge cH\sqrt T$.
This construction uses unknown controlled transitions and remains valid when the rationality, follower reward, and leader reward are revealed.
Finally, the maximum of this lower and the search lower is at least a numerical multiple of $H\min\{T,N+\sqrt T\}$.
We combine risks over two subsets of the same complete class.
\end{proof}

\begin{proof}[Proof of the upper assertions in \Cref{r4:thm:known}]
Apply the root reduction above.
For the low class use \Cref{alg:RAGO} and \Cref{thm:RAGO-regret} as a one-state, one-step learner with feature dimension five, response rank four, and the actual normalized complete return as its bounded reward.
The virtual transition is a known self-loop, represented by the root constant coordinate.
Run the learner with $\delta=(T+1)^{-3}$.
Let $L_{\rm root}$ be the resulting value in \eqref{eq:main-log} for $d=5$, $H=S=1$, $A=N+1$, and $B=2$.
Then $\varsigma_1\le\max\{1,\eta_-\}\le C L_{\rm root}$ and $L_{\rm root}\le C\Lambda$.
With a single active step of response rank four, the rank-based cost gives $D_\omega(\boldsymbol\varsigma)=c_1(\varsigma_1)\le C L_{\rm root}^6$.
The environment allowance satisfies $e_{\mathrm{env}}\le C L_{\rm root}^6$, and \eqref{eq:public-budget} gives $a_0=5C_aL_{\rm root}^6$.
Consequently,
\[
 \frac{(D_\omega(\boldsymbol\varsigma)-e_{\mathrm{env}})_+^2}{a_0^2}
 \le \frac{D_\omega(\boldsymbol\varsigma)^2}{a_0^2}\le C.
\]
The remaining term satisfies $w_T=a_0\sqrt T+e_{\mathrm{env}}\le C(\sqrt T+1)L_{\rm root}^6\le C\sqrt T\Lambda^6$.
The deterministic loss cap pays at most $T(T+1)^{-3}$ for failure in normalized return units.
Rescaling by $2H$ yields \eqref{r4:eq:known-low} uniformly over the entire class.
This program receives no scale and is defined for every finite first-step scale.

For the high class run \Cref{r4:lem:lines} on all $2N$ pyramid edges with $d=5,r=4$.
Each conditional normalized return is a bounded linear function and the true logit slope on each unit edge is at most $4\eta_+$.
Since
$N^{-2}\le g_N\le\pi^2/(4N^2)$, we have
$\eta_+\le2\lambda_N N^2$ and $D\le C\log(eN)\le C\Lambda$.
Each episode supplies one root query, so \eqref{r4:eq:line-regret} applies with $U=T$ and $\delta=(T+1)^{-3}$.
Rescaling this bound and applying the regret cap on the failure event yield \eqref{r4:eq:known-high} in the original reward units.
At $\eta_-$ the same edge program obeys the stated $V_-$.
Both programs apply to every legal model with features $\Phi_N$, including when the passive suffix dynamics and the initial distribution are unknown.
\end{proof}

\subsection{The constrained adaptation region}

\begin{proof}[Proof of \Cref{r4:thm:frontier}]
Fix a rationality-agnostic program and let $M_0$ be the low null from \eqref{r4:eq:hard-reward}'s construction.
Its risk is at most the complete-class supremum $R_{\mathsf A}^-$.
The low gap calculation gives $\sum_{t=1}^T\E_0p_t\le4R_{\mathsf A}^-/H$.
Since the regions are disjoint and each requires $p>1/4$,
\[
 \sum_{j=1}^N\PP_0\{R_j\text{ is queried by }T\}
 \le\sum_{j=1}^N\E_0\#\{t:\pi_t\in R_j\}
 \le4\sum_{t=1}^T\E_0p_t\le16R_{\mathsf A}^-/H.
\]
Choose an index with hit probability at most $16R_{\mathsf A}^-/(HN)$.
The same full-history coupling as above yields \eqref{r4:eq:tradeoff}.
The policy loss is a true conditional expected loss, so on the no-hit event every announced policy contributes at least $H/3$, regardless of its realized return.
For $R_{\mathsf A}^-\le r$ and $16r/(HN)+T\epsilon_N\le1/2$,
integrate the event to get $R_{\mathsf A}^+\ge HT/6$.
The actual low core proves nonemptiness for $r\ge G_-$, and its high risk is at most $2HT$.
For fixed $H$ and $T=\lceil N^{4/3}\rceil$, $G_-=o(HN)$ and $T\epsilon_N=o(1)$, so this window is genuinely nonempty.
If $r\ge V_-$, the edge learner is feasible and attains $U_+$.
Every rationality-agnostic learner's high risk is at least the revealed minimax risk, yielding the other stated lower.
\end{proof}

\subsection{The matching oracle factor}

\begin{proof}[Proof of \Cref{r4:thm:oracle}]
For any program with competitive factor $\gamma$, the low risk is at most $\gamma R_{\rm rev}^-\le\gamma G_-$.
When $\gamma<HN/(64G_-)$ and $T\epsilon_N\le1/4$, \Cref{r4:thm:frontier}'s coupling implies high risk at least $HT/6$.
Hence also $\gamma\ge HT/(6U_+)$.
Every program therefore has
\[
 \gamma\ge\min\{HN/(64G_-),HT/(6U_+)\},\qquad \gamma\ge1,
\]
whenever that coupling condition is needed.
If $\Gamma_N(T)>1$, then $N<T<N^2$, so
$T\epsilon_N\le N^2/[8(N+1)]^8<1/4$ automatically.
Substitute \eqref{r4:eq:known-low}--\eqref{r4:eq:known-high} and their consequences
$G_-\le CH\sqrt T\Lambda^6$ and
$U_+\le CHf_N(T)\Lambda^4$.
This proves the lower in \eqref{r4:eq:oracle-rate}; if $\Gamma_N(T)=1$, use $\gamma\ge1$.

For the upper, the rationality-agnostic learner for the one-step problem has low competitive factor at most $C\Lambda^6$ and high factor at most
$C\max\{1,T/(N+\sqrt T)\}$ by the cap and the high revealed lower.
The edge learner has high factor at most $C\Lambda^4$, and low factor at most $C(1+N/\sqrt T)\Lambda^4$.
If $T/(N+\sqrt T)\le N/\sqrt T$, the selector uses the one-step learner, whose competitive factor is at most $C\Lambda^6\max\{1,T/(N+\sqrt T)\}=C\Lambda^6\Gamma_N(T)$.
Otherwise it uses the edge learner, whose factor is at most $C\Lambda^4(1+N/\sqrt T)\le 2C\Lambda^6\Gamma_N(T)$.
Both branches retain valid guarantees for arbitrary finite scales even though the ratio is evaluated only at two coordinates.
Finally $N/\sqrt T$ and $T/(N+\sqrt T)$ are both of order $N^{1/3}$ at $T=\lceil N^{4/3}\rceil$.
Their other parameters obey $d=5,S=B=2,\eta_+=\Theta(N^2\log N)$; at fixed $H=2$ all logarithms of the declared parameters are $O(\log N)$.
The polynomial separation therefore excludes any uniform polylogarithmic oracle factor on the full main model.
\end{proof}

\end{document}